\documentclass[10pt,twocolumn,letterpaper]{article}

\usepackage[pagenumbers]{cvpr}      %

\ifdefined\pdfglyphtounicode
  \pdfglyphtounicode{summationtext}{2211 FE01}
  \pdfglyphtounicode{summationdisplay}{2211 FE02}
\fi
\definecolor{cvprblue}{rgb}{0.21,0.49,0.74}
\usepackage[pagebackref,breaklinks,colorlinks,allcolors=cvprblue]{hyperref}

\hypersetup{pdftitle={KFiD: Kernel Field-Informed Generative Image Deblurring},pdfauthor={Hakkı Motorcu, Müjdat Çetin}}

\def\confName{CVPR}
\def\confYear{2027}

\title{KFiD: Kernel Field-Informed Generative Image Deblurring
}

\author{
Hakkı Motorcu$^{1}$ \qquad Müjdat Çetin$^{1,2,3}$\\[0.3cm]
\textit{$^1$Computer Science Department, University of Rochester}\\
\textit{$^2$Goergen Institute for Data Science and Artificial Intelligence, University of Rochester}\\
\textit{$^3$Electrical and Computer Engineering Department, University of Rochester}
}

\begin{document}
\maketitle
\providecommand{\method}{KFiD}

\begin{abstract}
Recovering a sharp image from a single blurred observation is inherently ill-posed, particularly when blur varies across the scene and interacts with noise and camera-processing artifacts.
Large generative models provide powerful image priors for resolving this ambiguity, but adapting them to deblurring requires both preserving the evidence in the observation and accounting for the particular degradation that produced it.
We introduce \method{}, which keeps a FLUX.1-dev model frozen and adapts it to spatially varying deblurring with LoRA-based adapters.
\method{} receives the blurred observation and a dense, decodable kernel field through separate conditioning streams, so that recovery is guided by both image evidence and degradation physics.
When the kernel field is available, the model performs non-blind restoration; when it is unknown, a learned estimator predicts the same representation, enabling blind use while the assumed degradation remains open to inspection and editing.
We train on real images degraded by simulated spatially varying blur, noise and camera processing.
Trained solely on these simulated degradations, \method{} transfers to real-world blur with no benchmark-specific training.
Experiments on RealBlur-J and GoPro show that \method{}, using the same checkpoint and inference settings for both datasets, attains the strongest perceptual quality among methods that transfer across both datasets, and a human study further shows that its results are most often judged the most realistic, including on real photographs for which no reference exists.
\end{abstract}

\vspace{-3.5mm}

\section{Introduction}
\label{sec:intro}

\begin{figure*}[t]
\centering
\includegraphics[width=\textwidth]{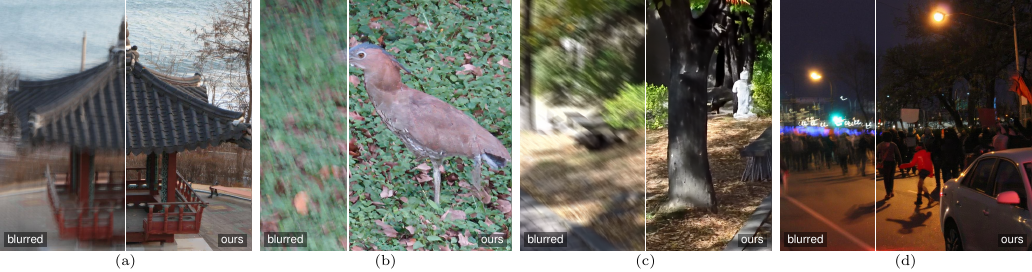}
  \captionof{figure}{\textbf{Transfer from simulated training.} Blurred inputs (left) and \method{} restorations (right) on Lai et al.~\cite{lai2016comparative} (a, b, d) and GoPro~\cite{nah2017gopro} (c), without benchmark-specific training or tuning.}
  \label{fig:teaser}
\end{figure*}

Blur in real photographs rarely follows a single, uniform process. Camera shake, independently moving objects, and depth-dependent defocus can all occur within a single exposure, causing different regions of the image to be affected by different blur kernels. Sensor noise and in-camera processing further alter how these degradations appear in the recorded observation. Recovering a sharp image from this mixture is fundamentally ambiguous, as multiple sharp images and spatially varying blur fields can explain the same photograph. Restoration must therefore recover plausible detail while remaining faithful to the observation and accounting for which blur acted at each location.

Existing deblurring approaches resolve this ambiguity through different forms of prior knowledge. Regression-based models learn a mapping from blurred to sharp images and perform well on metrics when train and test degradations match, but can suppress uncertain detail~\cite{blau2018pdtradeoff} and degrade severely under distribution shift~\cite{rim2020realblur,rim2022rsblur}. Iterative and unrolled methods instead incorporate an explicit blur model, yet reconstruction remains tied to the accuracy of the supplied operator and may lack realistic detail when information is severely lost. Generative restorers offer stronger image priors, but insufficient conditioning can allow plausible content to replace observation-supported detail. This motivates conditioning a powerful generative prior jointly on the observation and an explicit description of the spatially varying blur to be removed.

We address this need with Kernel Field-Informed Deblurring (\method{}), which adapts a frozen FLUX.1-dev model to spatially varying deblurring. Rather than asking the generative prior to infer the degradation from the blurred image alone, we provide both the observation and a dense kernel field that specifies the blur to remove at each location. LoRA-based adapters introduce these signals through separate conditioning streams while keeping the pretrained model fixed. The observation supplies image evidence, while the kernel field specifies which degradation the model should undo.

To make this blur condition flexible and explicit, we represent the field in a learned, decodable kernel language. Each local kernel is encoded as a compact vector, and arranging these codes spatially forms the field consumed by the restorer. In calibrated or sensor-assisted settings, local kernels may be known from the imaging model or derived from capture-time inertial or depth measurements together with known camera characteristics. These kernels can then be encoded in this language at the available spatial granularity. When no such field is available, our estimator predicts the same representation from the observation. The same restoration model can therefore operate with supplied or estimated fields while keeping its blur assumption explicit. Since the field decodes to local kernels, this assumption can be inspected and modified before restoration. With the network and observation fixed, changing only the field tests whether the specified blur controls the restoration.

We train \method{} without paired real blurred and sharp images or benchmark-specific data. Starting from sharp natural photographs, we synthesize spatially varying motion and defocus blur together with sensor noise and camera processing, yielding both the degraded observation and its exact kernel field. Field-dependent training pairs are designed to prevent the model from ignoring the field and restoring from the blurred image alone. Without dataset-specific retraining or tuning, \method{} transfers to RealBlur-J and GoPro, where it achieves the strongest LPIPS and DISTS among methods that transfer across both datasets. Representative transfer results are shown in Fig.~\ref{fig:teaser}. A human study complements these reference-based metrics: participants most often select \method{} as the most realistic result across synthetic and real-image settings, including on real photographs without sharp references. This preference persists in comparisons against methods trained on the corresponding benchmark. Our contributions are:

\vspace{-0.5mm}
\begin{itemize}
    \item We adapt a frozen FLUX.1-dev to spatially varying deblurring using LoRA-based adapters with separate conditioning streams for the blurred observation and kernel field.
    \item We develop a shared, learned, and decodable kernel language that represents motion, defocus, and mixed kernels in a common dense field.
    \item We enable blind restoration with an estimator that writes the same decodable field, making the assumed degradation explicit, inspectable, and modifiable before restoration.
\end{itemize}
\vspace{-0.5mm}
We design simulation-based training with exact kernel fields and field-dependent targets so that the model learns not merely to deblur, but to remove the blur specified by the field. Trained without benchmark-specific data, \method{} transfers to real blur, as supported by perceptual metrics and human judgments of realism.

\providecommand{\method}{KFiD}
\providecommand{\etal}{\emph{et al.}}   %

\section{Related Work}

Deblurring systems differ in whether degradation information is supplied, explicitly estimated, or left implicit in an end-to-end model. When a blur description is supplied, classical and learned methods stabilize its ill-posed inversion with hand-crafted priors or learned deconvolution modules~\cite{krishnan2009hyperlaplacian,schuler2013mlnonblind,dong2020dwdn}. Spatially varying blur additionally requires an operator that changes across the image; early formulations blend locally uniform kernels~\cite{nagy1998spatiallyvariant}, while DMBSR incorporates supplied kernels and mixing maps into an unrolled network~\cite{laroche2023dmbsr}. Capture-time inertial measurements provide another source of degradation information: sensor-aided methods derive nonuniform motion cues from gyroscope or IMU measurements, optionally refining them with image evidence~\cite{hu2016inertial,mustaniemi2019gyro,yang2025gyrodeblur}. These works establish the value of externally available degradation information. \method{} likewise accepts a supplied, decodable kernel field, but uses it to condition a frozen generative prior rather than to instantiate the restoration operator, as in unrolled methods such as DMBSR.

When blur is not supplied, it may be estimated from the observation and passed to a solver or learned jointly with restoration. Classical methods recover a global kernel or camera-motion model~\cite{fergus2006removing,whyte2012nonuniform}. Recent methods predict structured spatial descriptions. J-MKPD~\cite{carbajal2023jmkpd} estimates image-adaptive basis kernels and mixing maps for a jointly trained unrolled solver, while UFPNet~\cite{fang2023ufpnet} learns per-pixel codes decoded by a normalizing flow into motion kernels. Blur2Seq~\cite{carbajal2025blur2seq} estimates a 3D camera-rotation trajectory, whereas PGDN~\cite{fang2025pgdn} predicts local motion parameters: length, angle, and curvature. Defocus-specific methods use Gaussian-mixture or learned recursive-kernel representations~\cite{quan2021gkmnet,quan2023nrknet}. These representations expose blur but remain tied to a particular degradation family and restoration pipeline. \method{} instead uses a shared, learned, decodable field spanning motion, defocus, and mixed kernels; the same representation can be supplied or predicted and is consumed by a single restorer.
Blind regression models learn an implicit mapping from blurred inputs to sharp images from paired data through multi-stage, attention, frequency-domain, or state-space designs~\cite{kong2023fftformer,kong2025evssm,kuo2025concertormer,tsai2022stripformer,zamir2021mprnet,zamir2022restormer}. A deterministic prediction optimized for distortion can average uncertain high-frequency detail~\cite{blau2018pdtradeoff}. Hybrid and generative methods introduce stronger image priors. HI-Diff~\cite{chen2023hidiff} uses latent-diffusion features in a regression deblurrer; DeblurDiff~\cite{kong2025deblurdiff} derives ControlNet guidance through content-adaptive latent filters; and FideDiff~\cite{liu2026fidediff} uses reblurring supervision to learn an internal condition for a Kernel ControlNet. Across these published systems, blur handling remains internal to restoration; they neither accept independently available degradation information in place of the model decision nor demonstrate revision of an explicit blur assumption while keeping the restorer fixed.

Large pretrained generative models such as Stable Diffusion and FLUX provide powerful priors for restoration~\cite{lin2024diffbir,yu2024supir,deng2025fluxir,fei2026lucidflux}. Known degradation operators can be enforced during sampling~\cite{kawar2022ddrm,chung2023dps,zhu2023diffpir}, while learned conditioning allows additional image or degradation information to guide a frozen generator. ControlNet~\cite{zhang2023controlnet} introduces spatial conditions; degradation-aware approaches include PG-ControlNet~\cite{motorcu2026pgcontrolnet}, which uses PCA-compressed local-kernel descriptors, and Optical Tolerance-Compensated Diffusion~\cite{dong2026optical}, which injects a spatially varying optical prior. For DiTs, parameter-efficient controllers incorporate condition tokens or isolated LoRA branches~\cite{tan2024ominicontrol,zhang2025easycontrol}. FLUX provides a substantially larger transformer prior than earlier U-Net-based Stable Diffusion backbones~\cite{bfl2024flux,rombach2022ldm}. \method{} keeps this prior frozen and processes the observation and kernel field through distinct, LoRA-adapted streams. This separation lets the observation provide image evidence while the field specifies the blur to remove, narrowing the ambiguity faced by the generative prior.

\providecommand{\method}{KFiD}

\section{Kernel Field-Informed Deblurring}
\label{sec:method}

\begin{figure*}[t]
    \centering
    \includegraphics[width=\textwidth]{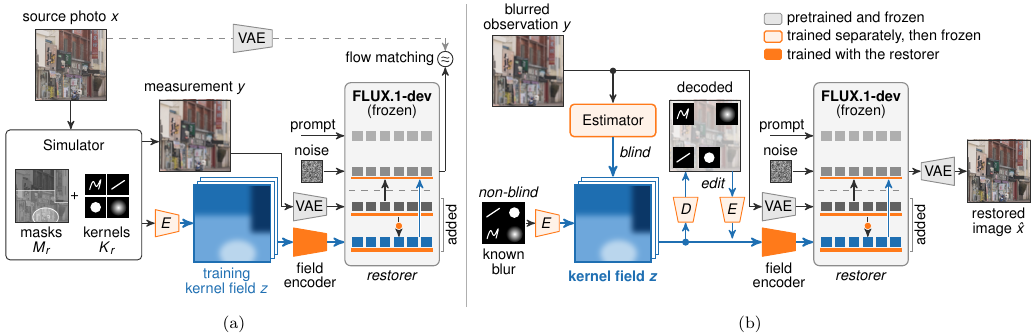}
    \caption{\textbf{Overview of KFiD.}
(a) During training, the simulator uses region masks and kernels to render the blurred observation \(y\), construct its kernel field \(z\), and form the restoration target.
Frozen FLUX.1-dev receives \(y\) through its image VAE and \(z\) through the field encoder as separate, spatially aligned condition sequences.
Only the LoRA adapters and field encoder are updated by flow matching.
(b) At inference, the same restorer uses a field constructed from known blur or predicted from \(y\) by the estimator.
The field can be decoded, modified, and re-encoded before restoration.
The noisy latent attends to both conditions, while observation tokens do not directly attend to the field.}
    \label{fig:method}
\end{figure*}

\method{} produces a restored image $\hat{x}$ from a blurred observation $y$ and a dense kernel field $z$ using a frozen FLUX.1-dev~\cite{bfl2024flux} prior. The observation provides image evidence, while the field specifies the local blur to remove and thereby narrows the reconstruction ambiguity. When blur information is available, its kernels are encoded into $z$; otherwise, a dedicated estimator predicts the field from $y$ in the same learned kernel space. These are alternative field sources for the same restorer. Figure~\ref{fig:method} summarizes field construction, field-dependent training, and inference.

\subsection{Spatially Varying Blur and Kernel Field}
\label{sec:kernel_field}

Our dense field represents spatially varying blur with a local kernel at every image location. Each kernel's shape encodes the blur type, extent, and direction, but directly storing a $65{\times}65$ kernel would require 4,225 values per pixel. We select a 128-dimensional representation from the tested code sizes based on how faithfully the decoded codes reproduce their input kernels, reducing the per-pixel field by roughly $33{\times}$ relative to full kernels. At the same dimensionality, PCA poorly preserves thin motion trajectories and large-kernel structure. We therefore learn a convolutional autoencoder whose encoder $E$ maps a nonnegative, unit-sum kernel $K$ to the code and whose decoder $D$ reconstructs it.

Following the O'Leary model and DMBSR~\cite{nagy1998spatiallyvariant,laroche2023dmbsr}, we represent blur using region masks $M_r$ and associated kernels $K_r$ whose contributions blend near region boundaries. Since the field combines kernel codes using the same spatial weights, their mixtures should remain meaningful in kernel space. For nonnegative weights that sum to one, we train $D(\sum_i w_iE(K_i))\approx\sum_iw_iK_i$ and impose the analogous consistency constraint in the encoder direction. Training uses mixtures of two to six motion, defocus, and mixed kernels. We then freeze $E$ so that codes retain a fixed meaning across the field constructor, estimator, and restorer. The final $D$ maps them back to image-space kernels. Comparisons with linear representations are provided in the supplement.

We obtain the spatial weights by convolving each mask with its assigned kernel and normalizing the overlapping contributions:
\begin{equation}
\begin{aligned}
    \omega_r(p)
    &=
    \frac{[K_r\ast M_r](p)}
         {\sum_s[K_s\ast M_s](p)},\\
    z(p)
    &=
    \sum_r\omega_r(p)E(K_r),
\end{aligned}
\label{eq:kernel_field}
\end{equation}
where $\ast$ denotes convolution. The observation renderer uses the same blurred masks and normalization. Thus, Eq.~\eqref{eq:kernel_field} ties the learned field to the forward degradation model: $D(z(p))$ approximates the image-space kernel mixture that forms the local blur at $p$.

The impulse-kernel code $E(\delta)$ specifies that existing blur should be preserved in a region. Since the field is decodable, its local blur hypothesis can also be inspected or replaced before restoration.

\subsection{Kernel-Conditioned FLUX Restoration}
\label{sec:restorer}

We adapt the frozen FLUX.1-dev transformer using trainable modules whose parameter count is roughly 4.1\% of the backbone. As shown in Fig.~\ref{fig:method}, the blurred observation $y$ and kernel field $z$ enter the model through separate condition streams. The frozen FLUX image VAE encodes $y$, while a trainable field encoder maps $z$ onto the same token grid as the image latent. Before restorer training, the field encoder is pretrained to reconstruct kernel fields while separating distinct kernel codes, and its weights are then refined with the restorer.

Drawing on parameter-efficient DiT conditioning~\cite{tan2024ominicontrol,zhang2025easycontrol}, we assign independent LoRA groups~\cite{hu2022lora} to the observation and field streams. The observation group adapts how FLUX reads the measured image. The field group adapts attention, modulation, and selected feed-forward and output projections, giving the kernel codes a dedicated processing path. A smaller write-LoRA group on the noisy-image stream allows information from both conditions to modify the generative state being restored. The three image-derived streams use the same spatial RoPE coordinates, aligning corresponding locations while retaining independent adapter weights.

The noisy-image tokens attend to both conditions, and the restoration flow is predicted from the updated noisy-image tokens. Field-encoder architecture, adapter placements and ranks, and detailed attention routing are provided in the supplement. Only the adapters and field encoder are trained; the transformer backbone, text encoders, and image VAE remain frozen.
When the capture process does not provide a kernel field, the estimator predicts $z$ from $y$ in the same 128-dimensional code space. A cross-attention decoder combines a frozen DINOv3-B context encoder and a fine-tuned DINOv3-S encoder~\cite{simeoni2025dinov3} with local convolutional features extracted in linear RGB. Motion and defocus expert heads predict dense code fields, which a learned per-pixel gate combines across the image.

We train the estimator separately on a sharp subset screened from our source collections using Gemma~4~\cite{gemmateam2026gemma4}. This restriction ensures that the simulated field accounts for the blur in the generated observation; unlabeled native blur would otherwise make the supervision incomplete. The loss combines code-space field agreement, decoded-kernel agreement, and a reblur-consistency term. After training, the estimator is frozen.

Together, the estimator and restorer form a blind system whose degradation hypothesis remains explicit: $\hat{z}$ can be decoded into local kernels and revised before restoration without changing the observation or restorer.
\subsection{Training with Field-Dependent Supervision}
\label{sec:training}

\method{} is trained to remove the blur specified by $z$, rather than to sharpen every blurred structure in $y$. Accordingly, its target need not be globally sharp. When a natural source photograph already contains blur, the simulator adds a new degradation and $z$ describes only this addition; removing it recovers the source photograph with its native blur intact. Such photographs therefore remain valid training examples while reinforcing the intended selective behavior. We make the dependence on $z$ explicit through controlled cases: partial-removal examples contain two blur components but request only one to be removed, while the impulse-kernel code asks the model to preserve the simulated blur in a region. In both cases, the field determines the correct target.

We generate these examples with a spatially varying blur simulator applied to natural photographs $x$. Semantic segmentation defines independently moving regions, monocular depth creates depth-dependent defocus and camera-motion profiles, and uniform layouts model global camera shake~\cite{xie2021segformer,yang2024depthanythingv2}. Each region receives a motion, defocus, or mixed kernel drawn from procedural families or a physiological camera-shake library~\cite{gavant2011physiological}. Using the same masks and kernels, the simulator renders $y$ in linear light with region-wise convolution and normalized blending, and constructs its exact field $z$ as in Eq.~\eqref{eq:kernel_field}. Sensor noise, demosaicing, and downstream camera processing are applied after rendering. This produces diverse, spatially structured degradations with exact field supervision; complete simulator distributions are provided in the supplement.

We optimize the restorer with the standard flow-matching objective on the field-dependent targets above~\cite{lipman2023flowmatching,liu2023rectifiedflow}. After an exact-field warm-up, predictions from the frozen estimator are used for a subset of samples, exposing the restorer to field-estimation errors encountered in blind use. Dropping the observation and field conditions separately and together trains the branches required by the two guidance scales at inference. Exact schedules and probabilities are provided in the supplement.

At inference, each sampling step evaluates the flow without either condition, with $y$ alone, and with both $y$ and $z$, following the two-condition classifier-free guidance formulation of InstructPix2Pix~\cite{brooks2023instructpix2pix}. The corresponding differences are weighted by separate guidance scales for the observation and field, after which the final latent is decoded by the frozen image VAE. Sampling steps and guidance values are reported in Sec.~\ref{sec:experimental_setup}.

\section{Experiments}
\label{sec:experiments}

We evaluate whether simulation-only training transfers to real-world blur, whether the resulting perceptual gains are reflected in human judgments of realism, and whether \method{} uses the supplied kernel field and responds predictably when that field changes.

\subsection{Experimental Setup}
\label{sec:experimental_setup}

Our source-image pool combines natural photographs from LSDIR~\cite{li2023lsdir}, DIV2K~\cite{agustsson2017div2k}, Flickr2K~\cite{lim2017edsr}, and DIV8K~\cite{gu2019div8k}, together with scene-text images from HierText~\cite{long2022hiertext}, LSVT~\cite{sun2019lsvt}, and MSRA-TD500~\cite{yao2012msratd500}. We train the restorer's adapters and field encoder, together with the estimator, exclusively on pairs produced by our simulator; no evaluation-benchmark image is used to train these components. We evaluate the same restorer and estimator, without benchmark-specific training or tuning, on RealBlur-J~\cite{rim2020realblur}, GoPro~\cite{nah2017gopro}, the reference-free real photographs of Lai \etal~\cite{lai2016comparative}, and held-out synthetic scenes. All real-image results use estimated kernel fields; exact fields are used only in controlled synthetic experiments.

Unless stated otherwise, \method{} uses 28 sampling steps with observation and field guidance scales \(s_y{=}1.15\) and \(s_z{=}1.3\). Our primary results use one sample per input. We additionally report reference-free mean, median, and medoid operating points of the same checkpoint; their definitions and computational costs are provided in the supplement. We report PSNR and SSIM for distortion fidelity and LPIPS~\cite{zhang2018lpips} and DISTS~\cite{ding2020dists} for perceptual similarity.

We group baselines by their access to the target domain. Benchmark-trained models are evaluated cross-domain using weights released for the other benchmark; cells whose released checkpoint also used data derived from the evaluation benchmark are marked separately. Target-independent methods, including J-MKPD~\cite{carbajal2023jmkpd}, Blur2Seq~\cite{carbajal2025blur2seq}, DeblurDiff~\cite{kong2025deblurdiff}, and DMBSR~\cite{laroche2023dmbsr}, are trained once on synthetic or mixed data. GMD~\cite{hu2026gmd} is identified separately because it adapts to unlabeled observations from the target domain. For blind evaluation of the non-blind DMBSR~\cite{laroche2023dmbsr}, we supply fields from the published motion-kernel estimator~\cite{carbajal2021basis}. We evaluate released code or weights using the same metric implementation; an asterisk marks values taken from the original paper when neither was publicly available at the time of writing.

\subsection{Generalization to Real-World Blur}
\label{sec:real_blur_generalization}

We first ask whether \method{}, trained only on simulated degradations, transfers to real-world blur without benchmark-specific training or tuning.

\begin{figure*}[t]
    \centering
    \includegraphics[width=0.975\textwidth]{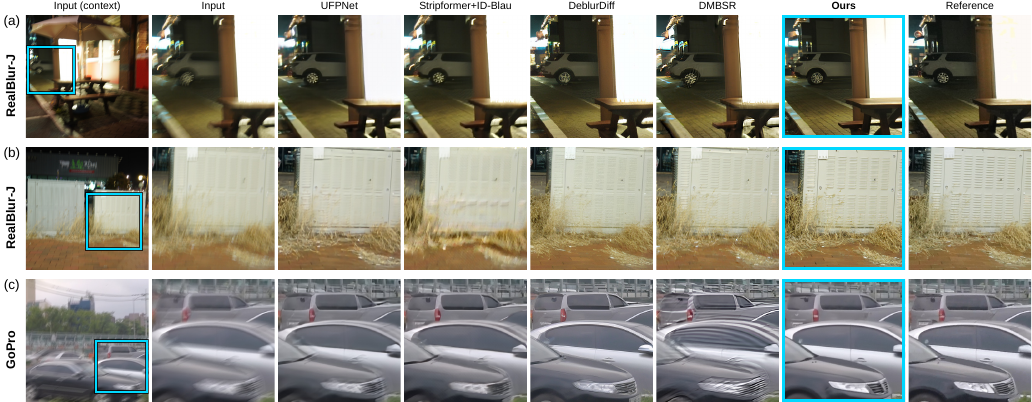}
    \vspace{2pt}
    \includegraphics[width=0.975\textwidth]{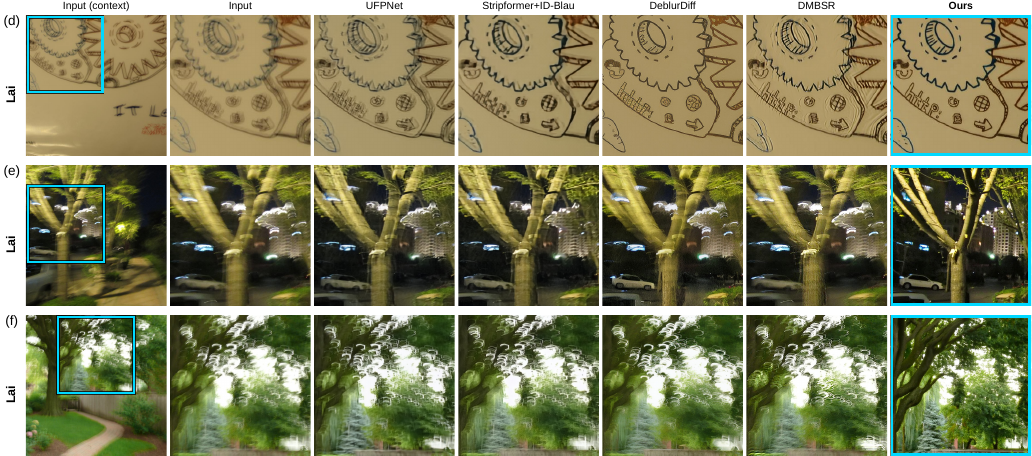}
    \caption{\textbf{Qualitative comparison on paired and reference-free real-world blur.}
(a,b) RealBlur-J and (c) GoPro include sharp references, whereas (d--f) are reference-free photographs from Lai \etal~\cite{lai2016comparative}.
All methods are shown using identical crops; cyan boxes indicate the displayed crop, and cyan borders mark our results.
The Stripformer+ID-Blau result in (c) corresponds to the daggered GoPro entry in Table~\ref{tab:main_results} and is included only as a visual reference.
Training regimes and checkpoint choices are detailed in Table~\ref{tab:main_results} and the supplement.}
    \label{fig:qualitative}
\end{figure*}

Figure~\ref{fig:qualitative} (a--c) shows that the perceptual differences are not explained by sharpness alone. In (a), \method{} recovers the pavement pattern and distant light structures while preserving their geometry. In (b), DMBSR produces a spatially coherent but smoother reconstruction of the vegetation, whereas DeblurDiff sharpens the scene but alters some of the fine grass and shutter-line structure relative to the reference; \method{} preserves both more consistently. In (c), DeblurDiff provides a sharp competing result and \method{} remains more conservative, while DMBSR introduces pronounced directional streaks across the vehicles. On the reference-free Lai examples in (d--f), \method{} produces coherent line drawings, handwritten strokes, and tree structure, whereas several alternatives retain substantial blur or introduce repeated edges. Since these photographs have no sharp references, we treat these observations as qualitative and assess perceived realism through the human study in Sec.~\ref{sec:human_evaluation}.

\begin{table*}[t]
\centering
\footnotesize
\setlength{\tabcolsep}{7.2pt}
\caption{\textbf{Generalization to RealBlur-J and GoPro.}
For cross-benchmark baselines, the RealBlur-J columns use GoPro-trained weights, whereas the GoPro columns use RealBlur-J-trained weights.
\method{} uses the same checkpoint and inference setting on both datasets.
Bold and underlined values denote the best and second-best eligible single-sample results, respectively.
Eligibility requires that neither the evaluated benchmark nor data derived from it were used for training or adaptation; daggered GoPro entries do not satisfy this condition and are shown only for reference.}
\label{tab:main_results}
\begin{tabular}{@{}lcccccccc@{}}
\toprule
 & \multicolumn{4}{c}{RealBlur-J} & \multicolumn{4}{c}{GoPro} \\
\cmidrule(lr){2-5}\cmidrule(lr){6-9}
Method & PSNR$\uparrow$ & SSIM$\uparrow$ & LPIPS$\downarrow$ & DISTS$\downarrow$
       & PSNR$\uparrow$ & SSIM$\uparrow$ & LPIPS$\downarrow$ & DISTS$\downarrow$ \\
\midrule
Blurry input
& 27.68 & 0.8254 & 0.2147 & 0.1542
& 25.64 & 0.7903 & 0.2910 & 0.1767 \\
\midrule
\multicolumn{9}{@{}l}{\textit{Cross-benchmark transfer: GoPro $\rightarrow$ RealBlur-J; RealBlur-J $\rightarrow$ GoPro}} \\
HI-Diff~\cite{chen2023hidiff}
& \underline{29.15} & \textbf{0.8898} & \underline{0.1387} & 0.1050
& 24.11 & 0.8087 & 0.1860 & 0.1161 \\
UFPNet~\cite{fang2023ufpnet}
& \textbf{30.32} & \underline{0.8894} & 0.1395 & 0.1095
& 24.88 & \underline{0.8214} & 0.1716 & 0.1034 \\
EVSSM~\cite{kong2025evssm}
& 27.55 & 0.8547 & 0.1746 & 0.1204
& 24.18 & 0.8170 & \underline{0.1574} & \underline{0.0960} \\
Concertormer~\cite{kuo2025concertormer}
& 28.82 & 0.8778 & 0.1482 & 0.1088
& 24.49\rlap{$^{\dagger}$} & 0.8162\rlap{$^{\dagger}$} & 0.1846\rlap{$^{\dagger}$} & 0.1119\rlap{$^{\dagger}$} \\
FFTformer~\cite{kong2023fftformer} + ID-Blau~\cite{wu2024idblau}
& 24.81 & 0.7763 & 0.2724 & 0.1689
& 22.91\rlap{$^{\dagger}$} & 0.8000\rlap{$^{\dagger}$} & 0.1668\rlap{$^{\dagger}$} & 0.1014\rlap{$^{\dagger}$} \\
Stripformer~\cite{tsai2022stripformer} + ID-Blau~\cite{wu2024idblau}
& 28.93 & 0.8805 & 0.1395 & \underline{0.1041}
& 24.59\rlap{$^{\dagger}$} & 0.8135\rlap{$^{\dagger}$} & 0.1550\rlap{$^{\dagger}$} & 0.0934\rlap{$^{\dagger}$} \\
\addlinespace[2pt]
\multicolumn{9}{@{}l}{\textit{No task-specific training on either evaluation benchmark}} \\
J-MKPD~\cite{carbajal2023jmkpd}
& 28.60 & 0.8725 & 0.1499 & 0.1138
& \underline{26.20} & 0.8205 & 0.1995 & 0.1146 \\
DMBSR~\cite{laroche2023dmbsr}
& 27.96 & 0.8578 & 0.1512 & 0.1150
& 24.54 & 0.7638 & 0.1995 & 0.1098 \\
Blur2Seq~\cite{carbajal2025blur2seq}
& 29.13 & 0.8753 & 0.1615 & 0.1179
& 25.74 & 0.8065 & 0.2361 & 0.1278 \\
DeblurDiff~\cite{kong2025deblurdiff}
& 27.08 & 0.7910 & 0.1496 & 0.1070
& 24.14 & 0.7227 & 0.2232 & 0.1241 \\
\midrule
\multicolumn{9}{@{}l}{\textit{Target-adapted result (reported)}} \\
GMD\textsuperscript{*}~\cite{hu2026gmd}
& 26.88 & 0.7960 & 0.1320 & --
& -- & -- & -- & -- \\
\midrule
\multicolumn{9}{@{}l}{\textit{\method{} (ours; same checkpoint on both datasets)}} \\
\textbf{single sample ($k{=}1$)}
& 29.12 & 0.8628 & \textbf{0.1073} & \textbf{0.0822}
& \textbf{26.93} & \textbf{0.8363} & \textbf{0.1042} & \textbf{0.0536} \\
\addlinespace[1pt]
\multicolumn{9}{@{}l}{\textit{Optional multi-sample inference with the same checkpoint (not ranked)}} \\
mean ($k{=}2$)
& 29.76 & 0.8800 & 0.1053 & 0.0826
& 27.75 & 0.8563 & 0.1063 & 0.0629 \\
median ($k{=}8$)
& 30.05 & 0.8895 & 0.1120 & 0.0903
& 28.51 & 0.8725 & 0.1215 & 0.0781 \\
medoid ($k{=}8$)
& 29.36 & 0.8660 & 0.1062 & 0.0814
& 27.28 & 0.8398 & 0.1020 & 0.0528 \\
\bottomrule
\end{tabular}
\vspace{2pt}

\begin{minipage}{0.99\textwidth}
\scriptsize
\textsuperscript{*}GMD uses unlabeled RealBlur-J observations for target adaptation; its values are reported by the authors because code and weights were unavailable at the time of writing.
\textsuperscript{\textdagger}The released RealBlur-J checkpoint used for this GoPro evaluation was not target-unseen because it had already used GoPro training data.
The Concertormer authors initialize their RealBlur-J checkpoint from a GoPro-trained model, whereas the ID-Blau authors pretrain their FFTformer and Stripformer variants on 10,000 pairs generated from GoPro training images before RealBlur-J fine-tuning.
These cells are excluded from the target-unseen ranking.
\end{minipage}
\end{table*}

Table~\ref{tab:main_results} quantifies the same transfer using the same \method{} checkpoint and inference setting on both datasets. Daggered GoPro cells are displayed for completeness but excluded from the target-unseen ranking because their released checkpoints used GoPro-derived training data. Among checkpoints that use neither training data nor adaptation from the evaluated target, \method{} obtains the best LPIPS and DISTS on both benchmarks. On RealBlur-J, LPIPS decreases from 0.1387 for the next-best eligible checkpoint to 0.1073, and DISTS from 0.1041 to 0.0822. \method{} also improves upon the 0.1320 LPIPS reported by GMD, although GMD adapts to unlabeled RealBlur-J observations. On GoPro, \method{} reaches 0.1042 LPIPS and 0.0536 DISTS, compared with 0.1574 and 0.0960 for the next-best eligible checkpoint. Even the daggered Stripformer+ID-Blau entry, whose training used GoPro-derived data, remains higher at 0.1550 LPIPS and 0.0934 DISTS.

The distortion metrics show a different tradeoff. Cross-benchmark regression models retain higher PSNR and SSIM on RealBlur-J, whereas \method{} leads the eligible single-sample results in both metrics on GoPro. Every released RealBlur-J checkpoint in the cross-benchmark block also falls below the blurry GoPro input in PSNR, while \method{} improves over the input by 1.29~dB. We therefore interpret the overall result as strong perceptual transfer rather than across-the-board distortion superiority. Optional multi-sample inference provides additional operating points: mean and median aggregation favor distortion fidelity, while the reference-free medoid improves all four metrics over a single sample on both datasets. Our primary comparison remains the single-sample setting.

\subsection{Human Evaluation}
\label{sec:human_evaluation}

Reference-based metrics cannot assess the photographs of Lai \etal and may not fully reflect the realism of a generative restoration. We therefore conduct a preliminary preference study with 152 valid participants after excluding duplicate submissions and responses that failed an attention check. Each trial presents the blurred input alongside results from \method{} and a balanced subset of competing methods in counterbalanced positions; participants select the most realistic sharp version. Across the study, competitors include DeblurDiff, DMBSR, HI-Diff, EVSSM, UFPNet, Concertormer, and the ID-Blau variants of FFTformer and Stripformer. The study covers 34 scenes from Lai \etal, REDS~\cite{nah2019reds}, held-out synthetic data, RealBlur-J, and GoPro. Scene and crop selection was completed before inspecting restoration outputs. Full sampling, rival pools, checkpoints, form assignments, interface, exclusion criteria, consent procedure, and review status are provided in the supplement.

Figure~\ref{fig:human_study} shows that \method{} is selected in 86\% of trials on the reference-free Lai photographs illustrated in Fig.~\ref{fig:qualitative} (d--f), 80\% on REDS, and 83\% on held-out synthetic scenes. Against cross-benchmark rivals on RealBlur-J, its preference rate reaches 95\%. As expected, the margin narrows against methods trained on the evaluated benchmark, but \method{} is still selected in 57\% of GoPro trials and 47\% of RealBlur-J trials, both above the 25\% chance rate. These judgments are consistent with the perceptual improvements in Table~\ref{tab:main_results} and extend the evaluation to photographs for which no sharp reference exists.

\begin{figure}[t]
    \centering
    \includegraphics[width=\columnwidth]{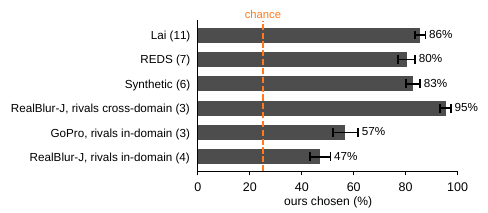}
    \caption{\textbf{Human judgments of realism.}
    Preference rate for \method{} in four-way forced-choice comparisons with 152 valid participants; chance is 25\%.
    Parentheses give the number of scenes in each group.
    ``In-domain'' indicates that the competing methods use weights trained on the evaluated benchmark.
    Error bars show 95\% participant-level bootstrap confidence intervals.}
    \label{fig:human_study}
\end{figure}

\subsection{Kernel-Field Analysis and Control}
\label{sec:field_analysis}

The benchmark results establish blind restoration quality but do not show whether the restorer uses the kernel field rather than deblurring from the observation alone. We therefore keep the observation, checkpoint, and inference settings fixed and change only the field supplied to \method{}. Table~\ref{tab:field_source} compares the learned null code, which provides no blur information, with the field predicted by our estimator and, on held-out synthetic scenes, the exact field used to generate the observation.

\begin{table}[t]
    \centering
    \scriptsize
    \setlength{\tabcolsep}{2.1pt}
    \caption{\textbf{Effect of the kernel field.}
    The field is replaced by the learned null code, predicted by our estimator, or supplied exactly from the simulator.
    ``Improved'' is the percentage of images for which the field reduces LPIPS relative to the null condition.}
    \label{tab:field_source}
    \resizebox{\columnwidth}{!}{%
    \begin{tabular}{@{}llccccc@{}}
        \toprule
        Data & Field & PSNR$\uparrow$ & SSIM$\uparrow$ &
        LPIPS$\downarrow$ & DISTS$\downarrow$ & Improved \\
        \midrule
        Synthetic
        & null      & 23.89 & 0.6833 & 0.2187 & 0.1572 & -- \\
        & estimated & 24.39 & 0.6940 & 0.2005 & 0.1465 & 85\% \\
        & exact     & \textbf{24.98} & \textbf{0.7148}
                    & \textbf{0.1898} & \textbf{0.1394} & 89\% \\
        \midrule
        RealBlur-J
        & null      & 27.41 & 0.8131 & 0.1519 & 0.1034 & -- \\
        & estimated & \textbf{29.12} & \textbf{0.8628}
                    & \textbf{0.1073} & \textbf{0.0822} & 90\% \\
        \bottomrule
    \end{tabular}}
\end{table}

On RealBlur-J, replacing the null condition with the estimated field improves every metric, increasing PSNR by 1.71~dB and reducing LPIPS from 0.1519 to 0.1073; the field improves LPIPS on 90\% of the images. On held-out synthetic scenes, all four metrics improve successively from the null field to the estimated field and then to the exact field. These results show that the restorer uses the supplied degradation information, that the estimator provides useful fields on real blur, and that more accurate field estimation leaves measurable headroom for blind restoration.

We next test whether the field determines which blur is removed rather than acting as generic auxiliary information. In a held-out control experiment, the same observation is formed by applying two blur kernels in sequence. Supplying either kernel in the field asks the model to remove that component while retaining the other. The output is closer to the intended target in 86\% of cases for two orthogonal motion kernels and in every case for a motion kernel combined with defocus. Because the observation, network, and sampling seed are unchanged, this experiment isolates the field as the source of the selected restoration.

Controlled field errors further show how restoration depends on the supplied blur. With the exact field, LPIPS is 0.144. Rotating its kernels by \(10^\circ\) and \(20^\circ\) changes LPIPS to 0.147 and 0.157, whereas rotations of \(45^\circ\) and \(90^\circ\) raise it to 0.288 and 0.369. Thus, the model tolerates modest field errors but degrades as the specified blur becomes inconsistent with the observation. Replacing the field with the impulse code instead leaves the output close to the blurred input: its LPIPS to the sharp target is 0.409, compared with 0.438 for the input itself.

The same control can be applied locally. On synthetic scenes containing a moving foreground and a defocused background, replacing only the background field with the impulse code raises background SSIM to the intended keep target from 0.666 to 0.977, while the foreground remains restored (LPIPS 0.055, compared with 0.063 without the edit). Visual examples of controlled kernel errors, selective removal, and local keep edits are provided in the supplement.

\subsection{Ablation Studies}
\label{sec:ablations}

Table~\ref{tab:field_source} provides an end-to-end ablation of degradation conditioning: replacing the field with the null code degrades every metric, while replacing an estimated field with the exact field yields a further improvement on synthetic scenes. We next test whether the learned kernel language is necessary, rather than using a compact linear representation. On 6,708 held-out simulated kernels with an RMS radius of at least 4 pixels, our 128-dimensional code obtains an \(L_1\) reconstruction error of 0.141 and a median NCC of 0.995, compared with 0.487 and 0.959 for PCA with the same dimensionality. Depending on the metric, PCA requires 512 to 1,024 components to match the reconstruction accuracy of our 128-dimensional code. The advantage persists for kernels with an RMS radius above 16 pixels, for which our code reaches a median NCC of 0.975, compared with 0.950 for 1,024-dimensional PCA. Finally, weighted averages of two kernel codes decode to the corresponding kernel mixtures with a median NCC of 0.984 under the test distribution, supporting their use at spatial transitions in the dense field. Full reconstruction curves, decoded kernels, and mixture evaluations are provided in the supplement.
\vspace{-2mm}
\paragraph{Limitations.}
\method{} cannot recover evidence that has been lost completely. In very small text, faces, or saturated regions, the generative prior may produce plausible but incorrect content. Blind restoration also depends on the estimator: substantial field errors can leave residual blur or steer the output toward an incorrect restoration. Finally, the frozen FLUX prior remains computationally heavier than a feed-forward regressor, requiring iterative sampling and three transformer evaluations per step. Failure cases, runtime, and model size are reported in the supplement.

\section{Conclusion}
We introduced KFiD, which uses a dense, decodable kernel field to connect explicit blur information with a frozen generative prior. Rather than asking the prior to infer both the degradation and missing image content from the observation alone, KFiD separates the image evidence from the blur to be removed. The same restorer accepts either a supplied field or one predicted by our estimator, while field-dependent training makes the requested output depend on this description. Trained only on simulated degradations, KFiD transfers to RealBlur-J and GoPro and achieves the strongest LPIPS and DISTS among methods that transfer across both datasets. Participants in our human study also most often selected KFiD as the most realistic result, including for real photographs without sharp references. Our control experiments additionally show that changing the field predictably changes what the fixed model removes. These results suggest that powerful generative priors can be made more faithful and controllable by keeping their degradation assumption explicit rather than implicit.

\section*{Acknowledgments}
This work was supported in part by the Arnold and Mabel Beckman Foundation under a grant that supports physics-guided imaging and reconstruction research.


{
    \small
    \begin{thebibliography}{66}
\providecommand{\natexlab}[1]{#1}
\providecommand{\url}[1]{\texttt{#1}}
\expandafter\ifx\csname urlstyle\endcsname\relax
  \providecommand{\doi}[1]{doi: #1}\else
  \providecommand{\doi}{doi: \begingroup \urlstyle{rm}\Url}\fi

\bibitem[Agustsson and Timofte(2017)]{agustsson2017div2k}
Eirikur Agustsson and Radu Timofte.
\newblock {NTIRE} 2017 challenge on single image super-resolution: Dataset and study.
\newblock In \emph{CVPR Workshops}, pages 1122--1131, 2017.

\bibitem[{Black Forest Labs}(2024)]{bfl2024flux}
{Black Forest Labs}.
\newblock {FLUX.1}: Official inference repository.
\newblock \url{https://github.com/black-forest-labs/flux}, 2024.

\bibitem[Blau and Michaeli(2018)]{blau2018pdtradeoff}
Yochai Blau and Tomer Michaeli.
\newblock The perception-distortion tradeoff.
\newblock In \emph{CVPR}, 2018.

\bibitem[Brooks et~al.(2023)Brooks, Holynski, and Efros]{brooks2023instructpix2pix}
Tim Brooks, Aleksander Holynski, and Alexei~A. Efros.
\newblock {InstructPix2Pix}: Learning to follow image editing instructions.
\newblock In \emph{CVPR}, pages 18392--18402, 2023.

\bibitem[Carbajal et~al.(2021)Carbajal, Vitoria, Delbracio, Mus{\'e}, and Lezama]{carbajal2021basis}
Guillermo Carbajal, Patricia Vitoria, Mauricio Delbracio, Pablo Mus{\'e}, and Jos{\'e} Lezama.
\newblock Non-uniform blur kernel estimation via adaptive basis decomposition.
\newblock arXiv preprint arXiv:2102.01026, 2021.

\bibitem[Carbajal et~al.(2023)Carbajal, Vitoria, Lezama, and Mus{\'e}]{carbajal2023jmkpd}
Guillermo Carbajal, Patricia Vitoria, Jos{\'e} Lezama, and Pablo Mus{\'e}.
\newblock Blind motion deblurring with pixel-wise kernel estimation via kernel prediction networks.
\newblock \emph{IEEE TCI}, 9:\penalty0 928--943, 2023.

\bibitem[Carbajal et~al.(2025)Carbajal, Almansa, and Mus{\'e}]{carbajal2025blur2seq}
Guillermo Carbajal, Andr{\'e}s Almansa, and Pablo Mus{\'e}.
\newblock {Blur2seq}: Blind deblurring and camera trajectory estimation from a single camera motion-blurred image.
\newblock arXiv preprint arXiv:2510.20539, 2025.

\bibitem[Chen et~al.(2023)Chen, Zhang, Liu, Xia, Gu, Kong, and Yuan]{chen2023hidiff}
Zheng Chen, Yulun Zhang, Ding Liu, Bin Xia, Jinjin Gu, Linghe Kong, and Xin Yuan.
\newblock Hierarchical integration diffusion model for realistic image deblurring.
\newblock In \emph{NeurIPS}, pages 29114--29125, 2023.

\bibitem[Chung et~al.(2023)Chung, Kim, McCann, Klasky, and Ye]{chung2023dps}
Hyungjin Chung, Jeongsol Kim, Michael~T. McCann, Marc~L. Klasky, and Jong~Chul Ye.
\newblock Diffusion posterior sampling for general noisy inverse problems.
\newblock In \emph{ICLR}, 2023.

\bibitem[Deng et~al.(2025)Deng, Wu, Yang, Zhu, Wang, and Wu]{deng2025fluxir}
Junyuan Deng, Xinyi Wu, Yongxing Yang, Congchao Zhu, Song Wang, and Zhenyao Wu.
\newblock Acquire and then adapt: Squeezing out text-to-image model for image restoration.
\newblock In \emph{CVPR}, pages 23195--23206, 2025.

\bibitem[Ding et~al.(2022)Ding, Ma, Wang, and Simoncelli]{ding2020dists}
Keyan Ding, Kede Ma, Shiqi Wang, and Eero~P. Simoncelli.
\newblock Image quality assessment: Unifying structure and texture similarity.
\newblock \emph{IEEE TPAMI}, 44\penalty0 (5):\penalty0 2567--2581, 2022.

\bibitem[Dong et~al.(2026)Dong, Gong, Zuo, Zhao, Dai, Tian, and Ni]{dong2026optical}
Hongji Dong, Huihui Gong, Tanli Zuo, Yu Zhao, Jin Dai, Jingduo Tian, and Kai Ni.
\newblock Optical tolerance-compensated diffusion model for image restoration.
\newblock In \emph{Proceedings of the IEEE/CVF Conference on Computer Vision and Pattern Recognition (CVPR) Findings}, pages 5064--5074, 2026.

\bibitem[Dong et~al.(2020)Dong, Roth, and Schiele]{dong2020dwdn}
Jiangxin Dong, Stefan Roth, and Bernt Schiele.
\newblock Deep {Wiener} deconvolution: {Wiener} meets deep learning for image deblurring.
\newblock In \emph{NeurIPS}, pages 1048--1059, 2020.

\bibitem[Fang et~al.(2023)Fang, Wu, Dong, Li, Wu, and Shi]{fang2023ufpnet}
Zhenxuan Fang, Fangfang Wu, Weisheng Dong, Xin Li, Jinjian Wu, and Guangming Shi.
\newblock Self-supervised non-uniform kernel estimation with flow-based motion prior for blind image deblurring.
\newblock In \emph{CVPR}, pages 18105--18114, 2023.

\bibitem[Fang et~al.(2025)Fang, Wu, Huang, Dong, Dong, Li, and Shi]{fang2025pgdn}
Zhenxuan Fang, Fangfang Wu, Tao Huang, Le Dong, Weisheng Dong, Xin Li, and Guangming Shi.
\newblock Parameterized blur kernel prior learning for local motion deblurring.
\newblock In \emph{CVPR}, pages 23006--23015, 2025.

\bibitem[Fei et~al.(2026)Fei, Ye, Wang, and Zhu]{fei2026lucidflux}
Song Fei, Tian Ye, Lujia Wang, and Lei Zhu.
\newblock Lucidflux: Caption-free universal image restoration via a large-scale diffusion transformer.
\newblock In \emph{International Conference on Learning Representations}, pages 86233--86260, 2026.

\bibitem[Fergus et~al.(2006)Fergus, Singh, Hertzmann, Roweis, and Freeman]{fergus2006removing}
Rob Fergus, Barun Singh, Aaron Hertzmann, Sam~T. Roweis, and William~T. Freeman.
\newblock Removing camera shake from a single photograph.
\newblock \emph{ACM TOG}, 25\penalty0 (3):\penalty0 787--794, 2006.

\bibitem[Gavant et~al.(2011)Gavant, Alacoque, Dupret, and David]{gavant2011physiological}
Fabien Gavant, Laurent Alacoque, Antoine Dupret, and Dominique David.
\newblock A physiological camera shake model for image stabilization systems.
\newblock In \emph{IEEE SENSORS}, pages 1461--1464, 2011.

\bibitem[{Gemma Team}(2026)]{gemmateam2026gemma4}
{Gemma Team}.
\newblock {Gemma} 4 technical report.
\newblock arXiv preprint arXiv:2607.02770, 2026.

\bibitem[Gu et~al.(2019)Gu, Lugmayr, Danelljan, Fritsche, Lamour, and Timofte]{gu2019div8k}
Shuhang Gu, Andreas Lugmayr, Martin Danelljan, Manuel Fritsche, Julien Lamour, and Radu Timofte.
\newblock {DIV8K}: {DIVerse} {8K} resolution image dataset.
\newblock In \emph{ICCV Workshops}, pages 3512--3516, 2019.

\bibitem[Hu et~al.(2022)Hu, Shen, Wallis, Allen-Zhu, Li, Wang, Wang, and Chen]{hu2022lora}
Edward~J. Hu, Yelong Shen, Phillip Wallis, Zeyuan Allen-Zhu, Yuanzhi Li, Shean Wang, Lu Wang, and Weizhu Chen.
\newblock {LoRA}: Low-rank adaptation of large language models.
\newblock In \emph{ICLR}, 2022.

\bibitem[Hu et~al.(2026)Hu, Sahraee-Ardakan, Bansal, Mei, Qi, Milanfar, and Delbracio]{hu2026gmd}
Yuyang Hu, Mojtaba Sahraee-Ardakan, Arpit Bansal, Kangfu Mei, Christian Qi, Peyman Milanfar, and Mauricio Delbracio.
\newblock Generative manifold distillation aligning restoration trajectories with natural image prior.
\newblock In \emph{Computer Vision -- ECCV 2026}, pages 669--687. Springer, 2026.

\bibitem[Hu et~al.(2016)Hu, Yuan, Lin, and Yang]{hu2016inertial}
Zhe Hu, Lu Yuan, Stephen Lin, and Ming-Hsuan Yang.
\newblock Image deblurring using smartphone inertial sensors.
\newblock In \emph{Proceedings of the IEEE Conference on Computer Vision and Pattern Recognition (CVPR)}, pages 1855--1864, 2016.

\bibitem[Kawar et~al.(2022)Kawar, Elad, Ermon, and Song]{kawar2022ddrm}
Bahjat Kawar, Michael Elad, Stefano Ermon, and Jiaming Song.
\newblock Denoising diffusion restoration models.
\newblock In \emph{NeurIPS}, pages 23593--23606, 2022.

\bibitem[Kong et~al.(2023)Kong, Dong, Ge, Li, and Pan]{kong2023fftformer}
Lingshun Kong, Jiangxin Dong, Jianjun Ge, Mingqiang Li, and Jinshan Pan.
\newblock Efficient frequency domain-based transformers for high-quality image deblurring.
\newblock In \emph{CVPR}, pages 5886--5895, 2023.

\bibitem[Kong et~al.(2025{\natexlab{a}})Kong, Dong, Tang, Yang, and Pan]{kong2025evssm}
Lingshun Kong, Jiangxin Dong, Jinhui Tang, Ming-Hsuan Yang, and Jinshan Pan.
\newblock Efficient visual state space model for image deblurring.
\newblock In \emph{CVPR}, pages 12710--12719, 2025{\natexlab{a}}.

\bibitem[Kong et~al.(2025{\natexlab{b}})Kong, Zhang, Zou, Wang, Ren, Wu, Dong, and Pan]{kong2025deblurdiff}
Lingshun Kong, Jiawei Zhang, Dongqing Zou, Fu~Lee Wang, Jimmy~S. Ren, Xiaohe Wu, Jiangxin Dong, and Jinshan Pan.
\newblock {DeblurDiff}: Real-word image deblurring with generative diffusion models.
\newblock In \emph{NeurIPS}, pages 171890--171908, 2025{\natexlab{b}}.

\bibitem[Krishnan and Fergus(2009)]{krishnan2009hyperlaplacian}
Dilip Krishnan and Rob Fergus.
\newblock Fast image deconvolution using hyper-{Laplacian} priors.
\newblock In \emph{NeurIPS}, 2009.

\bibitem[Kuo et~al.(2025)Kuo, Pan, Chien, and Yang]{kuo2025concertormer}
Pin-Hung Kuo, Jinshan Pan, Shao-Yi Chien, and Ming-Hsuan Yang.
\newblock Efficient {Concertormer} for image deblurring and beyond.
\newblock In \emph{ICCV}, pages 14665--14675, 2025.

\bibitem[Lai et~al.(2016)Lai, Huang, Hu, Ahuja, and Yang]{lai2016comparative}
Wei-Sheng Lai, Jia-Bin Huang, Zhe Hu, Narendra Ahuja, and Ming-Hsuan Yang.
\newblock A comparative study for single image blind deblurring.
\newblock In \emph{CVPR}, pages 1701--1709, 2016.

\bibitem[Laroche et~al.(2023)Laroche, Almansa, and Tassano]{laroche2023dmbsr}
Charles Laroche, Andr{\'e}s Almansa, and Matias Tassano.
\newblock Deep model-based super-resolution with non-uniform blur.
\newblock In \emph{WACV}, pages 1797--1808, 2023.

\bibitem[Li et~al.(2023)Li, Zhang, Liang, Cao, Liu, Gong, Zhang, Tang, Liu, Demandolx, Ranjan, Timofte, and Van~Gool]{li2023lsdir}
Yawei Li, Kai Zhang, Jingyun Liang, Jiezhang Cao, Ce Liu, Rui Gong, Yulun Zhang, Hao Tang, Yun Liu, Denis Demandolx, Rakesh Ranjan, Radu Timofte, and Luc Van~Gool.
\newblock {LSDIR}: A large scale dataset for image restoration.
\newblock In \emph{CVPR Workshops}, pages 1775--1787, 2023.

\bibitem[Lim et~al.(2017)Lim, Son, Kim, Nah, and Lee]{lim2017edsr}
Bee Lim, Sanghyun Son, Heewon Kim, Seungjun Nah, and Kyoung~Mu Lee.
\newblock Enhanced deep residual networks for single image super-resolution.
\newblock In \emph{CVPR Workshops}, pages 1132--1140, 2017.

\bibitem[Lin et~al.(2024)Lin, He, Chen, Lyu, Dai, Yu, Qiao, Ouyang, and Dong]{lin2024diffbir}
Xinqi Lin, Jingwen He, Ziyan Chen, Zhaoyang Lyu, Bo Dai, Fanghua Yu, Yu Qiao, Wanli Ouyang, and Chao Dong.
\newblock {DiffBIR}: Toward blind image restoration with generative diffusion prior.
\newblock In \emph{ECCV}, 2024.

\bibitem[Lipman et~al.(2023)Lipman, Chen, Ben-Hamu, Nickel, and Le]{lipman2023flowmatching}
Yaron Lipman, Ricky T.~Q. Chen, Heli Ben-Hamu, Maximilian Nickel, and Matt Le.
\newblock Flow matching for generative modeling.
\newblock In \emph{ICLR}, 2023.

\bibitem[Liu et~al.(2023)Liu, Gong, and Liu]{liu2023rectifiedflow}
Xingchao Liu, Chengyue Gong, and Qiang Liu.
\newblock Flow straight and fast: Learning to generate and transfer data with rectified flow.
\newblock In \emph{ICLR}, 2023.

\bibitem[Liu et~al.(2026)Liu, Zhou, Xu, Cao, Chen, and Zhang]{liu2026fidediff}
Xiaoyang Liu, Zhengyan Zhou, Zihang Xu, Jiezhang Cao, Zheng Chen, and Yulun Zhang.
\newblock {FideDiff}: Efficient diffusion model for high-fidelity image motion deblurring.
\newblock In \emph{ICLR}, 2026.

\bibitem[Long et~al.(2022)Long, Qin, Panteleev, Bissacco, Fujii, and Raptis]{long2022hiertext}
Shangbang Long, Siyang Qin, Dmitry Panteleev, Alessandro Bissacco, Yasuhisa Fujii, and Michalis Raptis.
\newblock Towards end-to-end unified scene text detection and layout analysis.
\newblock In \emph{CVPR}, 2022.

\bibitem[Motorcu and {\c{C}}etin(2026)]{motorcu2026pgcontrolnet}
Hakki Motorcu and M{\"u}jdat {\c{C}}etin.
\newblock {PG}-{ControlNet}: A physics-guided {ControlNet} for generative spatially varying image deblurring.
\newblock In \emph{CVPR Workshops}, pages 2207--2217, 2026.

\bibitem[Mustaniemi et~al.(2019)Mustaniemi, Kannala, S{\"a}rkk{\"a}, Matas, and Heikkil{\"a}]{mustaniemi2019gyro}
Janne Mustaniemi, Juho Kannala, Simo S{\"a}rkk{\"a}, Jiri Matas, and Janne Heikkil{\"a}.
\newblock Gyroscope-aided motion deblurring with deep networks.
\newblock In \emph{Proceedings of the IEEE Winter Conference on Applications of Computer Vision (WACV)}, pages 1914--1922, 2019.

\bibitem[Nagy and O'Leary(1998)]{nagy1998spatiallyvariant}
James~G. Nagy and Dianne~P. O'Leary.
\newblock Restoring images degraded by spatially variant blur.
\newblock \emph{SIAM J. Scientific Computing}, 19\penalty0 (4):\penalty0 1063--1082, 1998.

\bibitem[Nah et~al.(2017)Nah, Kim, and Lee]{nah2017gopro}
Seungjun Nah, Tae~Hyun Kim, and Kyoung~Mu Lee.
\newblock Deep multi-scale convolutional neural network for dynamic scene deblurring.
\newblock In \emph{CVPR}, 2017.

\bibitem[Nah et~al.(2019)Nah, Baik, Hong, Moon, Son, Timofte, and Lee]{nah2019reds}
Seungjun Nah, Sungyong Baik, Seokil Hong, Gyeongsik Moon, Sanghyun Son, Radu Timofte, and Kyoung~Mu Lee.
\newblock {NTIRE} 2019 challenge on video deblurring and super-resolution: Dataset and study.
\newblock In \emph{CVPR Workshops}, pages 1996--2005, 2019.

\bibitem[Quan et~al.(2021)Quan, Wu, and Ji]{quan2021gkmnet}
Yuhui Quan, Zicong Wu, and Hui Ji.
\newblock {Gaussian} kernel mixture network for single image defocus deblurring.
\newblock In \emph{NeurIPS}, 2021.

\bibitem[Quan et~al.(2023)Quan, Wu, and Ji]{quan2023nrknet}
Yuhui Quan, Zicong Wu, and Hui Ji.
\newblock {Neumann} network with recursive kernels for single image defocus deblurring.
\newblock In \emph{CVPR}, pages 5754--5763, 2023.

\bibitem[Rim et~al.(2020)Rim, Lee, Won, and Cho]{rim2020realblur}
Jaesung Rim, Haeyun Lee, Jucheol Won, and Sunghyun Cho.
\newblock Real-world blur dataset for learning and benchmarking deblurring algorithms.
\newblock In \emph{ECCV}, pages 184--201, 2020.

\bibitem[Rim et~al.(2022)Rim, Kim, Kim, Lee, Lee, and Cho]{rim2022rsblur}
Jaesung Rim, Geonung Kim, Jungeon Kim, Junyong Lee, Seungyong Lee, and Sunghyun Cho.
\newblock Realistic blur synthesis for learning image deblurring.
\newblock In \emph{ECCV}, pages 487--503, 2022.

\bibitem[Rombach et~al.(2022)Rombach, Blattmann, Lorenz, Esser, and Ommer]{rombach2022ldm}
Robin Rombach, Andreas Blattmann, Dominik Lorenz, Patrick Esser, and Bj{\"o}rn Ommer.
\newblock High-resolution image synthesis with latent diffusion models.
\newblock In \emph{CVPR}, pages 10674--10685, 2022.

\bibitem[Schuler et~al.(2013)Schuler, Burger, Harmeling, and Sch{\"o}lkopf]{schuler2013mlnonblind}
Christian~J. Schuler, Harold~Christopher Burger, Stefan Harmeling, and Bernhard Sch{\"o}lkopf.
\newblock A machine learning approach for non-blind image deconvolution.
\newblock In \emph{CVPR}, pages 1067--1074, 2013.

\bibitem[Sim{\'e}oni et~al.(2026)Sim{\'e}oni, Vo, Seitzer, Baldassarre, Oquab, Jose, Khalidov, Szafraniec, Yi, Ramamonjisoa, Massa, Haziza, Wehrstedt, Wang, Darcet, Moutakanni, Sentana, Roberts, Vedaldi, Tolan, Brandt, Couprie, Mairal, Jegou, Labatut, and Bojanowski]{simeoni2025dinov3}
Oriane Sim{\'e}oni, Huy~V. Vo, Maximilian Seitzer, Federico Baldassarre, Maxime Oquab, Cijo Jose, Vasil Khalidov, Marc Szafraniec, Seung~Eun Yi, Michael Ramamonjisoa, Francisco Massa, Daniel Haziza, Luca Wehrstedt, Jianyuan Wang, Timoth{\'e}e Darcet, Th{\'e}o Moutakanni, Leonel Sentana, Claire Roberts, Andrea Vedaldi, Jamie Tolan, John Brandt, Camille Couprie, Julien Mairal, Herve Jegou, Patrick Labatut, and Piotr Bojanowski.
\newblock {DINOv3}.
\newblock \emph{Transactions on Machine Learning Research}, 2026.

\bibitem[Sun et~al.(2019)Sun, Karatzas, Chan, Jin, Ni, Chng, Liu, Luo, Ng, Han, Ding, and Liu]{sun2019lsvt}
Yipeng Sun, Dimosthenis Karatzas, Chee~Seng Chan, Lianwen Jin, Zihan Ni, Chee-Kheng Chng, Yuliang Liu, Canjie Luo, Chun~Chet Ng, Junyu Han, Errui Ding, and Jingtuo Liu.
\newblock {ICDAR} 2019 competition on large-scale street view text with partial labeling -- {RRC-LSVT}.
\newblock In \emph{ICDAR}, pages 1557--1562, 2019.

\bibitem[Tan et~al.(2025)Tan, Liu, Yang, Xue, and Wang]{tan2024ominicontrol}
Zhenxiong Tan, Songhua Liu, Xingyi Yang, Qiaochu Xue, and Xinchao Wang.
\newblock {OminiControl}: Minimal and universal control for diffusion transformer.
\newblock In \emph{ICCV}, pages 14940--14950, 2025.

\bibitem[Tsai et~al.(2022)Tsai, Peng, Lin, Tsai, and Lin]{tsai2022stripformer}
Fu-Jen Tsai, Yan-Tsung Peng, Yen-Yu Lin, Chung-Chi Tsai, and Chia-Wen Lin.
\newblock {Stripformer}: Strip transformer for fast image deblurring.
\newblock In \emph{ECCV}, pages 146--162, 2022.

\bibitem[Whyte et~al.(2012)Whyte, Sivic, Zisserman, and Ponce]{whyte2012nonuniform}
Oliver Whyte, Josef Sivic, Andrew Zisserman, and Jean Ponce.
\newblock Non-uniform deblurring for shaken images.
\newblock \emph{IJCV}, 98\penalty0 (2):\penalty0 168--186, 2012.

\bibitem[Wu et~al.(2024)Wu, Tsai, Peng, Tsai, Lin, and Lin]{wu2024idblau}
Jia-Hao Wu, Fu-Jen Tsai, Yan-Tsung Peng, Chung-Chi Tsai, Chia-Wen Lin, and Yen-Yu Lin.
\newblock {ID}-{Blau}: Image deblurring by implicit diffusion-based {reBLurring} {AUgmentation}.
\newblock In \emph{CVPR}, pages 25847--25856, 2024.

\bibitem[Xie et~al.(2021)Xie, Wang, Yu, Anandkumar, Alvarez, and Luo]{xie2021segformer}
Enze Xie, Wenhai Wang, Zhiding Yu, Anima Anandkumar, Jose~M. Alvarez, and Ping Luo.
\newblock {SegFormer}: Simple and efficient design for semantic segmentation with transformers.
\newblock In \emph{NeurIPS}, 2021.

\bibitem[Yang et~al.(2025)Yang, Rim, Lee, Baek, and Cho]{yang2025gyrodeblur}
Heemin Yang, Jaesung Rim, Seungyong Lee, Seung-Hwan Baek, and Sunghyun Cho.
\newblock Gyro-based neural single image deblurring.
\newblock In \emph{Proceedings of the IEEE/CVF Conference on Computer Vision and Pattern Recognition (CVPR)}, pages 23111--23120, 2025.

\bibitem[Yang et~al.(2024)Yang, Kang, Huang, Zhao, Xu, Feng, and Zhao]{yang2024depthanythingv2}
Lihe Yang, Bingyi Kang, Zilong Huang, Zhen Zhao, Xiaogang Xu, Jiashi Feng, and Hengshuang Zhao.
\newblock Depth anything {V2}.
\newblock In \emph{NeurIPS}, 2024.

\bibitem[Yao et~al.(2012)Yao, Bai, Liu, Ma, and Tu]{yao2012msratd500}
Cong Yao, Xiang Bai, Wenyu Liu, Yi Ma, and Zhuowen Tu.
\newblock Detecting texts of arbitrary orientations in natural images.
\newblock In \emph{CVPR}, pages 1083--1090, 2012.

\bibitem[Yu et~al.(2024)Yu, Gu, Li, Hu, Kong, Wang, He, Qiao, and Dong]{yu2024supir}
Fanghua Yu, Jinjin Gu, Zheyuan Li, Jinfan Hu, Xiangtao Kong, Xintao Wang, Jingwen He, Yu Qiao, and Chao Dong.
\newblock Scaling up to excellence: Practicing model scaling for photo-realistic image restoration in the wild.
\newblock In \emph{CVPR}, pages 25669--25680, 2024.

\bibitem[Zamir et~al.(2021)Zamir, Arora, Khan, Hayat, Khan, Yang, and Shao]{zamir2021mprnet}
Syed~Waqas Zamir, Aditya Arora, Salman Khan, Munawar Hayat, Fahad~Shahbaz Khan, Ming-Hsuan Yang, and Ling Shao.
\newblock Multi-stage progressive image restoration.
\newblock In \emph{CVPR}, pages 14816--14826, 2021.

\bibitem[Zamir et~al.(2022)Zamir, Arora, Khan, Hayat, Khan, and Yang]{zamir2022restormer}
Syed~Waqas Zamir, Aditya Arora, Salman Khan, Munawar Hayat, Fahad~Shahbaz Khan, and Ming-Hsuan Yang.
\newblock {Restormer}: Efficient transformer for high-resolution image restoration.
\newblock In \emph{CVPR}, pages 5718--5729, 2022.

\bibitem[Zhang et~al.(2023)Zhang, Rao, and Agrawala]{zhang2023controlnet}
Lvmin Zhang, Anyi Rao, and Maneesh Agrawala.
\newblock Adding conditional control to text-to-image diffusion models.
\newblock In \emph{ICCV}, pages 3813--3824, 2023.

\bibitem[Zhang et~al.(2018)Zhang, Isola, Efros, Shechtman, and Wang]{zhang2018lpips}
Richard Zhang, Phillip Isola, Alexei~A. Efros, Eli Shechtman, and Oliver Wang.
\newblock The unreasonable effectiveness of deep features as a perceptual metric.
\newblock In \emph{CVPR}, 2018.

\bibitem[Zhang et~al.(2025)Zhang, Yuan, Song, Wang, and Liu]{zhang2025easycontrol}
Yuxuan Zhang, Yirui Yuan, Yiren Song, Haofan Wang, and Jiaming Liu.
\newblock {EasyControl}: Adding efficient and flexible control for diffusion transformer.
\newblock In \emph{Proceedings of the IEEE/CVF International Conference on Computer Vision (ICCV)}, pages 19513--19524, 2025.

\bibitem[Zhu et~al.(2023)Zhu, Zhang, Liang, Cao, Wen, Timofte, and {Van Gool}]{zhu2023diffpir}
Yuanzhi Zhu, Kai Zhang, Jingyun Liang, Jiezhang Cao, Bihan Wen, Radu Timofte, and Luc {Van Gool}.
\newblock Denoising diffusion models for plug-and-play image restoration.
\newblock In \emph{CVPR Workshops}, pages 1219--1229, 2023.

\end{thebibliography}

}
\end{document}


\setcounter{page}{12}
\maketitle
\appendix
\renewcommand{\thefigure}{S\arabic{figure}}
\renewcommand{\thetable}{S\arabic{table}}
\renewcommand{\theequation}{S\arabic{equation}}

Sec.~\ref{supp:simulation} first describes the simulator and the field-dependent supervision of Sec.~\ref*{sec:simulation}, since the later sections use its kernels and training data.
Sec.~\ref{supp:kernel_language} gives the evidence for the learned kernel language of Sec.~\ref*{sec:kernel_language} and the ablation of Sec.~\ref*{sec:exp_ablation}; Secs.~\ref{supp:restorer} and~\ref{supp:estimator} detail the restorer and the kernel-field estimator of Sec.~\ref*{sec:adapters}.
Sec.~\ref{supp:evaluation} gives the evaluation protocol of Sec.~\ref*{sec:exp_setup}, Sec.~\ref{supp:benchmark} the full benchmark results behind Table~\ref*{tab:main_benchmark}, Sec.~\ref{supp:human} the human study of Sec.~\ref*{sec:exp_human}, and Sec.~\ref{supp:field_control} the field analysis and control experiments of Sec.~\ref*{sec:exp_control}.
Sec.~\ref{supp:limitations} reports the computational cost and the limitations.

\FloatBarrier\section{Simulation and Field-Dependent Supervision}\label{supp:simulation}\label{supp:S4}\label{supp:L}

The restorer and kernel-field estimator are trained only on source photographs degraded by our simulator (Secs.~\ref*{sec:simulation} and~\ref*{sec:exp_setup}).
Starting from a source photograph $x$, the simulator produces a processed observation $y$ and an exact field $z$ for the blur it adds; here, exact does not include any native blur already present in $x$.
The restorer is supervised with a target determined by $z$, whereas the estimator is supervised to predict $z$ from $y$.
Sec.~\ref{supp:L_overview} summarizes the pipeline, Sec.~\ref{supp:L_partial} explains how native blur, partial removal, and keep make the correct restoration depend on $z$, and the remaining subsections detail the data and forward model.

\subsection{Data Generation Pipeline}\label{supp:pipeline}\label{supp:L_overview}

\begin{figure*}[t]
\centering
\includegraphics[width=\textwidth]{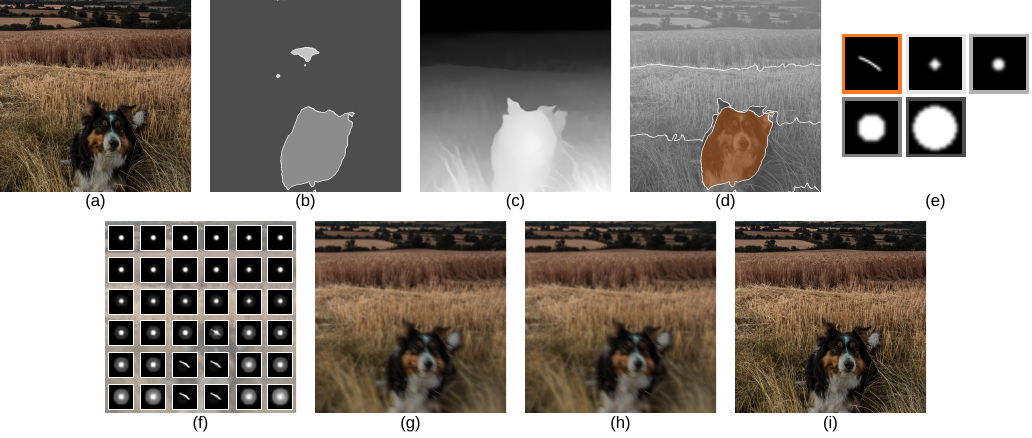}
\caption{\textbf{One photograph through the data engine.}
(a)~A source training crop; (b)~its segmentation and (c)~its relative depth (brighter is nearer), computed once per photograph.
(d)~The layout, here the hybrid one: a foreground (orange) over depth levels of the background (darker means more blur).
(e)~One kernel per region.
(f)~The kernel field, decoded at a $6{\times}6$ grid of points.
(g)~The blur, rendered in linear light region by region.
(h)~The input, after sensor noise and camera processing.
(i)~The target, here the source image, since this draw has no partial-removal or impulse-coded keep instruction; (f), (h) and (i) form one training pair.
Kernels are drawn white on black with a square-root display; the photograph and the random seed were fixed before rendering.}
\label{fig:supp_L_pipeline}
\end{figure*}

Every training pair is made on the fly, in seven steps that Fig.~\ref{fig:supp_L_pipeline} follows on one photograph; the subsections below first explain the supervision and then detail the components of this pipeline.
\begin{enumerate}\setlength\itemsep{0pt}
\item A source photograph is drawn, and a crop is taken with a margin of 40 pixels of real image content on every side (Sec.~\ref{supp:L_sources}).
\item Segmentation and depth maps, computed once per photograph, are cut to the same window.
\item A layout splits the crop into regions: objects, segments, depth levels, or the whole frame (Sec.~\ref{supp:L_layouts}).
\item Each region draws a kernel, of one shape family and one size (Sec.~\ref{supp:L_kernels}).
\item The blur is rendered in linear light, each region with its own kernel, and the kernel field is formed from the regions' codes with the same weights (Sec.~\ref{supp:L_rendering}).
\item Sensor noise and camera processing are applied to the input alone (Sec.~\ref{supp:L_camera}).
\item The restoration target is determined by the field: normally the source image; partial-removal examples retain one of two simulated blurs, the impulse code asks that a region's simulated blur be preserved, and saturated regions are not required to recover information absent from $y$ (Sec.~\ref{supp:L_partial}).
\end{enumerate}
The margin is cut away after rendering, so every pixel of the input is blurred by its full kernel; validation crops keep one fixed draw per photograph.

\subsection{Field-Dependent Targets}\label{supp:partial_keep}\label{supp:L_partial}

\begin{figure*}[tbp]
\centering
\includegraphics[width=\textwidth]{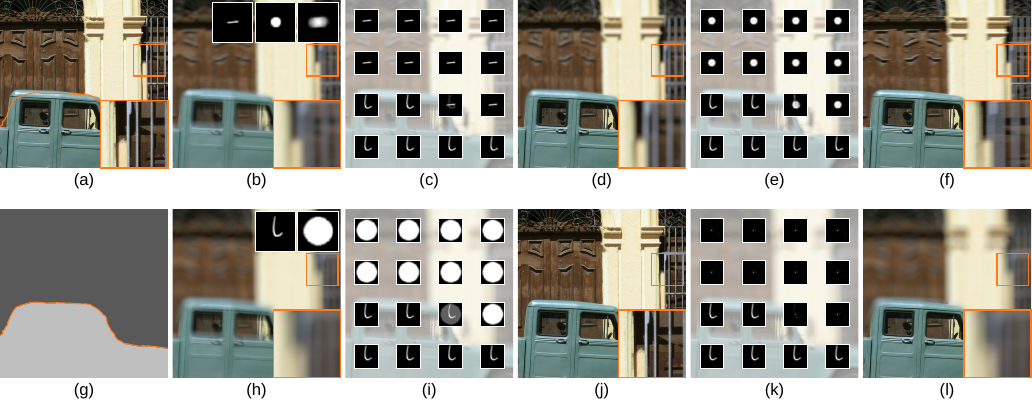}
\caption{\textbf{Partial removal and keep} on a held-out photograph of a pickup truck.
Top, partial removal: the background of source image (a) is blurred by a streak $K_1$ followed by a disk $K_2$, producing the shared input (b).
Field (c) asks to remove $K_1$, so target (d) retains only $K_2$; field (e) asks to remove $K_2$, so target (f) retains only $K_1$.
Thus, (c,\,d) and (e,\,f) use the same input and differ only in the requested removal.
Bottom, keep: (g)~the truck and background regions; (h)~their shared input, with a shaken truck and defocused background.
The normal field (i) contains each region's kernel and gives target (j), in which both simulated blurs are removed.
Field (k) instead places the impulse code on the background, giving target (l), in which the truck is restored but the background defocus is retained.
Fields show kernels decoded at a $4{\times}4$ grid; no noise or camera processing is applied in this illustration.}
\label{fig:supp_L_partial}
\end{figure*}

KFiD is trained to remove the blur named by the field, not to sharpen every blurred structure in the observation (Sec.~\ref*{sec:simulation}).
If every target were globally sharp, the observation alone would often determine the answer and the restorer could learn to ignore the field.
We instead use three forms of field-dependent supervision: native blur, partial removal, and keep (Fig.~\ref{fig:supp_L_partial}).

\paragraph{Native blur.}
Source photographs may already contain blur, such as bokeh or a moving subject.
The field describes only the blur added by the simulator, so the target preserves any native blur in the source; the model must remove the degradation specified by the field rather than every blur it sees.

\paragraph{Partial removal.}
On 20\% of the training samples (identity layouts excepted), the largest region is blurred by $K_1$ and then $K_2$, and the sample enters the batch twice with the same input.
In copy A the field names $K_1$ and the target is $K_2 \ast x$; in copy B the field names $K_2$ and the target is $K_1 \ast x$.
The pair is a streak followed by a defocus disk (75\%) or a camera-shake trajectory followed by a streak (25\%), accepted when neither kernel removes too much of the image's spectrum and two directional kernels differ by at least $60^\circ$.
Partial-removal samples never drop the image or field and never receive an estimated field, because their target depends on the exact kernel named.

\paragraph{Keep.}
Every region except the partial-removal region is assigned a keep instruction with probability 0.08.
It is blurred as usual, but its field contains the impulse-kernel code and its target retains the simulated blur without the input noise.
Thus, the same kind of blurred region can appear with its own kernel and a target from which the simulated blur is removed, or with the impulse code and a target that retains it.
The field tests of Sec.~\ref*{sec:exp_control} probe partial removal and keep at inference (Sec.~\ref{supp:D}).

\subsection{Source Photographs}\label{supp:sources}\label{supp:L_sources}

\begin{table*}[t]
\centering
\small
\setlength{\tabcolsep}{5pt}
\begin{tabular}{@{}l r r r r r@{}}
\toprule
 & \multicolumn{3}{c}{Photographs} & \multicolumn{1}{c}{Screened by Gemma} & Used by \\
\cmidrule(lr){2-4}\cmidrule(lr){5-5}\cmidrule(l){6-6}
Source & total & train & val & judged sharp & estimator \\
\midrule
DIV2K~\cite{agustsson2017div2k}     & 800       & 760       & 40      & 590 (74\%)       & 558          \\
Flickr2K~\cite{lim2017edsr}         & 2{,}650   & 2{,}518   & 132     & 1{,}925 (73\%)   & 1{,}821      \\
DIV8K~\cite{gu2019div8k}            & 1{,}500   & 1{,}425   & 75      & 1{,}184 (79\%)   & 1{,}126      \\
LSDIR~\cite{li2023lsdir}            & 84{,}991  & 80{,}741  & 4{,}250 & 75{,}938 (89\%)  & 72{,}004     \\
HierText~\cite{long2022hiertext}    & 8{,}281   & 7{,}867   & 414     & 5{,}914 (71\%)   & 5{,}624      \\
MSRA-TD500~\cite{yao2012msratd500}  & 500       & 475       & 25      & 178 (36\%)       & \na          \\
LSVT~\cite{sun2019lsvt}             & 4{,}415   & 4{,}194   & 221     & 3{,}740 (85\%)   & 3{,}556      \\
\midrule
Total                               & 103{,}137 & 97{,}980 & 5{,}157 & 89{,}469 (87\%) & 84{,}689 \\
\bottomrule
\end{tabular}
\caption{\textbf{Source photographs.}
\emph{Train}/\emph{val}: the fixed split of each source.
\emph{Judged sharp}: Gemma answered NO (no noticeable blur) with HIGH confidence; the share is of all photographs in that source.
\emph{Estimator}: training photographs judged sharp, the estimator's whole training set (no MSRA-TD500).
The deblurring model uses the training photographs from all listed sources.}
\label{tab:supp_L_sources}
\end{table*}

\begin{figure*}[t]
\centering
\includegraphics[width=0.672\textwidth]{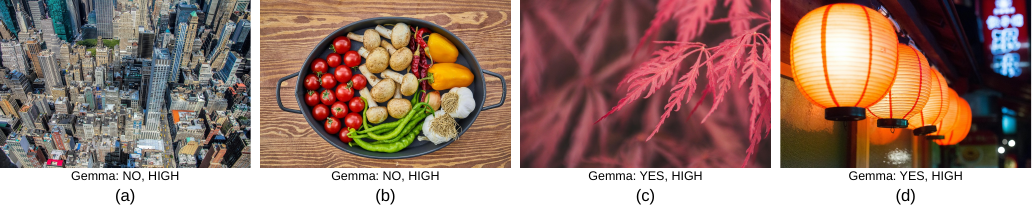}\hfill
\includegraphics[width=0.303\textwidth]{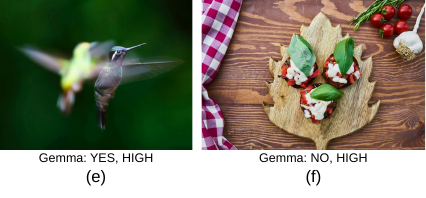}
\caption{\textbf{Blur screening and prompt filtering.}
(a,\,b)~Photographs classified as containing no noticeable blur; (c,\,d)~examples flagged for defocus.
The labels summarize Gemma's binary answer and confidence.
(e,\,f)~Conservative prompt filtering: a caption describing motion-blurred wings is removed because it contains ``blurred'', while a sharp photograph loses a sentence containing ``grain''.
These examples illustrate the screening and filtering rules rather than measure their accuracy.}
\label{fig:supp_L_screening}
\end{figure*}

The source photographs (Table~\ref{tab:supp_L_sources}) are general scenes at high resolution and scene text, which covers small text; photographs below a minimum size are left out, and the deblurring model trains on the remaining \upd{97{,}980}.
Many hold blur of their own, such as bokeh or a moving subject.
A vision-language model, Gemma~4~\cite{gemmateam2026gemma4}, is asked whether each photograph contains any noticeable blur (motion, camera shake, defocus or out-of-focus regions); it is \emph{judged sharp} when the answer is NO with HIGH confidence, and a subset of these was inspected manually.
The question is strict on purpose, so that between 36\% (MSRA-TD500) and 89\% (LSDIR) of a source is judged sharp.
As Sec.~\ref{supp:L_partial} explains, photographs with native blur remain valid for the restorer because the target preserves blur not specified by $z$.
The estimator has a different objective.
It must explain the blur visible in $y$ with $z$; if the source photograph were already blurred, the simulator's exact field would omit that blur and provide incomplete supervision.
We therefore train the restorer on all source photographs but restrict the estimator to those judged sharp.

The same vision--language model writes the text prompts: it captions the training photographs of every source in three styles, a detailed paragraph, a brief one and a list of tags, with prompts that forbid comments on quality, focus and blur.
A filter then removes any sentence or tag that still contains a word such as \emph{blur, bokeh, defocus, focus, sharp, noise} or \emph{grain} (Fig.~\ref{fig:supp_L_screening}e,\,f), so that the model learns the blur from the field and the image, not the prompt; 10\% of the prompts are empty.
We sample crop shapes $512{\times}512$, $512{\times}896$, $896{\times}512$, $768{\times}768$, $512{\times}1024$, and $1024{\times}512$ with probabilities 0.40, 0.10, 0.10, 0.12, 0.14, and 0.14, respectively.
Crops larger than $512{\times}512$ are taken at native resolution and never upscaled; for $512{\times}512$, a photograph whose shorter side is below 625 pixels is upscaled to fit (mostly LSDIR).
Each source holds out the last 5\% of its photographs in sorted file-name order.

\subsection{Kernel Families and Sampling}\label{supp:families}\label{supp:L_kernels}

\begin{figure*}[!t]
\centering
\includegraphics[width=\textwidth]{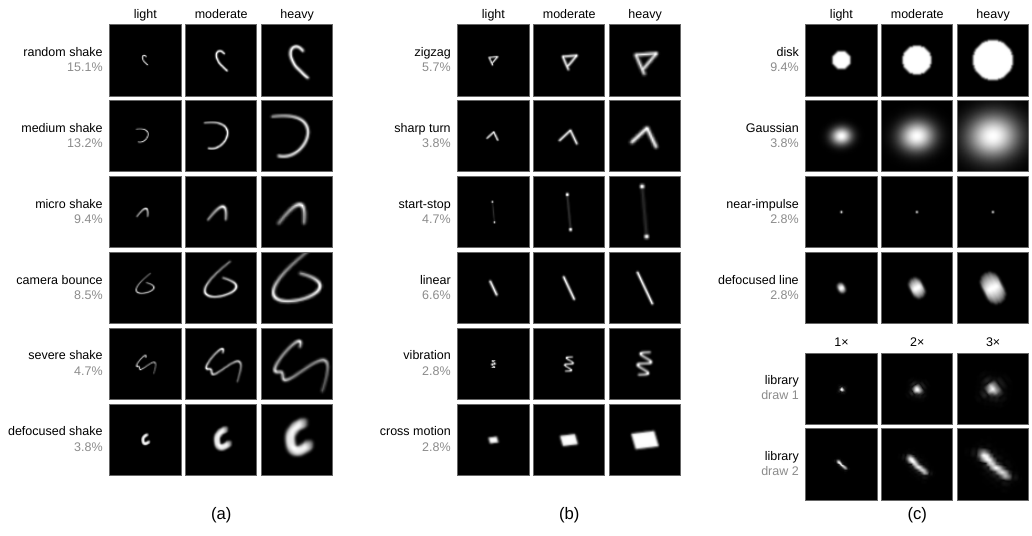}
\caption{\textbf{Kernel families and severity levels.}
(a)~Camera shake, (b)~other motion paths and (c)~defocus and softness, one row per family with its share of the family draws: one draw of the family's shape at the light, moderate and heavy levels, with $s$ at the same relative position inside each level's range.
The fourth level, micro, gives kernels only a few pixels wide and is not shown.
Bottom of (c):~two pre-generated physiological camera-shake kernels from the library, each enlarged $1{\times}$, $2{\times}$ and $3{\times}$; the enlargement, drawn in $[1, 3]$, replaces the severity levels for the library.
Every panel shows the full $65{\times}65$ frame, white on black, with square-root intensity; in training the frame is drawn per sample from 25 to 65 pixels, and all sizes scale with it.}
\label{fig:supp_L_families}
\end{figure*}

\begin{table*}[t]
\centering
\footnotesize
\setlength{\tabcolsep}{5pt}
\begin{tabular}{@{}>{\raggedright\arraybackslash}p{2.8cm} >{\raggedright\arraybackslash}p{3.0cm} >{\raggedright\arraybackslash}p{9.2cm}@{}}
\toprule
Group & Family & Construction \\
\midrule
\multirow[t]{6}{2.8cm}{Camera shake}
& random shake & random walk with intensity following dwell time \\
& micro shake & smooth path through 3 random points \\
& medium shake & smooth path through 3--4 random points \\
& camera bounce & smooth, larger-extent path through 3--4 random points \\
& severe shake & smooth path through 5--7 random points \\
& defocused shake & random shake convolved with a small disk \\
\midrule
\multirow[t]{6}{2.8cm}{Other motion paths}
& linear & uniform straight streak at an arbitrary orientation \\
& zigzag & 2--4 straight legs with large turns \\
& sharp turn & 2-leg zigzag \\
& start--stop & straight path with 85\% of its mass at the endpoints \\
& vibration & 1--3 wave cycles along a line \\
& cross motion & two approximately perpendicular streaks \\
\midrule
\multirow[t]{4}{2.8cm}{Defocus and softness}
& disk & disk with a soft rim \\
& Gaussian & anisotropic Gaussian at an arbitrary orientation \\
& near-impulse & narrow Gaussian representing negligible blur \\
& defocused line & straight streak convolved with a disk of matched strength \\
\midrule
Physiological camera shake
& physiological library & pre-generated physiological camera-shake kernels based on the model of Gavant \etal~\cite{gavant2011physiological}; selected before generated-family sampling with probability 0.15, enlarged $[1,3]{\times}$, rotated, and flipped \\
\bottomrule
\end{tabular}

\vspace{6pt}
\begin{tabular}{@{}lcc@{}}
\toprule
Severity & Sampling probability & Scale draw \\
\midrule
Micro    & 0.20 & $s \sim \mathcal{U}(0.06, 0.16)$ \\
Light    & 0.15 & $s \sim \mathcal{U}(0.22, 0.45)$ \\
Moderate & 0.35 & $s \sim \mathcal{U}(0.45, 0.72)$ \\
Heavy    & 0.30 & $s \sim \mathcal{U}(0.72, 1.00)$ \\
\bottomrule
\end{tabular}
\caption{\textbf{Kernel families and severity sampling.}
Top: definitions of the generated kernel families and the physiological camera-shake library.
Bottom: for each generated kernel, a severity level is first selected according to the sampling probabilities; the dimensionless scale $s$ is then drawn uniformly from the corresponding interval and determines kernel extent as described below.
Figure~\ref{fig:supp_L_families} shows representative kernels and the sampling share of each generated family.}
\label{tab:supp_L_families}
\end{table*}

A region draws its kernel from 16 generated families, at four severity levels, or from a library of pre-generated physiological camera-shake kernels.
The kernels thus fall into shape groups, camera shake, other motion paths, defocus and softness, and physiological camera shake (Fig.~\ref{fig:supp_L_families}, Table~\ref{tab:supp_L_families} top), and into size groups, the severity levels and the kernel frame (Table~\ref{tab:supp_L_families} bottom).
Each sample first draws a square kernel frame of 25, 35, 45, 55 or 65 pixels (probabilities .12, .18, .28, .27, .15), and every kernel size is a fraction of it.
Kernels are non-negative, sum to one, are centred on their center of mass, and are zero-padded to $65{\times}65$ for the kernel code.
The random shake follows the camera-shake model of Boracchi and Foi~\cite{boracchi2012modeling}, as implemented for DeblurGAN~\cite{kupyn2018deblurgan}; the near-impulse kernel stands for a region with negligible blur.
A region that draws from the full table takes a library kernel with probability 0.15, and otherwise a family with the shares in Fig.~\ref{fig:supp_L_families}.
The library holds 100,588 pre-generated physiological camera-shake kernels based on the model of Gavant~\etal~\cite{gavant2011physiological}, $11{\times}11$ to $33{\times}31$ pixels (median $17{\times}17$), with 98,576 used for training and 2,012 for validation.
Each draw is enlarged by a factor in $[1, 3]$, which takes the place of the severity levels, then rotated, flipped, shifted by up to two pixels and re-centred.

Every generated kernel draws one of four severity levels and then a scale $s$ uniformly within its range (Table~\ref{tab:supp_L_families}, bottom).
Straight and cross-motion kernels take length $0.5\,s\,k$, disks take radius $0.28\,s\,k$, and Gaussians take standard deviation $0.20\,s\,k$, where $k$ is the sampled kernel-frame size.
The other generated families are rescaled from their natural extent, which the moderate level roughly preserves, unless more than 8\% of the mass would leave the frame; near-impulse and library kernels do not use $s$.
The weakest level makes every family produce kernels of a few pixels, the size of much real blur; the depth layouts raise any scale below 0.30 to 0.30.

The next subsection describes how these kernels are assigned across each image.

\subsection{Spatial Layouts}\label{supp:layouts}\label{supp:L_layouts}

\begin{figure*}[t]
\centering
\includegraphics[width=0.8\textwidth]{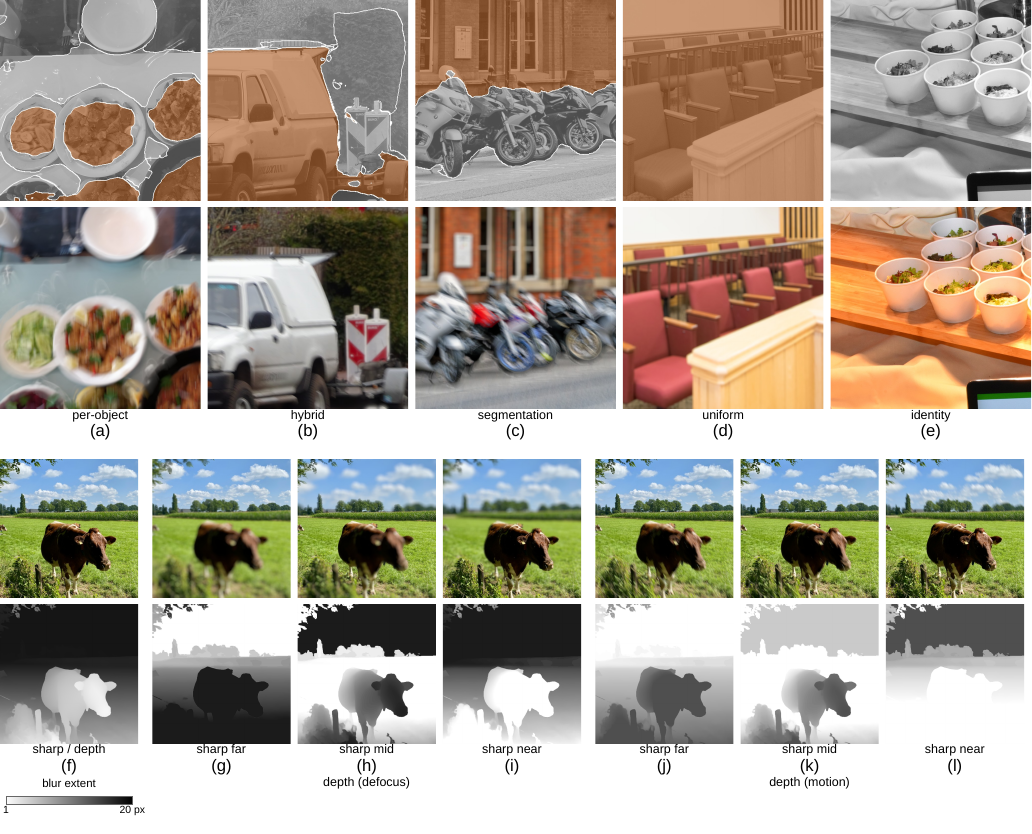}
\caption{\textbf{The seven layouts.}
(a--e)~One photograph per layout. Top: its regions, shaded in grey and outlined in white, one region orange; bottom: the blurred input of the same draw.
(a)~Per-object: the largest objects (orange: the largest) take motion kernels, and the rest of the crop takes a kernel of any family.
(b)~Hybrid: foreground objects (orange) take a motion kernel, over depth levels of the rest with defocus disks.
(c)~Segmentation: the largest segment (orange) takes a defocus kernel, and the other segments take motion kernels.
(d)~Uniform: one kernel of any family. (e)~Identity: no blur.
(f)~A sharp crop and its depth map (bright: near).
(g--l)~The two depth layouts on (f), at the heaviest severity, with the sharp band far, mid, or near: defocus disks (g--i) and one camera-motion kernel (j--l). Top: blurred input; bottom: blur extent per pixel.
Objects are segments of the class map. Inputs are shown without sensor noise or camera processing; seeds are fixed before rendering.}
\label{fig:supp_L_layouts}
\end{figure*}

A layout assigns kernels from Sec.~\ref{supp:L_kernels} across the image (Fig.~\ref{fig:supp_L_layouts}).
SegFormer-b0~\cite{xie2021segformer}, trained on ADE20K~\cite{zhou2017ade20k}, provides a semantic label map, and Depth-Anything-V2-Small~\cite{yang2024depthanythingv2} provides relative depth.
Depending on the layout, kernels are assigned to selected foreground regions, semantic regions, depth bands, or the whole image.
Pixels outside the selected foreground regions form the background, which need not be connected.
Foreground and semantic regions have binary weights, depth levels overlap, and the renderer normalizes their weights to sum to one.

\begin{table*}[t]
\centering
\footnotesize
\setlength{\tabcolsep}{4pt}
\resizebox{0.94\textwidth}{!}{%
\begin{tabular}{@{}lccccccc@{}}
\toprule
Source group & Per-object & Hybrid & Depth defocus & Segmentation & Depth motion & Uniform & Identity \\
\midrule
General images & 0.26 & 0.24 & 0.14 & 0.12 & 0.10 & 0.10 & 0.04 \\
Scene text & -- & 0.14 & 0.10 & 0.08 & 0.20 & 0.42 & 0.06 \\
\bottomrule
\end{tabular}}
\caption{\textbf{Layout sampling probabilities.} Rows sum to one; the per-object layout is not used for scene-text sources.}
\label{tab:supp_L_layouts}
\end{table*}

The depth layouts, and the hybrid layout's background, set blur in four overlapping depth bands or in up to eight levels of a severity field that is zero on an in-focus plateau and rises with distance in depth from it.
For defocus, focal depth comes from profiles ranging from portrait (nearest objects in focus) to landscape (farthest); for motion, one motion kernel is scaled per level.
These layouts do not use the weakest severity level and therefore are not left nearly sharp.
\subsection{Linear-Light Rendering}\label{supp:rendering}\label{supp:L_rendering}

The source crop is converted from sRGB to linear light, where pixel values are proportional to light.
We apply true convolution over a margin of real image content, without padding, then convert the rendered observation back to sRGB and clip it to $[0,1]$.
Given region masks $M_r$ and their assigned kernels $K_r$, the simulator convolves each region's image content with its own kernel and normalizes overlapping contributions by the sum of the blurred masks:
\begin{equation}
  y_{\text{layered}} = \frac{\sum_r K_r \ast (M_r \odot x)}{\sum_s K_s \ast M_s} .
  \label{eq:supp_L_layered}
\end{equation}
The denominator defines the spatial weights
$\omega_r(p) = (K_r \ast M_r)(p) / \sum_s (K_s \ast M_s)(p)$
used in Eq.~\textup{(\ref*{eq:field})}.
Consequently, the rendered observation and its exact field share the same local mixture of region kernels.

The kernel field is formed in the same pass as the observation, using these weights to combine the corresponding kernel codes.
A keep region (Sec.~\ref{supp:L_partial}) is rendered with its assigned blur but contributes the impulse code to the field.
Pixels left uncovered when a sample with more than ten regions drops its smallest are copied from the source and assigned the impulse code.

\subsection{Noise and Camera Processing}\label{supp:camera}\label{supp:L_camera}

\begin{figure*}[tbp]
\centering
\begin{minipage}[t]{0.52\textwidth}
\vspace{0pt}
\includegraphics[width=\linewidth]{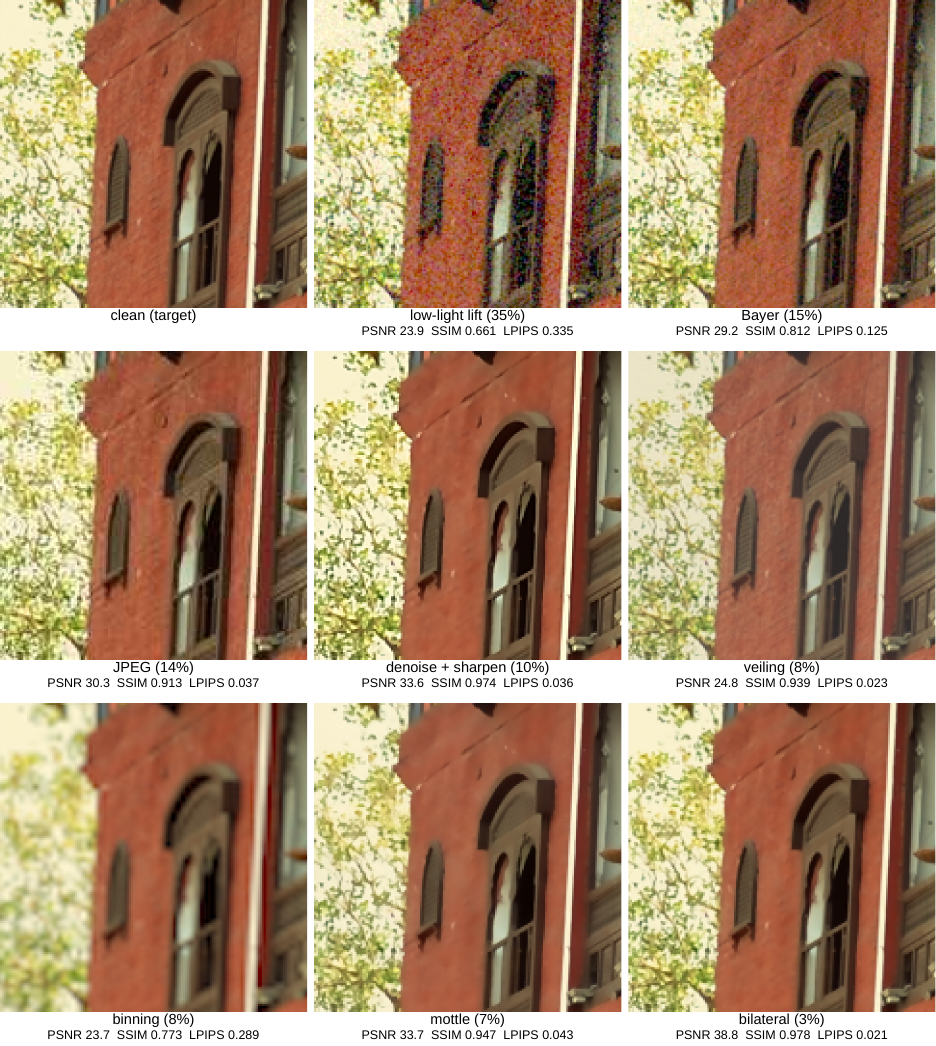}
\captionof{figure}{\textbf{Camera-processing examples.}
Each panel applies one operation from Table~\ref{tab:supp_L_camera} at the strongest setting used in training; most draws are milder.
Displayed regions are enlarged, while scores are computed over the full crop.}
\label{fig:supp_L_camera}
\end{minipage}\hfill
\begin{minipage}[t]{0.455\textwidth}
\vspace{0pt}
\centering
\footnotesize
\setlength{\tabcolsep}{3pt}
\begin{tabular}{@{}p{2.0cm} r p{4.8cm}@{}}
\toprule
Step & Prob. & What is simulated \\
\midrule
\multicolumn{3}{@{}l}{\emph{Sensor noise} (every sample, one level)} \\
none   &  5\% & \na \\
easy   & 40\% & full well 15k--40k photons, read noise 0.0015 \\
mild   & 35\% & full well 5k--15k photons, read noise 0.003 \\
heavy  & 20\% & full well 1.5k--5k photons, read noise 0.006 \\
\midrule
\multicolumn{3}{@{}l}{\emph{Camera processing} (fires on 12\%; share within the pool)} \\  %
low-light lift & 35\% & underexposure by up to $8{\times}$, noise, gain back \\
Bayer          & 15\% & mosaic, photosite noise, demosaicing \\
JPEG           & 14\% & quality 95 down to 55; always last \\
denoise + sharpen & 10\% & mildest setting \\
veiling        &  8\% & flat, low-contrast tone; mildest setting \\
binning        &  8\% & down- and upsampling by up to $2.5{\times}$ \\
mottle         &  7\% & blotchy luma, faint grain; mildest setting \\
bilateral      &  3\% & edge-preserving smoothing; mildest setting \\
\bottomrule
\end{tabular}
\captionof{table}{\textbf{Noise and camera processing.}
Noise and camera processing are applied to the observation $y$; the target remains noise-free except for the saturated-region safeguard described below.
Probabilities as set in the training code; read noise is a standard deviation in linear units ($[0,1]$).
A fired sample receives one operation (75\%) or two (25\%).}
\label{tab:supp_L_camera}
\end{minipage}
\end{figure*}

After the blur, sensor noise and camera processing act on the observation alone (Table~\ref{tab:supp_L_camera}, Fig.~\ref{fig:supp_L_camera}); the noise-free rendered image is retained for constructing the field-dependent targets of Sec.~\ref{supp:L_partial}.
Every sample draws one of four noise levels, simulated at the photosites: the linear image is sampled by an RGGB mosaic, each photosite receives shot and read noise (variance $y/I + \sigma_r^2$ for signal $y$, full-well capacity $I$, read noise $\sigma_r$), and the mosaic is demosaiced~\cite{malvar2004demosaic}.
This makes the grain correlated across pixels and channels, as in a camera; since our photographs are already demosaiced, the grain alone (noisy minus noise-free demosaiced image) is added.
This default path uses mosaicing and demosaicing only to generate spatially and cross-channel correlated grain; the optional Bayer augmentation in Table~\ref{tab:supp_L_camera} instead applies the full mosaic--demosaic operation to the image.
A pool of eight camera-processing operations then fires on 12\% of the samples, with one operation or two compatible ones in camera-pipeline order and JPEG last. %
Each operation has a ladder of settings from mild to strong; half of the draws fall in the mildest eighth of the accepted range, and four operations are capped at their mildest setting.
Highlights are not boosted; values are clipped to $[0,1]$ after the blur and every later step, and deep inside a large saturated area of the input (largest channel at least 0.98), where the input holds no information, the target is blended toward the input instead of asking for invented detail.
Together, these stages provide the restorer with an observation, an exact field for the simulator-added blur, and a target determined by that field.
Estimator training uses the same construction of observations and exact fields, with the sharp-screened source subset of Sec.~\ref{supp:L_sources} and the estimator-specific sampling changes detailed in Sec.~\ref{supp:K}.

\FloatBarrier\section{Learned Kernel Language}\label{supp:kernel_language}\label{supp:S1}\label{sec:supp_kernel_code}\label{supp:E}

The kernel field of Sec.~\ref*{sec:kernel_language} represents spatially varying blur with a local kernel at every pixel.
Directly storing a $65{\times}65$ kernel would require 4,225 values per location, so we replace each kernel with a 128-dimensional code.
The representation must preserve kernel shape, including thin and curved motion paths, and decode weighted code averages into the corresponding kernel mixtures at spatial transitions.
This section evaluates these properties at the kernel level.

The experiments use kernels drawn from the simulator families of Sec.~\ref{supp:families}.
We report kernel size by its RMS radius, the typical distance of its mass from the center: a straight streak of length $L$ has an RMS radius of $0.29\,L$, so a radius of 16\,px corresponds to a streak approximately 55\,px long.

\subsection{Kernel Autoencoder}\label{supp:ae}\label{supp:E_autoencoder}

The convolutional encoder $E$ maps a $65{\times}65$ kernel to a 128-dimensional code.
The decoder $D$ maps the code back to a kernel; squaring and normalizing its output ensures that every decoded kernel is nonnegative and sums to one.
The encoder and decoder contain 3.9\,M and 2.6\,M parameters, respectively.

Training kernels are sampled online from 14 of the 16 simulator families and from the camera-shake library, with greater weight assigned to thin and sharply turning motion paths.
Cross motion and defocused line were not present during autoencoder training and therefore provide a family-level generalization test.
We optimize
\begin{equation}
\begin{split}
  \mathcal{L}_{\mathrm{AE}} ={}& \lVert D(E(k)) - k \rVert_1 + \lambda_s \bigl(1-\mathrm{SSIM}(D(E(k)), k)\bigr) \\
  &+ \Bigl\lVert D\bigl(\textstyle\sum_i w_i E(k_i)\bigr) - \sum_i w_i k_i \Bigr\rVert_1 \\
  &+ \frac{\lambda_e}{128} \Bigl\lVert E\bigl(\textstyle\sum_i w_i k_i\bigr) - \sum_i w_i E(k_i) \Bigr\rVert_2^2 ,
\end{split}
\label{eq:supp_ae}
\end{equation}
We use $\lambda_s{=}0.05$ and $\lambda_e{=}0.25$.
The first two terms reconstruct individual kernels.
The final two enforce mixture consistency in both directions: decoding a weighted average of codes should reproduce the same weighted average of kernels, and encoding that kernel mixture should recover the averaged code.
The weights are nonnegative and sum to one, and each training mixture contains two to six kernels, including mixtures across kernel families.
After training, $E$ and $D$ remain frozen so that the field constructor, estimator, and restorer share the same kernel representation.

\subsection{Choice of Code Size}\label{supp:code_size}

Could a longer code hold thin motion paths better?
Table~\ref{tab:supp_code_size} compares our 128-number code with a 256-number code trained the same way: the layers, the training kernels, the averaging terms and the schedule (300 epochs) are the same, and only the width of the code changes.
Doubling the code changes support reconstruction little: the support IoU rises from 0.961 to 0.964 and SSIM stays at 0.998, while the orientation error falls from 3.5$^\circ$ to 2.0$^\circ$.
We retain 128 numbers because they provide substantially smaller dense fields while preserving support and intensity structure well.
Attention at the bottleneck and further loss terms (optimal transport, edges, contraction) did not raise the score of the 128-number code either (support IoU 0.961 and 0.956 against 0.961), so the autoencoder of Sec.~\ref{supp:ae} keeps the plain layout and loss.

\begin{table}[t]
\centering
\footnotesize
\caption{\textbf{Code length.} The same autoencoder trained with codes of 128 and 256 numbers (300 epochs each), scored on four fixed kernels from each of the 14 training families.
Support IoU: overlap of the decoded and the true kernel, each taken as the pixels above 10\% of its peak.
Orientation: error of the kernel's main direction.}
\label{tab:supp_code_size}
\begin{tabular}{@{}rccc@{}}
\toprule
Code length & Support IoU$\uparrow$ & SSIM$\uparrow$ & Orientation$\downarrow$ \\
\midrule
128 (ours)  & 0.961 & 0.998 & 3.5$^\circ$ \\
256         & 0.964 & 0.998 & 2.0$^\circ$ \\
\bottomrule
\end{tabular}
\end{table}

\subsection{Comparison with Linear Representations}\label{supp:pca}\label{supp:E_pca}

\textbf{Why linear codes.}
Methods that condition a network on a blur kernel have usually compressed it with principal component analysis (PCA)~\cite{zhang2018srmd,gu2019ikc,luo2020dan,motorcu2026pgcontrolnet}.
A linear code keeps weighted averages by construction: the average of two codes decodes to the average of the two kernels.
We therefore compare our code with two linear codes, PCA and a non-negative matrix factorization (NMF) learned on our kernels.

\textbf{Where a linear code falls short.}
Those works mostly use smooth Gaussian kernels, which a few components describe well.
A motion kernel is a thin, curved path at any position and angle; a linear basis must spend components on each of them, and with too few components it reconstructs a blurred path surrounded by faint ripples.
A basis learned on our kernels has the same limit: with 128 atoms, a nonnegative dictionary reaches a support IoU of 0.588 and a signed-atom linear dictionary reaches 0.719, against 0.961 for the autoencoder (Table~\ref{tab:supp_code_size}).

\textbf{Our answer.}
Our decoder is nonlinear, so 128 numbers can place a thin path anywhere in the frame; the averaging property that linear codes have by construction is taught by the last two terms of Eq.~\eqref{eq:supp_ae} and tested in Sec.~\ref{supp:mixtures}.

\begin{figure}[t]
\centering
\includegraphics[width=0.6\linewidth]{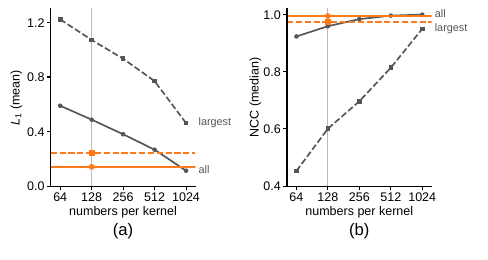}  %
\caption{\textbf{How many PCA numbers match our 128-number code.} Reconstruction error against the number of PCA components (grey), with our code as an orange line, marked at its 128 numbers. Solid: all 6,708 test kernels; dashed: the 225 largest, of size above 16\,px. (a)~Mean $L_1$, lower is better. (b)~Median NCC, higher is better.}
\label{fig:supp_kernel_curve}
\end{figure}

\begin{figure*}[t]
\centering
\includegraphics[width=\textwidth]{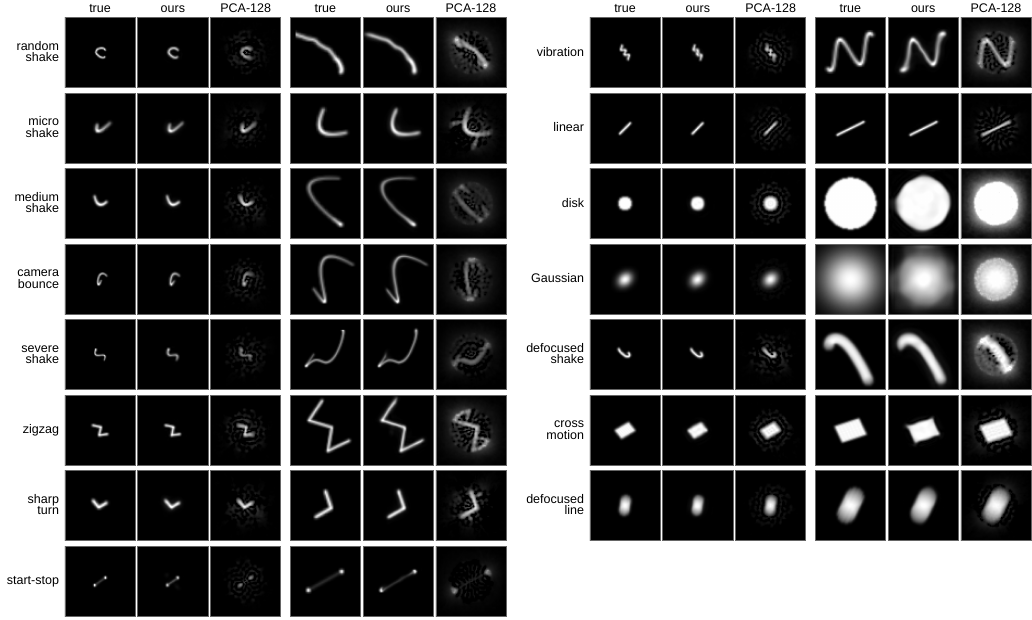}  %
\caption{\textbf{Decoded kernels: our 128-number code and PCA with 128 components.} Each triplet shows a test kernel (true), the decode of its code (ours) and its PCA-128 reconstruction, on one brightness scale set by the true kernel and shown as a square root, so that faint values stay visible. One row per kernel family. Left triplet: the first kernel in sampling order of size below 8\,px; right triplet: the first in the largest size the family reaches (above 16\,px, or 8--16\,px for micro shake, linear, sharp turn, cross motion and defocused line). The pick uses no error. Every panel shows the full $65{\times}65$ frame, so kernel sizes compare across panels and the PCA ripple away from the kernel stays visible.}
\label{fig:supp_kernel_sheet}
\end{figure*}

\textbf{Setup.}
PCA is fitted on 50,000 kernels of the autoencoder's training distribution, with 64 to 1,024 components; decodes are clipped at zero and renormalized before scoring, which favors PCA and leaves ours unchanged.
The test kernels are the 6,708 of Sec.~\ref*{sec:exp_ablation} of the main paper: simulator kernels of every family except near-impulse, without the smallest, whose blur changes an image little, and without library kernels, which the autoencoder saw in training.
We score $L_1 = \sum |k - \hat k|$ between the true kernel $k$ and its decode $\hat k$ (0 when perfect, 2 when they share no pixel), their normalized cross-correlation (NCC) and the peak ratio $\max \hat k / \max k$ (below 1 when the decode spreads the kernel).

\textbf{Result.}
At the same 128 numbers, PCA leaves 3.5 times our mean $L_1$ error (0.487 against 0.141), a lower median NCC (0.959 against 0.995) and 76\% of the median kernel's peak (ours 100\%); it needs between 512 and 1,024 numbers to match our error (Fig.~\ref{fig:supp_kernel_curve}), and PCA-128 is worse than ours on 98.6\% of the kernels, the exceptions mostly Gaussians.
The gap grows with size: above 16\,px our 128 numbers beat PCA with 1,024 (median NCC 0.975 against 0.950).
In Fig.~\ref{fig:supp_kernel_sheet} our decodes keep the bends of shake paths, the corners of zigzags, the end points of start--stop kernels and the rim of large disks, while PCA-128 spreads a low ripple over the frame that swallows the thin paths of large kernels.
\label{supp:E_scope}The test kernels are close to the autoencoder's training distribution; on the two test families it never saw, cross motion and defocused line (652 kernels), our mean $L_1$ is 0.043.

\subsection{Weighted Averages of Codes}\label{supp:mixtures}\label{supp:E_blends}

\begin{table}[t]
\centering
\footnotesize
\setlength{\tabcolsep}{3pt}
\caption{\textbf{Weighted averages of codes}, decoded and compared with the same average of the kernels (test kernels of Sec.~\ref{supp:pca}). Code avg.: decode of the averaged code. Decode avg.: average of the decoded single codes. $L_1$: mean; NCC: median.}
\label{tab:supp_kernel_blends}
\begin{tabular}{@{}lrccc@{}}
\toprule
 & & \multicolumn{2}{c}{$L_1\downarrow$} & \\
\cmidrule(lr){3-4}
Blend & $n$ & Code avg. & Decode avg. & NCC$\uparrow$ \\
\midrule
Two kernels, types equal       & 15,000 & 0.122 & 0.061 & 0.996 \\
\quad types as in the test set & 15,000 & 0.224 & 0.139 & 0.984 \\
\quad two shake trajectories   & 1,000  & 0.338 & 0.211 & 0.960 \\
\quad one above 16\,px         & 525    & 0.197 & 0.115 & 0.984 \\
\midrule
Three, overlap $\leq$\,0.1, equal & 571 & 0.371 & 0.133 & 0.939 \\
\quad weights 0.5, 0.3, 0.2                & 571 & 0.387 & 0.156 & 0.947 \\
\quad any overlap, equal                   & 525 & 0.187 & 0.057 & 0.990 \\
\midrule
Single kernels, no blend       & 6,708 & \multicolumn{2}{c}{0.141} & 0.995 \\
\bottomrule
\end{tabular}
\end{table}

\begin{figure*}[tbp]
\centering
\includegraphics[width=\textwidth]{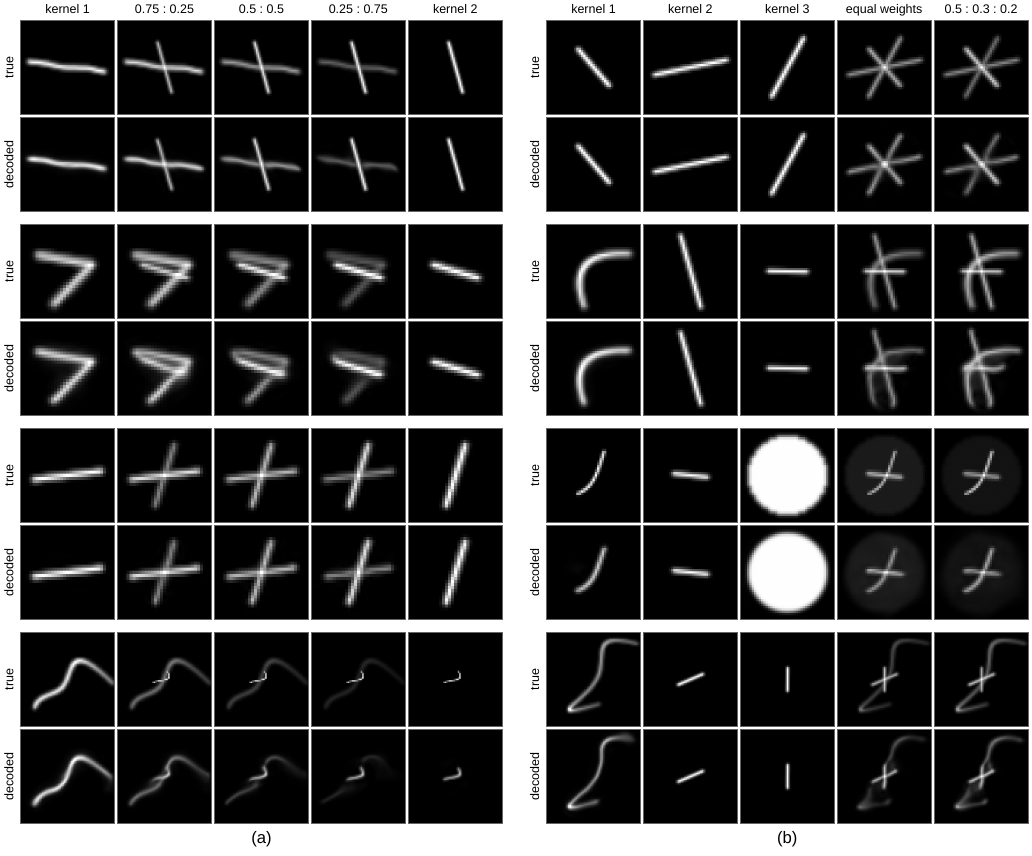}  %
\caption{\textbf{Weighted averages of kernels in the code.} In each example, the top row holds the true kernels and their weighted averages, and the bottom row the decode of the same weighted average of their codes; the column headings give the weights. (a)~Two kernels, weighted kernel 1 : kernel 2. (b)~Three kernels and their averages. Each example is the first tested blend of a fixed family combination whose kernels overlap by at most 0.1, a rule on the true kernels, not on the error. Each column has its own brightness scale, set by the true panel and shown as a square root; panels are square crops of the $65{\times}65$ kernel, the same within an example.}
\label{fig:supp_kernel_blends}
\end{figure*}

The field holds at each pixel a weighted average of region codes (Eq.~\textup{(\ref*{eq:field})}) that must stand for the same average of kernels; a linear code does this by construction, our code learns it (Eq.~\eqref{eq:supp_ae}).
Two-kernel blends pair five kernel types (motion paths, straight lines, disks, Gaussians, convolved families) in all 15 combinations, with weights from 0.1 to 0.9 on the first; three-kernel blends use equal weights or 0.5, 0.3 and 0.2, on triples that barely overlap (pixelwise minimum of any two summing to at most 0.1) and, as a control, on any triples.
As a reference, each blend is also formed by averaging the decoded kernels.

A two-kernel average decodes to the average of the kernels with a median NCC of at least 0.96 in every group of Table~\ref{tab:supp_kernel_blends}, and the decode shows both kernels where each one lies (Fig.~\ref{fig:supp_kernel_blends}).
Averaging in the code costs some accuracy against averaging decoded kernels ($L_1$ 0.224 against 0.139 with the kernel types in their test proportions), most where every kernel is a thin path: two shake trajectories, and three kernels that barely overlap, where 35\% of the blends fall below an NCC of 0.9.
The encoder follows as well: the code of an averaged kernel points along the average of the codes (cosine similarity 0.999 for two kernels, 0.993 for three).
The hardest blends hold start--stop kernels, whose mass sits in two points: the decode can merge the points into another shape.

\subsection{Keep (Impulse) and Null Codes}\label{supp:keep_null}\label{supp:E_keep}
Two codes have a fixed meaning.
The keep code is the code of an impulse, a kernel that leaves a point where it is; written into a region, it asks the restorer to leave that region's blur in place (Sec.~\ref*{sec:kernel_language}).
Decoded, it puts 72\% of its mass on the center pixel and 90\% within one pixel of it.
The null code carries no blur information: a single learned 128-number vector, trained with the restorer.
When the field is dropped in training (Sec.~\ref{supp:schedule}), the null code fills every pixel, so the restorer learns to work from the observation alone; at inference, the observation-only term of the two-condition guidance (Sec.~\ref*{sec:simulation}) and the null field of Table~\ref*{tab:exp_hint} use it (Sec.~\ref{supp:null_est_exact}).

\FloatBarrier\section{Restorer Architecture and Training}\label{supp:restorer}

This section provides the architectural and training details deferred from Secs.~\ref*{sec:adapters} and~\ref*{sec:simulation}: how the observation and kernel field are tokenized and routed through frozen FLUX, where the adapters act, how the field encoder is initialized, and how the field conditions are scheduled during training.
The resulting trainable modules contain roughly \upd{4.1\%} as many parameters as the FLUX backbone.

\paragraph{Preliminaries.}

FLUX.1-dev~\cite{bfl2024flux} is an 11.9B-parameter rectified-flow transformer operating in the latent space of an image autoencoder~\cite{rombach2022ldm}.
Each image token represents a $16{\times}16$-pixel region, has width 3,072, and carries rotary position identifiers~\cite{su2024roformer} $(0,i,j)$ for its row and column.
FLUX contains 19 double-stream blocks with separate text and image parameters, followed by 38 single-stream blocks that process them jointly.
In every block, the pooled CLIP prompt embedding~\cite{radford2021clip}, timestep, and guidance value condition adaptive layer normalization.
Under flow matching~\cite{lipman2023flowmatching,liu2023rectifiedflow,esser2024sd3}, $x_t = (1-t)\,x_0 + t\,\epsilon$ interpolates between a clean latent $x_0$ at $t{=}0$ and noise $\epsilon$ at $t{=}1$, and the transformer predicts the velocity $v = \epsilon - x_0$.
OminiControl~\cite{tan2024ominicontrol} conditions FLUX by appending image-condition tokens at the noise-free timestep and applying condition-specific LoRA adapters~\cite{hu2022lora} and modulation.
We use this general conditioning mechanism to introduce separate pathways for the observation and kernel field.

\subsection{Conditioning Streams and Attention Routing}

\begin{table*}[t]
\centering
\footnotesize
\setlength{\tabcolsep}{4pt}
\resizebox{\textwidth}{!}{%
\begin{tabular}{@{}l l c c c l l@{}}
\toprule
Stream & Tokens from & Tokens at $512^2$ & Position ids & Timestep & Adapter & Attends to \\
\midrule
Text & prompt, T5 encoder~\cite{raffel2020t5} & 512 & zero & $t$ & none & all streams \\
Noisy latent $x_t$ & target latent with noise & 1,024 & $(0,i,j)$ & $t$ & write LoRA & all streams \\
Blurred image $y$ & frozen autoencoder, FLUX input layer & 1,024 & as $x_t$ & 0 & observation LoRA & text, $x_t$, itself \\
Kernel field $z$ & field encoder & 1,024 & as $x_t$ & $t$ & field LoRA & text, $x_t$, itself; $y$ via gate $g$ \\  %
\bottomrule
\end{tabular}
}
\caption{\textbf{Token streams} of the deblurring model. Text and noisy latent are FLUX.1-dev's own streams; the blurred image and the kernel field are added by \method{}. ``Attends to'' lists the keys that a stream's queries see. The gate $g$ is Eq.~\eqref{eq:supp_J_gate}. Token counts scale with the crop area: one token per $16{\times}16$ pixels in each image stream.}
\label{tab:supp_J_streams}
\end{table*}

At grid location $(i,j)$, the observation, field, and noisy-latent tokens carry the same spatial position identifiers and therefore refer to the same $16{\times}16$-pixel region.
The field encoder described in Sec.~\ref{supp:field_encoder} maps $z$ onto this grid, while the restoration velocity is predicted only from the noisy-latent tokens.

The observation stream uses the noise-free timestep $t{=}0$ at every sampling step, whereas the field stream uses the current timestep.
Their attention routing is asymmetric: observation tokens do not directly attend to field tokens, while field tokens can read the observation.
This keeps the two condition representations distinct while allowing the kernel codes to be interpreted together with the image evidence.
We implement the field-to-observation attention with a learned scalar bias $g$ added to the logits of field queries over observation keys:
\begin{equation}
  a_{qk} \propto \exp\!\Bigl(\tfrac{q^{\top}k}{\sqrt{d}} + g\,[\,q\in\mathcal{Z},\ k\in\mathcal{Y}\,]\Bigr),
  \label{eq:supp_J_gate}
\end{equation}
where $\mathcal{Z}$ and $\mathcal{Y}$ denote the field and observation tokens, respectively, and $[\cdot]$ is one when the condition holds.
The scalar $g$ is initialized to zero and shared across all attention heads and transformer blocks.

\subsection{LoRA Placement and Parameter Counts}

\begin{table}[t]
\centering
\footnotesize
\setlength{\tabcolsep}{2.6pt}
\begin{tabular}{@{}l l l r r@{}}
\toprule
Adapter & Stream & Layers adapted in every block & Rank $r$ & Param.\,(M) \\
\midrule
Observation & blurred image $y$ & attention $q,k,v$ (and $o$ in double blocks); adaLN modulation at rank 64 & 128 & \upd{205.5} \\
Field & kernel field $z$ & as the observation LoRA; plus MLP and output projection at rank 16, scale \upd{2} & 128 / 16 & \upd{230.7} \\
Write & noisy latent $x_t$ & attention, adaLN modulation, output projection of single blocks & 16 & \upd{43.9} \\
\midrule
\multicolumn{4}{@{}l}{Field encoder (Sec.~\ref{supp:field_encoder})} & \upd{11.4} \\
\multicolumn{4}{@{}l}{Total trained (with the learned null code and the gate)} & \upd{491.4} \\
\bottomrule
\end{tabular}
\caption{\textbf{LoRA adapters}, one per stream. All adapters act on the 19 double and 38 single blocks of FLUX.1-dev; text tokens carry no adapter. ``Output projection'' of a single block maps its concatenated attention and MLP outputs back to the model width. Param.: millions of trained parameters.}
\label{tab:supp_J_lora}
\end{table}

Each stream has its own adapter (Table~\ref{tab:supp_J_lora}), which changes a shared frozen weight only while it acts on tokens of that stream.

Beyond the layers of the \emph{observation LoRA}, the \emph{field LoRA} also adapts the MLP layers and the output projection (Table~\ref{tab:supp_J_lora}): the output projection is the path by which what a token gathers through attention re-enters the token, so adapting it lets the field stream use what it reads, instead of leaving its processing to the field encoder alone.
The \emph{write LoRA} adapts the noisy-latent stream, allowing information gathered from the observation and field to update the latent state from which the restoration is decoded.

In total, \upd{491.4M} parameters are trained, \upd{4.1\%} of the transformer's 11.90B.

\subsection{Field Encoder and Pretraining}\label{supp:field_encoder}

\begin{figure*}[t]
\centering
\includegraphics[width=\textwidth]{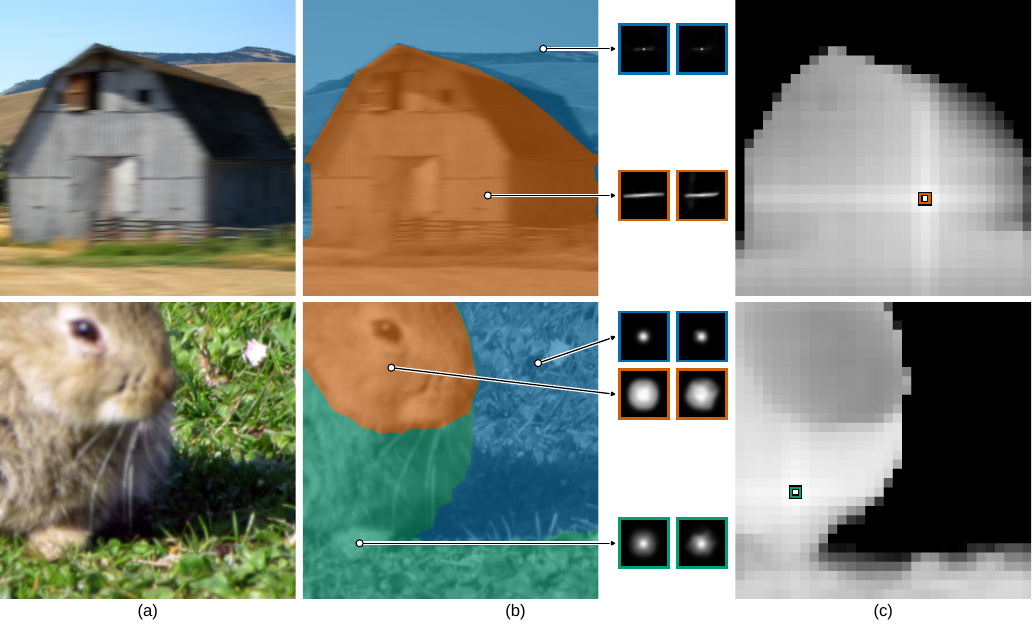}  %
\caption{\textbf{Field-encoder pretraining on two held-out kernel fields.}
Rows show depth-varying camera motion (top) and defocus (bottom).
(a)~Rendered observation, shown for spatial context.
(b)~Field regions; each arrow links an exact local kernel (left) to the corresponding kernel reconstructed from the encoder tokens (right).
Colors distinguish regions within each row, progressing approximately from smaller (blue) to larger (orange) kernels.
(c)~Cosine similarity between every encoded token and the framed token after subtracting the mean token; brighter values indicate more similar kernel codes.
The cross-shaped bands reflect the encoder's 2-D positional encoding.
Kernels are decoded by the frozen kernel decoder (Sec.~\ref{supp:kernel_language}) and displayed with square-root intensity, each normalized to its peak.
Examples were selected from 195 held-out samples using only the photograph and exact field.}
\label{fig:supp_J_encoder}
\end{figure*}

The blurred image reaches the transformer through FLUX's own autoencoder, but the field needs an encoder of its own.
The field encoder maps a field $z\in\mathbb{R}^{128\times H\times W}$ to one token of 3,072 values per $16{\times}16$ pixels, on the grid of the image tokens: three stages, each a pixel unshuffle~\cite{shi2016pixelshuffle} that halves the resolution losslessly followed by residual convolution blocks at 256 channels, lead to a transformer block at $1/8$ resolution that relates regions across the crop, and each $2{\times}2$ patch is then mapped linearly to one token.
Normalization acts on each position's code alone, so no statistics are shared across regions.

We pretrain the field encoder before restorer training so that the added stream begins with tokens that already preserve the spatial and kernel structure of the field.
Pretraining treats it as the encoder of a kernel-field autoencoder; the mirrored decoder and contrastive projection head are discarded afterward, and the encoder is then optimized jointly with the adapters.
The pretraining objective combines border-weighted $L_1$ field reconstruction with a contrastive loss~\cite{oord2018cpc,khosla2020supcon} over encoded tokens.
Tokens assigned to the same local kernel are pulled together, clearly different kernels are pushed apart, and similar but nonidentical kernels are excluded from the contrastive comparison.
The fields come from the simulator of Sec.~\ref{supp:L} without rendering any image, and pretraining runs for 8,000 steps (Fig.~\ref{fig:supp_J_encoder}).

\subsection{Training Schedule and Condition Dropout}\label{supp:schedule}

The deblurring model is trained for \upd{70k} steps on \upd{3} NVIDIA \upd{H100} GPUs with AdamW~\cite{loshchilov2019adamw} at a learning rate of $10^{-5}$, on crops of six shapes from $512^2$ to $1024{\times}512$ pixels.
The timestep is drawn from a logit-normal distribution~\cite{esser2024sd3} and shifted toward higher noise for larger crops, as FLUX.1-dev shifts its sampling schedule, so each crop shape is trained at the noise levels at which it is sampled.

Partial-removal samples and keep regions are drawn as in Sec.~\ref{supp:L_partial}.
Training begins with exact fields constructed by the simulator.
For the first 20k steps, every non-dropped field is exact.
After this warm-up, the exact field is replaced by the frozen estimator's prediction (Sec.~\ref{supp:K}) on 20\% of standard training samples, exposing the restorer to the field errors encountered during blind inference.
This replacement is not applied to partial-removal or condition-dropout samples.

On non-partial-removal samples, condition dropout replaces the field with the null code and the observation with a black image.
The field and observation are each absent in 11.2\% of samples; both are absent in 5.4\%, leaving 5.8\% for each single-condition case.
When both are absent, the target is the source image.
These cases train the three predictions used by the two-scale guidance (Sec.~\ref*{sec:simulation}, after InstructPix2Pix~\cite{brooks2023instructpix2pix}): $v(\varnothing,\varnothing)$, $v(y,\varnothing)$, and $v(y,z)$; the inference scales are in Sec.~\ref{supp:I}.

\FloatBarrier\section{Kernel-Field Estimator}\label{supp:estimator}\label{supp:S3}\label{supp:K}

When blur cannot be obtained from calibration or auxiliary sensors, \method{} estimates the same kernel field directly from the observation $y$.
The estimator predicts a decodable code at each pixel, allowing the frozen restorer to operate blindly while preserving an explicit blur hypothesis.
We next describe its architecture and training, evaluate field accuracy on simulated scenes, and examine its predictions on real motion and defocus blur.

\subsection{Architecture}\label{supp:est_arch}\label{supp:K_arch}

\begin{figure*}[t]
\centering
\includegraphics[width=\textwidth]{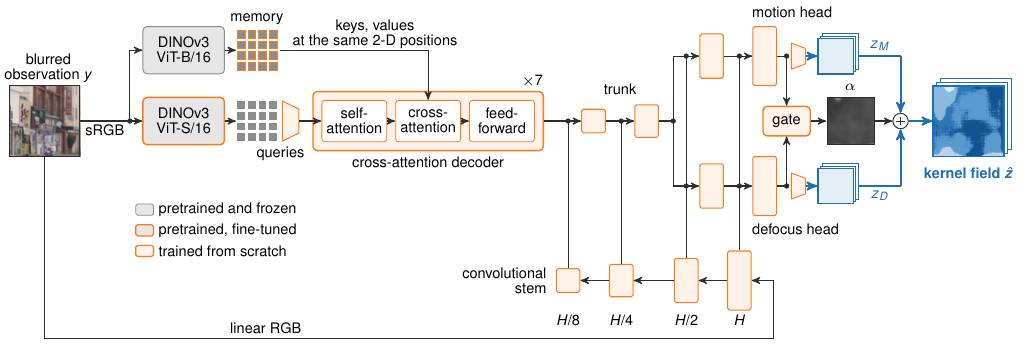}
\caption{\textbf{Estimator architecture.}
The blurred observation $y$ is encoded in sRGB by a frozen DINOv3-B backbone and a fine-tuned DINOv3-S backbone, which provide memory and query tokens to a seven-block cross-attention decoder.
In parallel, a convolutional stem extracts local features in linear RGB at multiple scales.
The decoder features are progressively upsampled and fused with the corresponding stem features.
A shared trunk feeds motion and defocus heads that predict dense codes $z_M$ and $z_D$; a learned gate $\alpha$ combines them into $\hat z=\alpha z_M+(1-\alpha)z_D$.
The model has 161.06\,M parameters, of which 75.39\,M are trained.
Grey denotes frozen modules, filled orange pretrained and fine-tuned modules, and orange outlines modules trained from scratch.
The gate map and field shown are outputs for the displayed observation.}
\label{fig:supp_est_arch}
\end{figure*}

The estimator writes a field $\hat z\in\mathbb{R}^{128\times H\times W}$, one code per pixel, in one pass over the whole image (Fig.~\ref{fig:supp_est_arch}).
It predicts the representation consumed by the restorer rather than explicit kernels or weights over a fixed basis; each code can nevertheless be decoded into a motion, defocus, or mixed kernel of up to $65{\times}65$ pixels.
The architecture combines complementary evidence.
The DINOv3 backbones~\cite{simeoni2025dinov3} provide scene context in sRGB, while the linear-RGB convolutional stem preserves local blur cues at full resolution.
A cross-attention decoder fuses these features and upsamples them to a dense field.
Separate motion and defocus heads model anisotropic and isotropic blur, respectively, and a learned per-pixel gate combines their outputs.
The gate mixes the codes of the motion head and of the defocus head, the expert for isotropic blur such as defocus discs and near-impulse kernels:
\begin{equation}
  \hat z = \alpha\, z_M + (1-\alpha)\, z_D .
  \label{eq:supp_est_gate}
\end{equation}
The gate reads the features of both heads, so it sees what each has built, and is trained to follow how elongated the true kernel is: $\alpha$ near 1 marks motion-like kernels and near 0 isotropic ones.

\subsection{Training Objective}\label{supp:est_loss}\label{supp:K_loss}

The loss compares the estimated field $\hat z$ with the exact field $z$ of a simulated pair in three groups (codes, decoded kernels, re-blur), plus two small terms for the gate and the motion head:
\begin{equation}
\begin{split}
  \mathcal{L} ={}& \lambda_{c}\,\overline{1-\cos(\hat z,z)} + \lambda_{1}\,\overline{|\hat z-z|} \\
  &+ \lambda_{d}\mathcal{L}_{\mathrm{dec}} + \lambda_{r}\mathcal{L}_{\mathrm{reg}} + \lambda_{s}\mathcal{L}_{\mathrm{size}} \\
  &+ \lambda_{u}\mathcal{L}^{\mathrm{uni}}_{\mathrm{blur}} + \lambda_{f}\mathcal{L}^{\mathrm{reg}}_{\mathrm{blur}} + \lambda_{k}\mathcal{L}^{\mathrm{cell}}_{\mathrm{blur}} \\
  &+ \lambda_{g}\,\mathrm{BCE}(\alpha,t) + \lambda_{m}\mathcal{L}_{M} ,
\end{split}
\label{eq:supp_est_loss}
\end{equation}
where bars denote means over pixels, the cosine runs over the 128 code dimensions, and all kernels are decoded with the frozen decoder $D$ of Sec.~\ref*{sec:kernel_language}.
The coefficients balance the code, decoded-kernel, and re-blur groups so that they contribute comparable magnitudes during training; the gate and motion-head terms provide auxiliary supervision.
The code terms align the prediction with the representation consumed by the restorer.

The decoded-kernel terms additionally constrain physical kernel shape: $\mathcal{L}_{\mathrm{dec}}$ compares kernels decoded at sampled pixels, $\mathcal{L}_{\mathrm{reg}}$ compares region-level kernels, and $\mathcal{L}_{\mathrm{size}}$ compares their RMS radii, weighting underestimation \upd{2} times as strongly because it instructs the restorer to remove too little blur.
The re-blur terms require decoded kernels to reproduce the noise-free simulated observation in linear light. They operate on single-kernel crops ($\mathcal{L}^{\mathrm{uni}}_{\mathrm{blur}}$), exact simulator regions ($\mathcal{L}^{\mathrm{reg}}_{\mathrm{blur}}$), and regions induced by the estimated field ($\mathcal{L}^{\mathrm{cell}}_{\mathrm{blur}}$), respectively.

The gate is supervised by the motion share $t$ of the true kernel, from 0 for isotropic kernels to 1 for elongated ones; near-impulse kernels count as isotropic because their elongation is undefined. $\mathcal{L}_M$ applies the code and kernel objectives directly to the motion head so that it learns before routing becomes reliable.

\subsection{Training Data and Schedule}\label{supp:est_data}\label{supp:K_data}

The estimator is trained only on simulated pairs and is then frozen. During restorer training, its predictions are introduced after the first 20k steps (Sec.~\ref{supp:schedule}).
Its \upd{84,689} training photographs are the high-confidence sharp subset identified by Gemma~4~\cite{gemmateam2026gemma4} from the restorer's source pool, excluding MSRA-TD500 (Sec.~\ref{supp:L_sources}). Restricting the estimator to sharp sources prevents native blur from appearing in the observation without being represented in its target field.
Estimator samples contain no keep regions, partial-removal targets, or condition dropout: the target always describes all simulated blur in the observation. To cover the greater diversity of motion kernels, \upd{65}\% of eligible draws use pre-generated physiological camera-shake kernels based on the model of Gavant~\etal~\cite{gavant2011physiological}, compared with \upd{15}\% during restorer training. Single-kernel crops constitute \upd{28}\% of the samples, and camera processing is applied to \upd{30}\% of inputs.
Training uses native-resolution crops from $512^2$ to $1024^2$ pixels and AdamW with learning rate \upd{$10^{-5}$}; validation uses fixed held-out crops of $512^2$ pixels.

\subsection{Accuracy on Simulated Scenes}\label{supp:est_acc}\label{supp:K_acc}

\begin{figure*}[t]
\centering
\includegraphics{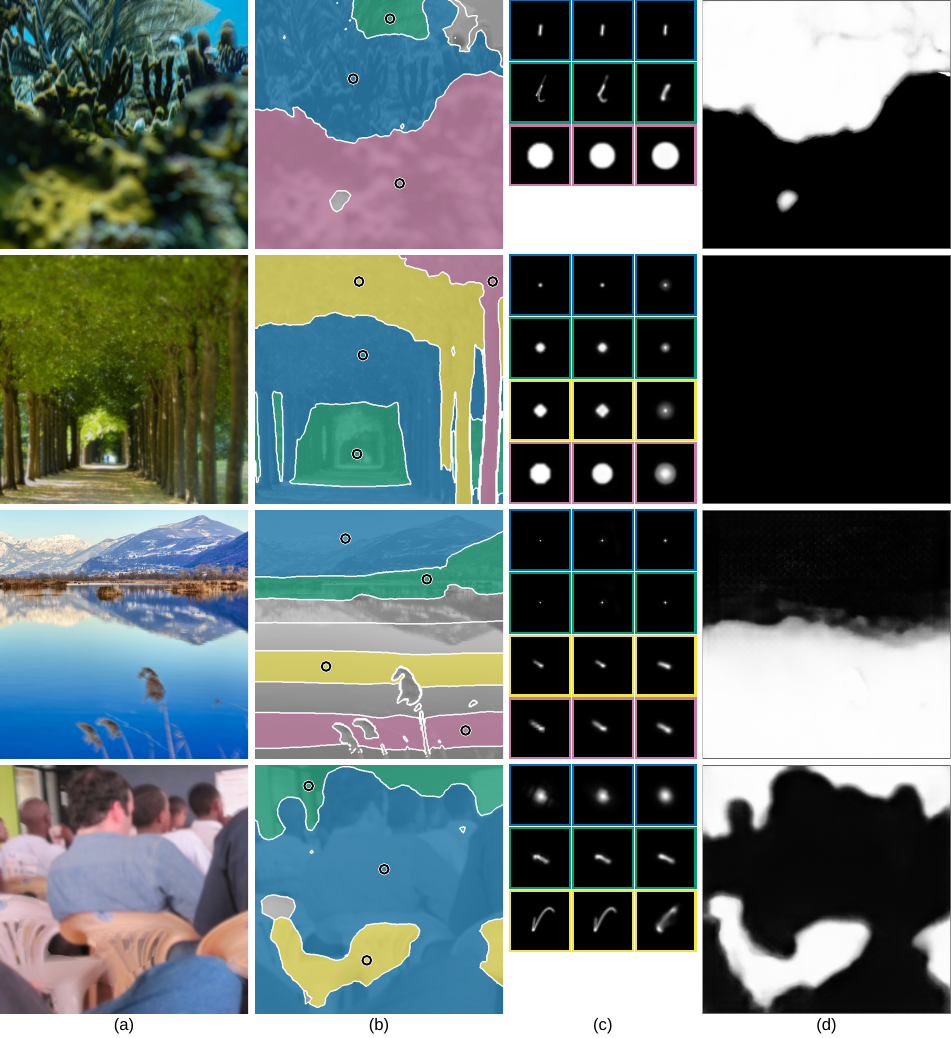}
\caption{\textbf{Exact and estimated fields on simulated scenes.}
Rows show four controlled spatially varying blur configurations: object-wise motion with a defocused sea floor, depth-varying defocus, depth-varying motion, and a moving subject over a defocused background.
(a)~Blurred input. (b)~Regions of the exact field. (c)~For each marked region: the exact kernel, its reconstruction from the exact code, and the kernel predicted at the marked location. (d)~Learned gate, from defocus (black) to motion (white).
The scenes were selected using only their exact fields before estimation; in the first scene, the sea-floor kernel was replaced with an equal-size defocus disc to test separation of motion and defocus within one image.}
\label{fig:supp_est_sim}
\end{figure*}

\begin{table}[h]
\centering
\small
\caption{\textbf{Estimator accuracy on simulated validation.} NCC: normalized cross-correlation of decoded kernels; ecc.\ and RMS: eccentricity (one minus the ratio of the eigenvalues of the second-moment matrix) and root-mean-square radius of the true kernel.}
\label{tab:supp_est_acc}
\begin{tabular}{@{}l r@{}}
\toprule
Measure & Value \\
\midrule
Code cosine, all pixels & \upd{0.976} \\
NCC, motion kernels (ecc.\ $>0.5$, RMS $>2$\,px) & \upd{0.848} \\
NCC, isotropic kernels (ecc.\ $<0.3$, RMS $>1$\,px) & \upd{0.952} \\
NCC, region borders & \upd{0.887} \\
NCC, large kernels (RMS $>7.7$\,px) & \upd{0.789} \\
Gate agrees with the motion share ($>0.5$) & \upd{0.966} \\
Re-blur error, mean $|\cdot|$ on $[0,1]$ & \upd{0.007} \\
\bottomrule
\end{tabular}
\end{table}

Table~\ref{tab:supp_est_acc} evaluates the estimator where the exact field is known. Isotropic kernels are recovered more accurately than motion kernels, while large kernels remain the most difficult.
Figure~\ref{fig:supp_est_sim} separates representation error, from the exact kernel to its decoded code, from estimator error, between the decoded exact code and the prediction. Across the 14 displayed regions, the predicted kernels attain a median NCC of \upd{0.96} with the decoded exact kernels. The estimator preserves the spatial ordering of defocus extent and the approximate direction and length of motion. Its remaining errors are structured: sharp-edged discs may become smoother, and curved trajectories may retain their extent but lose curvature. The gate assigns the illustrated motion and defocus regions to their corresponding heads.

\subsection{Estimated Fields on Real Photographs}\label{supp:est_real}\label{supp:K_real}

\paragraph{How a field is drawn.}\label{supp:K_draw}
We decode the mean code in each cell of a regular grid and peak-normalize each displayed kernel. A complementary region view clusters the field into 16 groups and merges groups whose decoded kernels have NCC at least 0.9. Because a region can hide variation within it, we show both grid and region views.

\begin{figure*}[t]
\centering
\includegraphics[width=\textwidth]{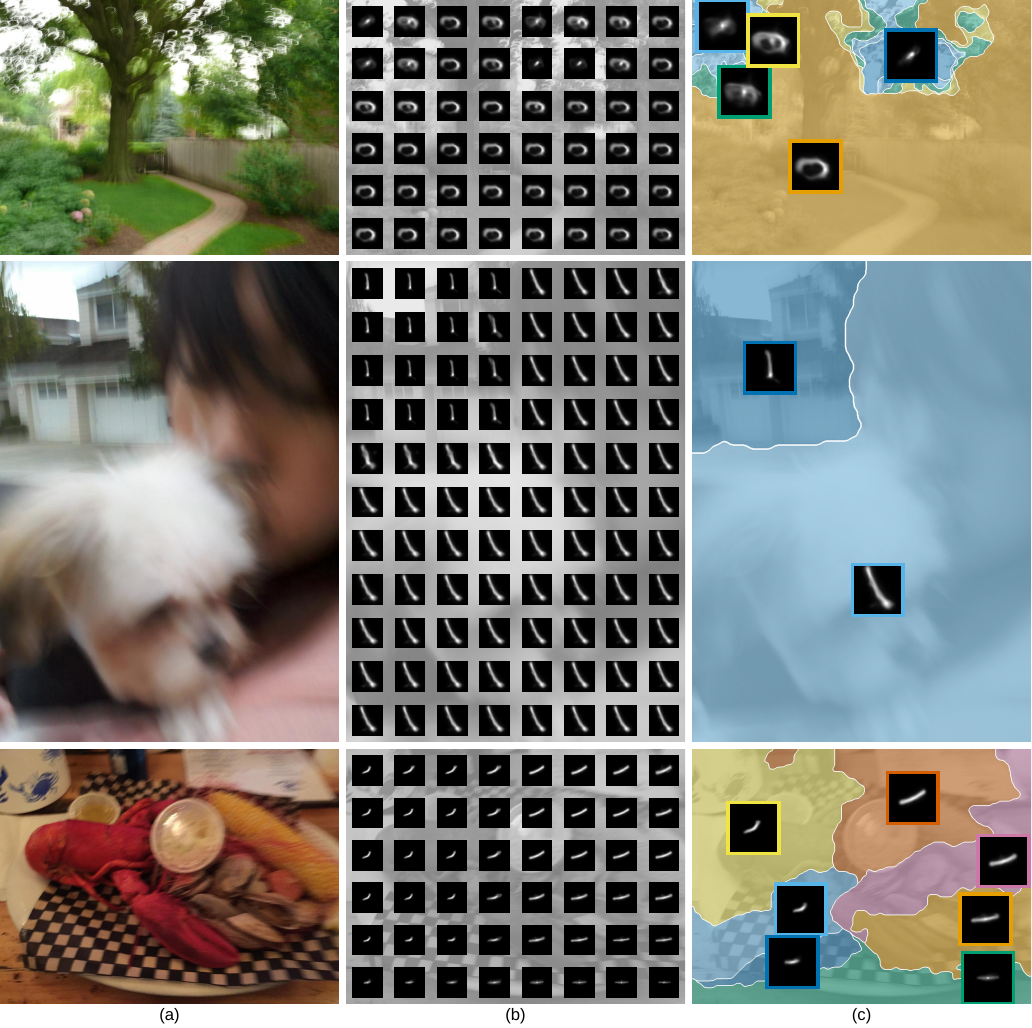}
\caption{\textbf{Kernel fields our estimator writes on real photographs with motion blur that changes within the frame.} One photograph per row (Lai \etal~\cite{lai2016comparative}; top to bottom: garden, dog, lobster). (a)~Blurred input. (b)~The field drawn as decoded kernels on a regular grid (Sec.~\ref{supp:K_draw}). (c)~The regions of the field, each tinted in its own colour and keyed by its decoded kernel, framed in the same colour. No reference field exists for these photographs.}
\label{fig:supp_est_real}
\end{figure*}

\begin{figure*}[t]
\centering
\includegraphics[width=\textwidth]{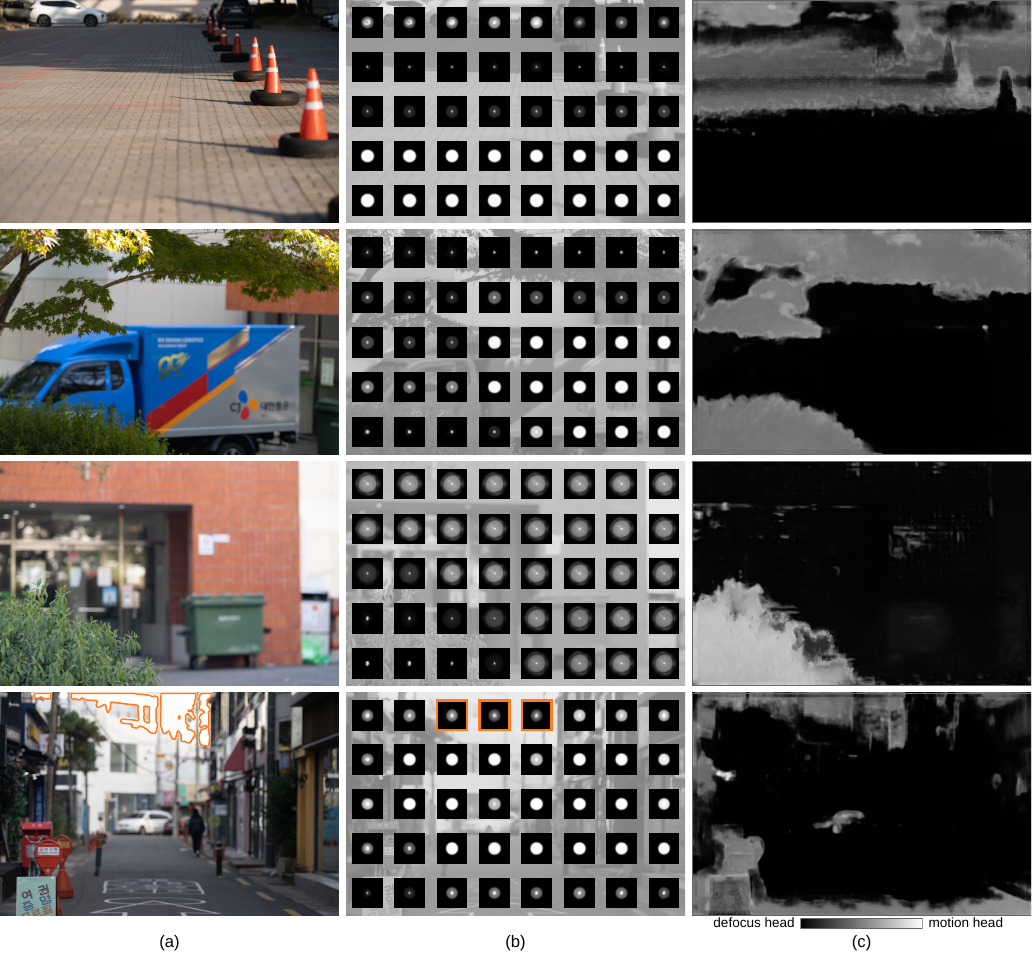}
\caption{\textbf{Kernel fields on real defocus blur} (RealDOF~\cite{lee2021ifan} test images). (a)~Blurred input. (b)~The field drawn as decoded kernels on a regular grid (Sec.~\ref{supp:K_draw}). (c)~Gate, black for the defocus head and white for the motion head. In the last row the upper middle of the input is clipped (outlined in (a)); the kernels of the grid cells there (framed in (b)) are smaller than those around them.}
\label{fig:supp_est_realdof}
\end{figure*}

A real photograph has no reference field, so we compare predictions with visible blur cues and, where a sharp reference exists, test whether the field reproduces the observation by re-blurring it. Figure~\ref{fig:supp_est_real} shows spatially varying motion fields on photographs of Lai \etal~\cite{lai2016comparative}.
The decoded kernels change in direction and extent across each frame consistently with visible streaks. These examples illustrate how the estimator's blur hypothesis can be inspected; they are not treated as field-accuracy measurements.

On RealDOF~\cite{lee2021ifan}, the predicted fields are dominated by isotropic kernels whose extent changes with scene depth (Fig.~\ref{fig:supp_est_realdof}). The defocus head carries most pixels in \upd{47} of the 50 test images.

Re-blurring each sharp reference with its estimated field brings it closer to the corresponding blurred input in \upd{49} of 50 cases, with a median PSNR gain of \upd{5.7}\,dB.
The last row of Fig.~\ref{fig:supp_est_realdof} illustrates a limitation: in a clipped region with little usable structure, the estimator predicts smaller kernels than in the surrounding image (median RMS radius \upd{5.1} against \upd{6.4}\,px).
Consequently, the restorer may remove too little blur there; a near-impulse prediction preserves the existing blur (Sec.~\ref*{sec:kernel_language}).

\FloatBarrier\section{Evaluation Protocol}\label{supp:evaluation}\label{supp:S5}\label{supp:I}

Except for explicitly marked paper-reported values, every compared method was run from released code and weights and rescored by the same implementation.
\method{} uses one checkpoint and one inference configuration on all test sets.
This section documents the benchmark protocols, checkpoint provenance, reproduction checks, and inference operating points used in the paper.

\subsection{Metrics and Benchmark Protocols}\label{supp:metrics}\label{supp:I_metrics}\label{supp:I_data}

RealBlur-J~\cite{rim2020realblur} (980 test pairs) is scored with its official protocol: it applies the least-squares gain that matches the restoration to the reference, aligns the pair with an ECC homography~\cite{evangelidis2008ecc}, and scores only the pixels covered by the warp.
GoPro~\cite{nah2017gopro} (1111 frames) is scored on the whole frame without alignment.
One implementation scores every method and the blurry input on the same images, using 8-bit RGB values scaled to $[0,1]$.
PSNR is computed on the three RGB channels, with no conversion to luma.
SSIM~\cite{wang2004ssim} follows the official RealBlur implementation: scikit-image~\cite{vanderwalt2014skimage}, Gaussian weights with $\sigma{=}1.5$, a 5-pixel border removal, and channel averaging; on GoPro the mask contains the whole frame.
As a cross-check, RealBlur-J SSIM agrees with the published values to within 0.0005 for methods whose PSNR we reproduce.
On GoPro, the same implementation gives SSIM values 0.017 to 0.020 below the published values despite matching PSNR to within 0.03\,dB.
We therefore compare GoPro SSIM only among outputs rescored by our implementation.
DISTS~\cite{ding2020dists} comes from pyiqa~\cite{chen2024pyiqa} (version 0.1.16) and LPIPS~\cite{zhang2018lpips} from the AlexNet variant of the authors' package (version 0.1.4); on RealBlur-J both see the aligned, masked pair.
The low-pass variants LPIPS-lp and DISTS-lp apply the same Gaussian filter ($\sigma{=}1$\,px) to the output and the reference first (Sec.~\ref{supp:A_allmetrics}).
The no-reference scores MUSIQ~\cite{ke2021musiq}, NIQE~\cite{mittal2013niqe} and BRISQUE~\cite{mittal2012brisque} use the pyiqa defaults (MUSIQ trained on KonIQ-10k, NIQE and BRISQUE on luma) and score the output as returned, without alignment.
Each metric is computed per image and averaged over the same image set for every method in a table.

\subsection{Compared Methods, Training Data, and Checkpoints}\label{supp:rivals}\label{supp:I_rivals}

\begin{table*}[t]
\centering
\footnotesize
\setlength{\tabcolsep}{4pt}
\caption{\textbf{Training data of every weight set}, as stated in each method's paper. Right: whether the weights
were trained on the training split of each test set (\checkmark), not (--), pretrained on GoPro or on pairs generated
from GoPro training images before fine-tuning ($^{\dagger}$), or not stated (n.s.). Training-set sizes are those the
papers give.}
\label{tab:supp_A_training}
\vspace{3pt}
\begin{tabular}{@{}>{\raggedright\arraybackslash}p{3.0cm}l>{\raggedright\arraybackslash}p{8.1cm}ccc@{}}
\toprule
Method & Weights & Training data & RealBlur-J & GoPro & REDS \\
\midrule
HI-Diff~\cite{chen2023hidiff}, UFPNet~\cite{fang2023ufpnet}, EVSSM~\cite{kong2025evssm}
 & GoPro & GoPro~\cite{nah2017gopro} training set (2,103 pairs) & -- & \checkmark & -- \\
 & RealBlur-J & RealBlur-J~\cite{rim2020realblur} training set (3,758 pairs); initialization not stated & \checkmark & n.s. & -- \\
\addlinespace[2pt]
Concertormer~\cite{kuo2025concertormer}
 & GoPro & GoPro training set & -- & \checkmark & -- \\
 & RealBlur-J & the GoPro model, fine-tuned on the RealBlur-J training set & \checkmark & $^{\dagger}$ & -- \\
\addlinespace[2pt]
FFTformer~\cite{kong2023fftformer}, Stripformer~\cite{tsai2022stripformer} + ID-Blau~\cite{wu2024idblau}
 & GoPro & 10,000 pairs that ID-Blau generates from GoPro training images, then the GoPro training set & -- & \checkmark & -- \\
 & RealBlur-J & the same 10,000 pairs, then the RealBlur-J training set & \checkmark & $^{\dagger}$ & -- \\
\addlinespace[2pt]
J-MKPD~\cite{carbajal2023jmkpd} & single & synthetic motion blur on COCO~\cite{lin2014coco} images & -- & -- & -- \\
DMBSR~\cite{laroche2023dmbsr} & single & synthetic spatially varying blur on COCO images; the kernel field comes from a motion-kernel estimator~\cite{carbajal2021basis} trained on synthetic camera shake of ADE20K~\cite{zhou2017ade20k} images & -- & -- & -- \\
Blur2Seq~\cite{carbajal2025blur2seq} & single & synthetic camera-shake blur on COCO images & -- & -- & -- \\
DeblurDiff~\cite{kong2025deblurdiff} & single & about 500,000 pairs: MC-Blur~\cite{zhang2024mcblur} and RSBlur~\cite{rim2022rsblur}, pairs made from the authors' own videos, and synthetic blur & -- & -- & -- \\
\midrule
\method{} (ours) & single & simulated blur on real source photographs (Sec.~\ref*{sec:simulation}); the estimator uses the same simulator with source photographs judged sharp & -- & -- & -- \\
\bottomrule
\end{tabular}
\end{table*}

We evaluate two complementary groups: benchmark-trained regressors under cross-benchmark transfer, and methods trained once on synthetic or mixed data for general deblurring.
Table~\ref{tab:supp_A_training} records the training data and target-domain access of every released weight set.
We ran every method from its authors' released code and weights on the full test images; where the code needs the image size to be a multiple of a fixed number, the image is reflect-padded at the bottom and right and the output cropped back.
DMBSR is non-blind; as in its authors' experiments on real images, its kernel field comes from the motion-kernel estimator of Carbajal \etal~\cite{carbajal2021basis}, which writes each pixel's kernel as a mixture of 25 basis kernels, and we run it with a noise level of 0.005.

We reran all released weights unchanged and report the values measured by our common implementation.
The reruns generally reproduce published PSNR closely; DeblurDiff reports RealBlur-J without alignment, where its published 25.71\,dB agrees with our unaligned 25.74\,dB, while Table~\ref*{tab:main_benchmark} uses the common aligned protocol.

\paragraph{What each method was trained on.}\label{supp:A_training}

A result is in-domain when the weights were trained on the training split of the benchmark they are tested on; Table~\ref{tab:supp_A_training} lists the training data of every weight set, as stated in each paper.
The six regressors each have one set of weights for GoPro and one for RealBlur-J.
Three of the RealBlur-J sets saw GoPro data before fine-tuning: Concertormer starts from its GoPro model, and FFTformer and Stripformer trained with ID-Blau start from 10,000 pairs that ID-Blau generates from GoPro training images; these are the cells marked $^{\dagger}$ in Table~\ref*{tab:main_benchmark} and below.
We mark prior exposure with $^{\dagger}$ only when it is explicitly documented; no assumption is made from the observed cross-benchmark performance.
The papers of HI-Diff, UFPNet and EVSSM do not document GoPro initialization for their RealBlur-J weights, so these entries remain unmarked.
No evaluated task-specific training or target adaptation uses REDS or the photographs of Lai et al.~\cite{lai2016comparative}.
DeblurDiff uses RSBlur but does not train on RealBlur-J.

\paragraph{Methods without released code.}\label{supp:I_nocode}

At the time of evaluation, GMD~\cite{hu2026gmd}, FideDiff~\cite{liu2026fidediff}, OSDD~\cite{liu2025osdd} and DeblurFlow~\cite{kim2026deblurflow} did not provide a released implementation and weights sufficient to rerun them under the common protocol.
We therefore do not mix their paper-reported values with our rescored results.
GMD is retained only as a separately marked target-adapted reference row using the RealBlur-J values reported by its authors; the other three methods are not included in the quantitative table.

\subsection{Inference Settings of \method{}}\label{supp:settings}\label{supp:I_settings}

Every benchmark number of \method{} uses one checkpoint and the following settings on every test set.
The configuration was fixed using simulated development images; neither RealBlur-J nor GoPro was used to select these values.
\textbf{Sampler:} \upd{28} Euler steps of FLUX's flow-matching scheduler, with its default resolution-dependent time shift, starting from pure noise.
\textbf{Guidance:} $s_y{=}\upd{1.15}$ on the observation and $s_z{=}\upd{1.3}$ on the field (the two-scale guidance of Sec.~\ref*{sec:simulation}), three transformer passes per step; the guidance input of FLUX.1-dev is \upd{1.0}.
\textbf{Field-adapter scale:} \upd{1.15} on the field-stream LoRAs, where 1 is the trained value.
\textbf{Prompt:} ``A high quality sharp photo'' for every image.
\textbf{Field:} estimated from the blurry image as in Sec.~\ref*{sec:estimator}.
\textbf{Size:} the whole image at native size, reflect-padded to a multiple of 16 pixels and cropped back; no tiling.
\textbf{Seeds:} \upd{1001} for a single sample; \upd{1001--1008} for the rows with $k{>}1$ (defined below).

\paragraph{Multi-sample operating points.}\label{supp:op_defs}
\method{} can return several restorations of an image; the bottom rows of Table~\ref*{tab:main_benchmark} combine or choose among them.
All samples use the settings above and differ only in the initial-noise seed: eight per image, seeds 1001 to 1008, with seed 1001 reported in Table~\ref*{tab:main_benchmark}.
An option needs no reference unless stated, and costs the number of samples it uses (each 28 steps of three transformer passes).
\begin{itemize}\setlength\itemsep{0pt}\setlength\topsep{2pt}
\item \textbf{Single sample:} one restoration from seed 1001. Sec.~\ref{supp:operating_points} also summarizes the metrics across all eight seeds.
\item \textbf{Mean} or \textbf{median of $k$:} the per-pixel mean or median of $k$ samples; for even $k$ the median averages the two middle values.
\item \textbf{Robust merge (hdr) of $k$:} the sample with the best re-blur score is used as an anchor, and residuals $d$ from the remaining samples are averaged with weights $\lambda^2/(d^2{+}\lambda^2)$, where $\lambda{=}0.02$.
\item \textbf{Medoid of $k$:} the sample with the smallest mean distance to the others (root-mean-square difference after $4{\times}4$ average pooling), returned unchanged.
\item \textbf{Best by re-blur:} each sample is reblurred in linear light using the estimated field; the one closest to the input in LPIPS is kept, while \emph{worst by re-blur} keeps the farthest as a control. For $k{<}8$, a mean, median or hdr uses the $k$ samples best by re-blur.
\item \textbf{Chosen with the reference:} samples ranked by their LPIPS to the reference; these rows are bounds, not methods.
\end{itemize}
The two-sample mean costs two samples; all other combinations use eight.

\FloatBarrier\section{Full Benchmark Results}\label{supp:benchmark}\label{supp:S6}\label{supp:A}\label{supp:B}\label{supp:F}

This section expands the benchmark evidence behind Table~\ref*{tab:main_benchmark} and Sec.~\ref*{sec:exp_bench}.
It first measures sensitivity to the sampling seed and the number of samples, then tests whether the perceptual advantage survives low-pass filtering and holds image by image.
It finally examines two limitations of metric-based evaluation, noisy low-light references and no-reference scores, and provides additional qualitative comparisons.
As in Table~\ref*{tab:main_benchmark}, cells whose released checkpoints used data derived from the evaluated benchmark are marked $^{\dagger}$ and excluded from the target-unseen ranking; GMD is listed separately because it adapts to unlabeled observations from the target domain.
Figure~\ref{fig:supp_A_more_out} additionally includes one explicitly marked in-domain row for visual context.

Cross-benchmark transfer is difficult: all six RealBlur-J checkpoints fall below the blurry input in GoPro PSNR, and two of the six GoPro checkpoints do so on RealBlur-J (Table~\ref*{tab:main_benchmark}).

\subsection{One Sample and Several Samples}\label{supp:operating_points}\label{supp:B_defs}\label{supp:B_table}

\begin{table*}[t]
\centering
\scriptsize  %
\setlength{\tabcolsep}{5.5pt}
\caption{\textbf{Single- and multi-sample inference from one checkpoint} on RealBlur-J and GoPro. The upper block repeats the blurry input and competing methods from Table~\ref*{tab:main_benchmark}; the lower block reports \method{} operating points using seeds 1001--1008. ``Samples'' is the number of restorations required per image, and ``Ref.'' indicates whether the option uses the sharp reference. The options are defined in Sec.~\ref{supp:op_defs}. \textbf{Bold} and \underline{underlined} values mark the best and second-best reference-free \method{} options; reference-selected rows are oracle bounds and are not ranked.}
\label{tab:supp_options}
\vspace{3pt}
\begin{tabular}{@{}lcccccccccc@{}}
\toprule
 & & & \multicolumn{4}{c}{RealBlur-J} & \multicolumn{4}{c}{GoPro} \\
\cmidrule(lr){4-7}\cmidrule(lr){8-11}
Method or option & Samples & Ref. & PSNR$\uparrow$ & SSIM$\uparrow$ & LPIPS$\downarrow$ & DISTS$\downarrow$ & PSNR$\uparrow$ & SSIM$\uparrow$ & LPIPS$\downarrow$ & DISTS$\downarrow$ \\
\midrule
Blurry input &  &  & 27.68 & 0.8254 & 0.2147 & 0.1542 & 25.64 & 0.7903 & 0.2910 & 0.1767 \\
\addlinespace[2pt]
\multicolumn{11}{@{}l}{\textit{Compared methods, cross-benchmark transfer: GoPro$\to$RealBlur-J; RealBlur-J$\to$GoPro}} \\
HI-Diff &  &  & 29.15 & 0.8898 & 0.1387 & 0.1050 & 24.11 & 0.8087 & 0.1860 & 0.1161 \\
UFPNet &  &  & 30.32 & 0.8894 & 0.1395 & 0.1095 & 24.88 & 0.8214 & 0.1716 & 0.1034 \\
EVSSM &  &  & 27.55 & 0.8547 & 0.1746 & 0.1204 & 24.18 & 0.8170 & 0.1574 & 0.0960 \\
Concertormer &  &  & 28.82 & 0.8778 & 0.1482 & 0.1088 & 24.49\rlap{$^{\dagger}$} & 0.8162\rlap{$^{\dagger}$} & 0.1846\rlap{$^{\dagger}$} & 0.1119\rlap{$^{\dagger}$} \\
FFTformer+ID-Blau &  &  & 24.81 & 0.7763 & 0.2724 & 0.1689 & 22.91\rlap{$^{\dagger}$} & 0.8000\rlap{$^{\dagger}$} & 0.1668\rlap{$^{\dagger}$} & 0.1014\rlap{$^{\dagger}$} \\
Stripformer+ID-Blau &  &  & 28.93 & 0.8805 & 0.1395 & 0.1041 & 24.59\rlap{$^{\dagger}$} & 0.8135\rlap{$^{\dagger}$} & 0.1550\rlap{$^{\dagger}$} & 0.0934\rlap{$^{\dagger}$} \\
\addlinespace[2pt]
\multicolumn{11}{@{}l}{\textit{Compared methods, no task-specific training on either evaluation benchmark}} \\
J-MKPD &  &  & 28.60 & 0.8725 & 0.1499 & 0.1138 & 26.20 & 0.8205 & 0.1995 & 0.1146 \\
DMBSR &  &  & 27.96 & 0.8578 & 0.1512 & 0.1150 & 24.54 & 0.7638 & 0.1995 & 0.1098 \\
Blur2Seq &  &  & 29.13 & 0.8753 & 0.1615 & 0.1179 & 25.74 & 0.8065 & 0.2361 & 0.1278 \\
DeblurDiff &  &  & 27.08 & 0.7910 & 0.1496 & 0.1070 & 24.14 & 0.7227 & 0.2232 & 0.1241 \\
\midrule
\multicolumn{11}{@{}l}{\textit{\method{} (ours): single sample}} \\
single sample, average of 8 seeds & 1 & no & \upd{29.04} & \upd{0.8603} & \upd{0.1095} & \upd{0.0838} & \upd{27.10} & \upd{0.8380} & \underline{\upd{0.1029}} & \underline{\upd{0.0532}} \\
\quad $\pm$ s.d.\ over the 8 seeds &  &  & \upd{0.23} & \upd{.0069} & \upd{.0038} & \upd{.0027} & \upd{0.13} & \upd{.0015} & \upd{.0009} & \upd{.0004} \\
seed 1001 (Table~\ref*{tab:main_benchmark}) & 1 & no & \upd{29.12} & \upd{0.8628} & \upd{0.1073} & \underline{\upd{0.0822}} & \upd{26.93} & \upd{0.8363} & \upd{0.1042} & \upd{0.0536} \\
\addlinespace[2pt]
\multicolumn{11}{@{}l}{\textit{One sample chosen among 8}} \\
medoid of 8 & 8 & no & \upd{29.36} & \upd{0.8660} & \upd{0.1062} & \textbf{\upd{0.0814}} & \upd{27.28} & \upd{0.8398} & \textbf{\upd{0.1020}} & \textbf{\upd{0.0528}} \\
best by re-blur of 8 & 8 & no & \upd{28.97} & \upd{0.8562} & \upd{0.1118} & \upd{0.0854} & \upd{27.05} & \upd{0.8361} & \upd{0.1040} & \underline{\upd{0.0532}} \\
worst by re-blur of 8 (control) & 8 & no & \upd{28.83} & \upd{0.8613} & \upd{0.1106} & \upd{0.0839} & \upd{27.06} & \upd{0.8397} & \upd{0.1026} & \upd{0.0535} \\
\addlinespace[2pt]
\multicolumn{11}{@{}l}{\textit{Mean of $k$}} \\
mean of 2, seeds 1001 and 1002 & 2 & no & \upd{29.76} & \upd{0.8800} & \textbf{\upd{0.1053}} & \upd{0.0826} & \upd{27.75} & \upd{0.8563} & \upd{0.1063} & \upd{0.0629} \\
mean of 2, top by re-blur & 8 & no & \upd{29.56} & \upd{0.8737} & \underline{\upd{0.1055}} & \upd{0.0838} & \upd{27.85} & \upd{0.8561} & \upd{0.1058} & \upd{0.0627} \\
mean of 4, top by re-blur & 8 & no & \upd{29.94} & \underline{\upd{0.8845}} & \upd{0.1086} & \upd{0.0873} & \upd{28.33} & \upd{0.8680} & \upd{0.1178} & \upd{0.0760} \\
mean of 8 & 8 & no & \textbf{\upd{30.09}} & \textbf{\upd{0.8895}} & \upd{0.1152} & \upd{0.0924} & \textbf{\upd{28.59}} & \textbf{\upd{0.8749}} & \upd{0.1311} & \upd{0.0876} \\
\addlinespace[2pt]
\multicolumn{11}{@{}l}{\textit{Median of $k$}} \\
median of 4, top by re-blur & 8 & no & \upd{29.86} & \upd{0.8832} & \upd{0.1071} & \upd{0.0862} & \upd{28.24} & \upd{0.8659} & \upd{0.1121} & \upd{0.0693} \\
median of 8 & 8 & no & \underline{\upd{30.05}} & \textbf{\upd{0.8895}} & \upd{0.1120} & \upd{0.0903} & \underline{\upd{28.51}} & \underline{\upd{0.8725}} & \upd{0.1215} & \upd{0.0781} \\
\addlinespace[2pt]
\multicolumn{11}{@{}l}{\textit{hdr of $k$}} \\
hdr of 2, top by re-blur & 8 & no & \upd{29.05} & \upd{0.8618} & \upd{0.1112} & \upd{0.0863} & \upd{27.17} & \upd{0.8422} & \upd{0.1059} & \upd{0.0565} \\
hdr of 4, top by re-blur & 8 & no & \upd{29.10} & \upd{0.8651} & \upd{0.1126} & \upd{0.0880} & \upd{27.23} & \upd{0.8455} & \upd{0.1083} & \upd{0.0602} \\
hdr of 8 & 8 & no & \upd{29.14} & \upd{0.8674} & \upd{0.1139} & \upd{0.0894} & \upd{27.27} & \upd{0.8475} & \upd{0.1104} & \upd{0.0631} \\
\addlinespace[2pt]
\multicolumn{11}{@{}l}{\textit{Chosen with the reference (bounds, not methods)}} \\
best sample by LPIPS & 8 & yes & \upd{29.39} & \upd{0.8672} & \upd{0.1012} & \upd{0.0793} & \upd{27.30} & \upd{0.8407} & \upd{0.0994} & \upd{0.0522} \\
worst sample by LPIPS & 8 & yes & \upd{28.42} & \upd{0.8483} & \upd{0.1219} & \upd{0.0904} & \upd{26.79} & \upd{0.8348} & \upd{0.1070} & \upd{0.0545} \\
mean of the 2 best by reference & 8 & yes & \upd{29.86} & \upd{0.8810} & \upd{0.1025} & \upd{0.0816} & \upd{28.04} & \upd{0.8592} & \upd{0.1043} & \upd{0.0626} \\
mean of the 4 best by reference & 8 & yes & \upd{30.09} & \upd{0.8878} & \upd{0.1085} & \upd{0.0869} & \upd{28.44} & \upd{0.8697} & \upd{0.1178} & \upd{0.0763} \\
\bottomrule
\end{tabular}
\end{table*}

\begin{figure*}[t]
\centering
\includegraphics[width=\textwidth]{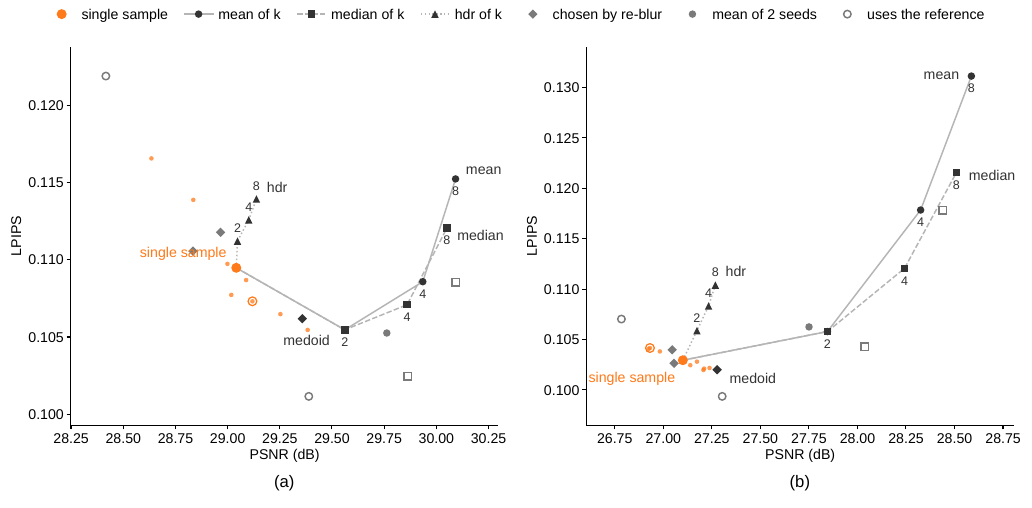}
\caption{\textbf{Operating points of one checkpoint} on (a)~RealBlur-J and (b)~GoPro; lower right is better. Orange dots show the benchmark mean for each single-sample seed, with the ring marking seed 1001 used in Table~\ref*{tab:main_benchmark}. Connected markers show the mean, median and robust (hdr) merge of multiple samples; diamonds show reference-free single-sample selection. Hollow markers use the sharp reference and are oracle bounds rather than deployable methods. The number beside a marker is the number of samples combined.}
\label{fig:supp_pd_plane}
\end{figure*}

\begin{figure*}[t]
\centering
\includegraphics[width=\textwidth]{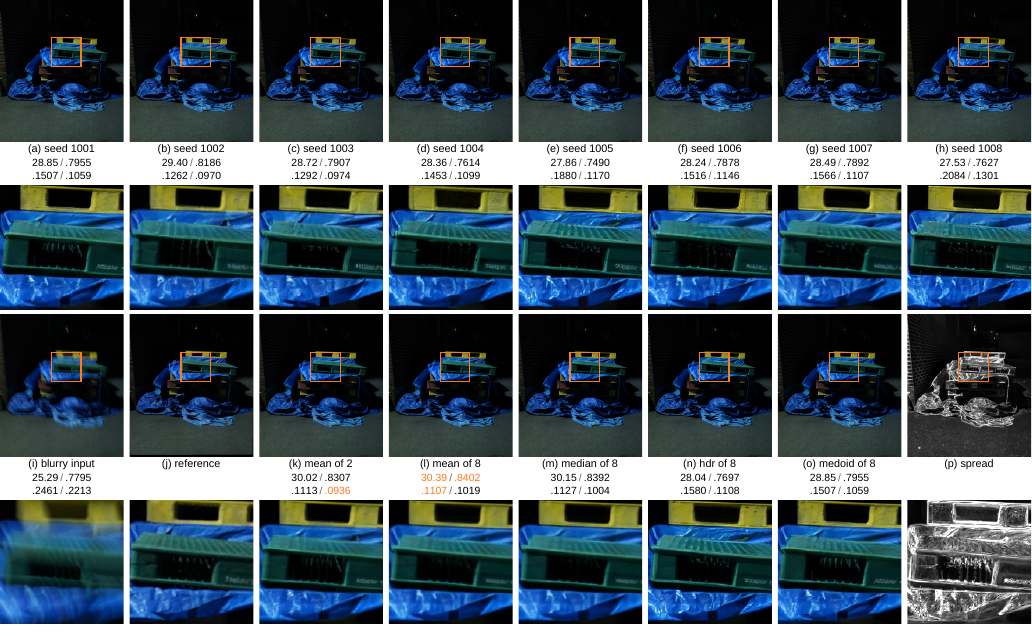}  %
\caption{\textbf{One image, eight samples.} RealBlur-J test image scene218\_blur\_16, selected from the highest-variation candidates (rank 13 of 980 by the standard deviation of LPIPS across the eight seeds). Panels (a--h) show the eight samples; (i) the blurry input; (j) the aligned reference; and (k--o) the mean of two, mean of eight, median of eight, robust (hdr) merge of eight and medoid of eight. Panel (p) shows the per-pixel standard deviation of luma across the samples. Values under the panels are PSNR\,/\,SSIM and LPIPS\,/\,DISTS; the lower rows enlarge the marked region.}
\label{fig:supp_seed_spread}
\end{figure*}

Our rows of Table~\ref*{tab:main_benchmark} are one sample per image with a fixed seed, and three optional rows that use several samples.
Table~\ref{tab:supp_options} shows how much these rows depend on the seed and on the number of samples, with the protocol and images of Table~\ref*{tab:main_benchmark}, and repeats the compared methods of that table so that every option can be read against them; the options are defined in Sec.~\ref{supp:op_defs}.

\textbf{The seed matters, and the same way for most images.}
The standard deviation over seeds of a benchmark's mean is \upd{0.23}\,dB PSNR on RealBlur-J and \upd{0.13}\,dB on GoPro, about ten times what independent per-image variation would give (\upd{0.023} and \upd{0.012}\,dB): a seed moves most images of a set in the same direction.
Seed 1001 ranks \upd{third} of eight in PSNR on RealBlur-J and \upd{seventh} on GoPro, so the single-sample row of Table~\ref*{tab:main_benchmark} lies \upd{0.08}\,dB above the average sample on RealBlur-J and \upd{0.17}\,dB below it on GoPro.
The best seed on one benchmark is not the best on the other (seed 1002 ranks \upd{highest} on RealBlur-J and \upd{sixth} on GoPro), so a seed chosen on test images would not carry over; we keep seed 1001.

\textbf{What each option changes, against one sample.}
The medoid returns an existing sample and improves all four benchmark means slightly.
Averaging two samples improves all four metrics on RealBlur-J, whereas on GoPro it increases PSNR and SSIM at a modest perceptual cost.
Combining more samples moves both datasets further toward distortion fidelity: the mean and median increase PSNR and SSIM while smoothing sample-specific detail, with the median retaining lower LPIPS than the mean at similar PSNR.
The robust (hdr) merge remains closer to a single sample by averaging only where samples differ little from its base sample (Sec.~\ref{supp:op_defs}).
Re-blur ranking offers no gain here: the sample ranked last by re-blur has lower LPIPS than the one ranked first on both benchmarks.

\textbf{The reference bounds.}
Chosen with the reference, the best of eight samples reaches LPIPS \upd{0.1012} on RealBlur-J and \upd{0.0994} on GoPro, and the worst \upd{0.1219} and \upd{0.1070}; this range is what any selector without the reference competes for.

\paragraph{The perception--distortion plane.}\label{supp:B_pd}

Fig.~\ref{fig:supp_pd_plane} places our rows of Table~\ref{tab:supp_options}, and each of the eight seeds, in the plane of PSNR and LPIPS.
The mean and the median of $k$ move the result toward higher PSNR at the price of perceptual quality, as the perception--distortion trade-off predicts~\cite{blau2018pdtradeoff}: the more samples are averaged, the closer the result comes to their per-pixel mean, which lowers the squared error and smooths away detail on which the samples disagree.
The medoid improves both coordinates on both benchmarks, and the mean of two does so on RealBlur-J.
One model thus covers a range of operating points, from a single sample at the perceptual end to the median of eight at the fidelity end; even there, its LPIPS stays below that of every compared method in Table~\ref*{tab:main_benchmark} (\upd{0.1120} vs.\ 0.1387 on RealBlur-J and \upd{0.1215} vs.\ 0.1574 on GoPro, the next-best eligible results; the $^{\dagger}$ cells are higher as well, lowest 0.1550).

\paragraph{One image, eight samples.}\label{supp:B_image}

Fig.~\ref{fig:supp_seed_spread} shows one RealBlur-J image, scene218\_blur\_16, selected from the highest-variation candidates (per-image LPIPS standard deviation \upd{0.028}, rank 13 of 980, against a median of \upd{0.0054}).
The eight samples render the slats of the stacked pallets and the folds of the tarpaulin differently (PSNR \upd{27.53} to \upd{29.40}\,dB, LPIPS \upd{0.126} to \upd{0.208}), and the per-pixel spread~(p) marks these regions.
The mean and the median of eight reach \upd{30.39} and \upd{30.15}\,dB, above every single sample; the medoid is seed \upd{1001}.

\FloatBarrier
\subsection{Low-Pass and Per-Image Checks}\label{supp:allmetrics}\label{supp:A_all}\label{supp:A_allmetrics}\label{supp:F_bench}

On the outputs of Table~\ref*{tab:main_benchmark} we also compute LPIPS and DISTS after a low-pass (LPIPS-lp and DISTS-lp, Sec.~\ref{supp:I_metrics}).
The low-pass applies the same Gaussian filter of $\sigma{=}1$\,px to the output and to the reference; it removes fine grain and sensor noise from both, so neither a method that reproduces the grain of the reference nor one that leaves it out is favored, and the comparison is on coarser structure.
After the low-pass, \method{} still has the best LPIPS-lp and DISTS-lp, by a smaller margin: on RealBlur-J \upd{0.0697} against 0.0743 for UFPNet with GoPro weights (raw LPIPS \upd{0.1073} against 0.1387 for HI-Diff), and on GoPro \upd{0.0717} against 0.1169 for UFPNet with RealBlur-J weights, the next-best result eligible for ranking.
In DISTS-lp it has \upd{0.0584} against 0.0642 for UFPNet on RealBlur-J and \upd{0.0406} against 0.0682 for EVSSM on GoPro, again the next-best eligible results.

\paragraph{Per image.}\label{supp:F_perimage}
Table~\ref*{tab:main_benchmark} compares benchmark means.
Per-image counts show that the perceptual advantage is broad, although less uniform on RealBlur-J.
On GoPro our single sample has lower LPIPS than every eligible compared method at once on \upd{1,085} of the 1,111 frames and lower DISTS on all 1,111.
On RealBlur-J it is simultaneously best among the eligible methods on \upd{648} images in LPIPS and \upd{651} in DISTS, and it beats each individual competitor on at least \upd{77}\% of the images in LPIPS.
The fidelity metrics show the opposite trade-off: our result exceeds UFPNet in RealBlur-J PSNR on only \upd{15}\% of the images.

\FloatBarrier
\subsection{RealBlur-J References in Low Light}\label{supp:rbj_refs}\label{supp:A_refs}

\begin{figure*}[!t]
\centering
\includegraphics[width=0.96\textwidth]{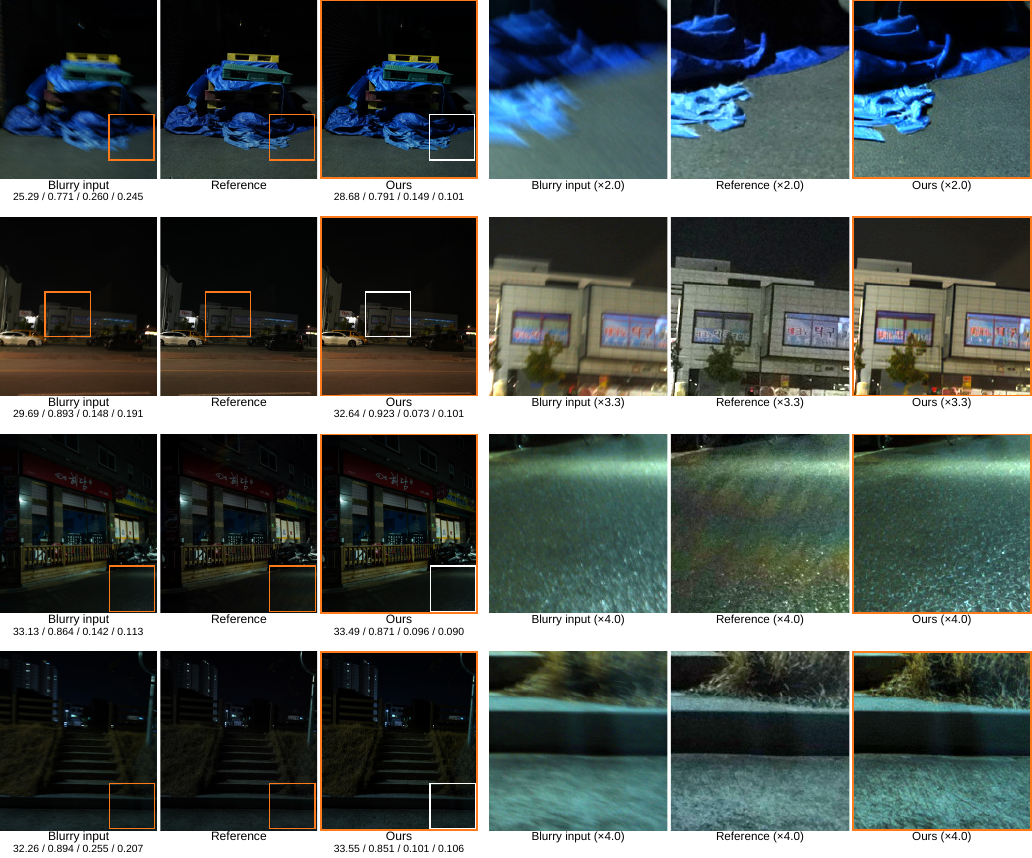}
\caption{\textbf{Low-light references in RealBlur-J.} Each row shows the blurry input, sharp reference and single-sample \method{} output, followed by the same crop brightened by the factor shown in brackets. Values under the full frames are PSNR\,/\,SSIM and LPIPS\,/\,DISTS. Examples are selected using the references alone: from the low-luma subset, we retain the noisiest candidate relative to brightness from each scene and show four high-ranked examples. The crop is taken from the noisiest region of the reference.}
\label{fig:supp_A_refs}
\end{figure*}

Many RealBlur-J references are themselves low-light and noisy.
RealBlur-J was captured with two cameras behind a beam splitter: the reference camera used 1/80\,s at an ISO 40 times higher than the 1/2\,s exposure of the blurred camera, and only the references of RealBlur-R, not of RealBlur-J, were denoised; the authors note that the high-ISO references keep some noise after downsampling~\cite{rim2020realblur}.
Of the 980 test references, 439 have a median luma below 0.18, from 25 of the 50 scenes; in the examples of Fig.~\ref{fig:supp_A_refs}, picked from the references alone by the rule in the caption, they show grain and color noise in flat regions, while the blurred images, exposed 40 times longer at a lower ISO, show less of it.
A restoration that does not reproduce this noise differs from the reference in every flat region, and reference metrics count the difference as error; we did not measure how often this happens, and the low-pass scores of Sec.~\ref{supp:allmetrics} reduce the weight of such grain.
In rows 2 and 3 our restoration carries less of the noise than the reference, and in row 2 it also misdraws the small lettering of the sign.

\FloatBarrier
\subsection{Why We Do Not Rank No-Reference Scores}\label{supp:above_ref}\label{supp:F_why}

\begin{figure*}[!tp]
\centering
\includegraphics[width=\textwidth]{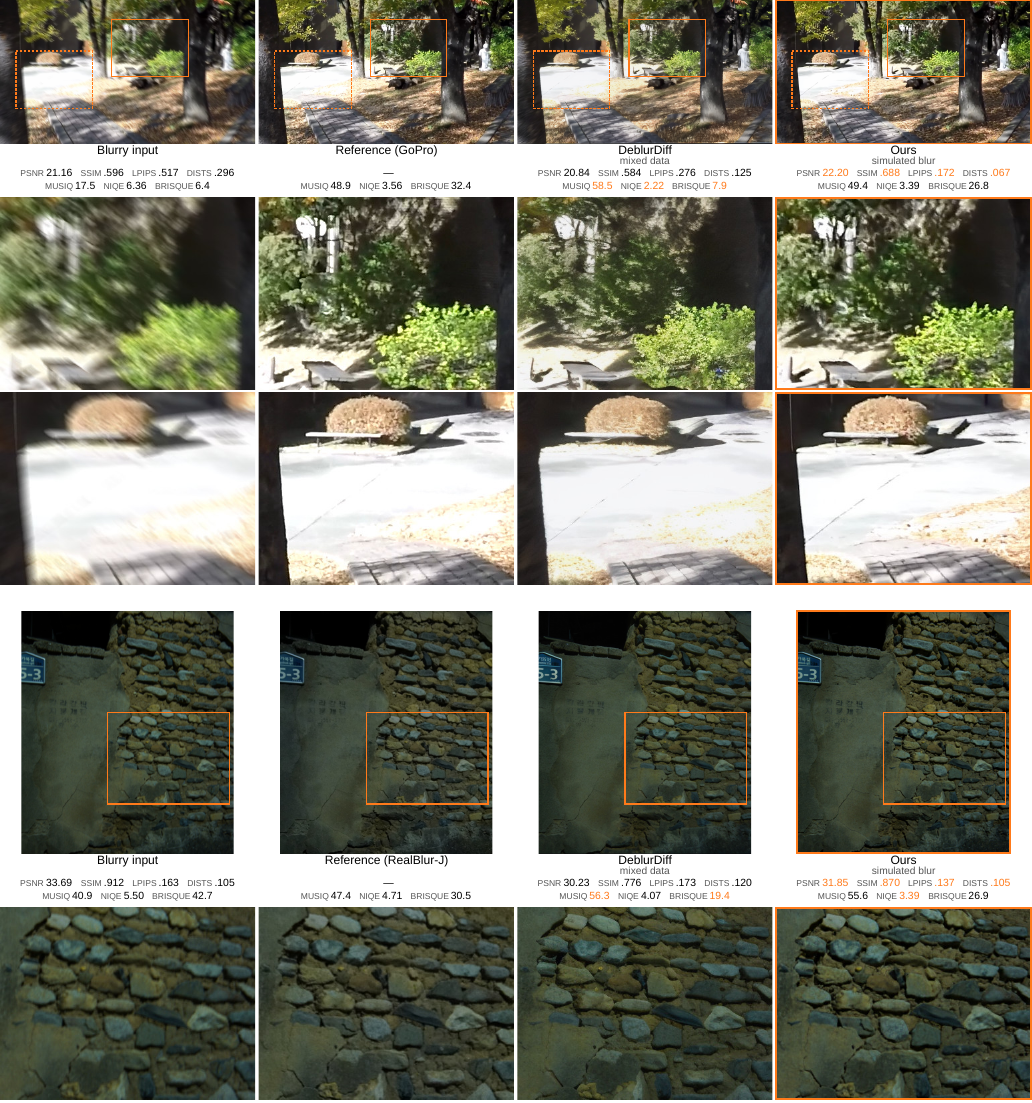}  %
\caption{\textbf{No-reference scores alone do not establish restoration quality.} One GoPro frame and one RealBlur-J image, selected near the median BRISQUE advantage of DeblurDiff over the corresponding sharp reference after excluding images containing people. Columns show the blurry input, reference, DeblurDiff and \method{}, followed by the marked crops. The first metric line reports PSNR, SSIM, LPIPS and DISTS against the reference; the second reports MUSIQ, NIQE and BRISQUE. Orange metric values mark the better of DeblurDiff and \method{}. In both examples the no-reference scores favor DeblurDiff, whereas all four reference metrics favor \method{}.}
\label{fig:supp_F_nr_vs_ref}
\end{figure*}

We do not rank the methods by no-reference scores because these metrics evaluate an image without testing whether its content matches the scene.
On GoPro, DeblurDiff scores better than the sharp reference on BRISQUE~\cite{mittal2012brisque} for all 1,111 frames, on NIQE~\cite{mittal2013niqe} for 1,076 and on MUSIQ~\cite{ke2021musiq} for 1,058, despite an LPIPS of 0.223.
The same pattern appears on RealBlur-J, where it exceeds the reference on MUSIQ and BRISQUE for 931 and 928 of the 980 images.
Figure~\ref{fig:supp_F_nr_vs_ref} illustrates this disagreement.
We therefore use reference metrics on paired benchmarks and human judgments on reference-free photographs (Sec.~\ref{supp:H}).

\FloatBarrier
\subsection{More Comparisons on Images}\label{supp:more_qual}\label{supp:A_more}

\begin{figure*}[!tp]
\centering
\includegraphics[width=\textwidth]{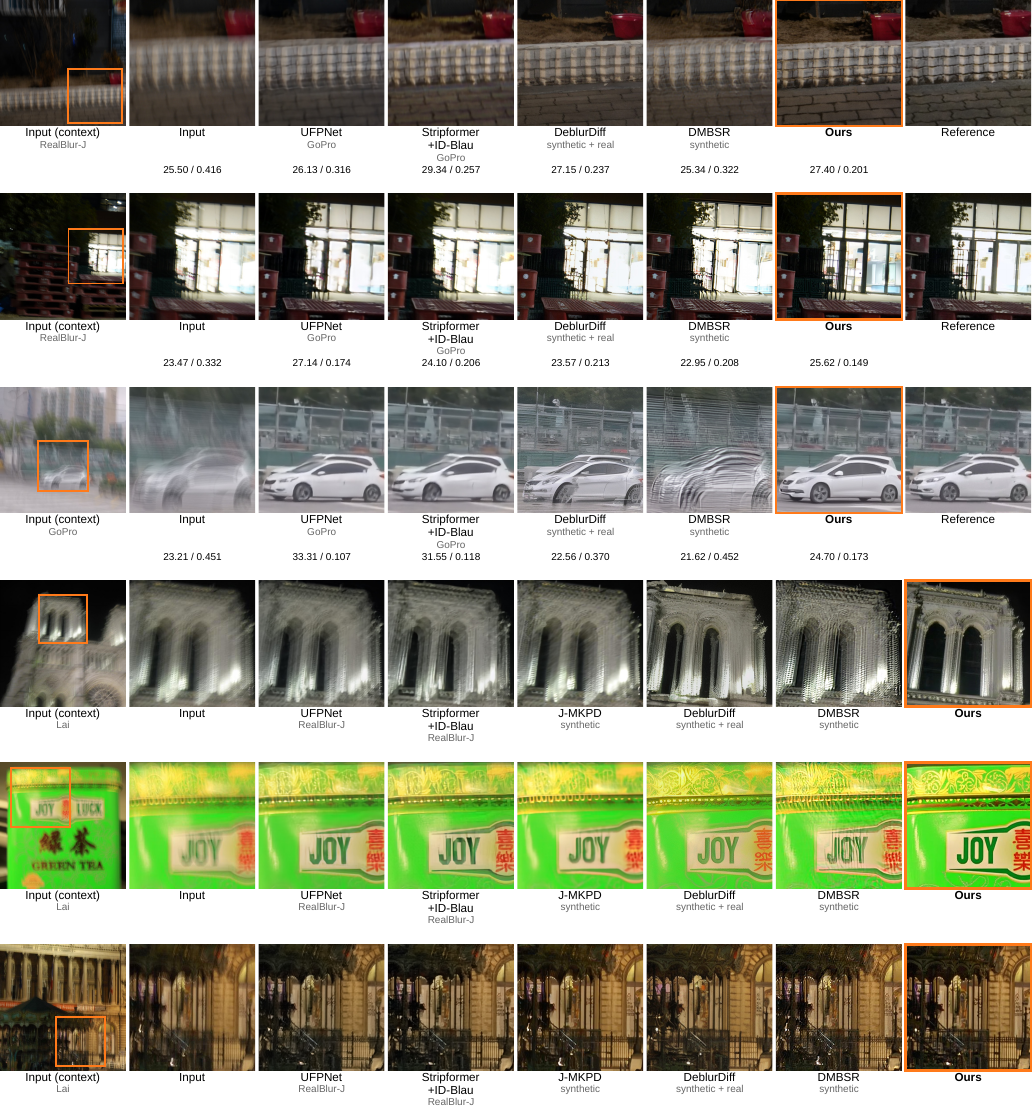}
\caption{\textbf{More comparisons}: RealBlur-J~\cite{rim2020realblur} (rows 1--2), GoPro~\cite{nah2017gopro} (row 3) and photographs of Lai \etal~\cite{lai2016comparative} (rows 4--6).
Each row: the blurry input with the zoom window (left), then the window for the input, for each method and, where one exists, for the reference.
Under each method: the data it was trained on. In rows 1--2 the benchmark-trained regressors use their GoPro weights and in rows 4--6 their RealBlur-J weights, out-of-domain as in Table~\ref*{tab:main_benchmark}. Row 3 is in-domain for them: they use their GoPro weights on a GoPro test frame.
Ours (framed) is a single sample, as in Table~\ref*{tab:main_benchmark}.
Rows 1--3 give PSNR (dB) and LPIPS of the whole image against the reference; the photographs of Lai \etal{} have no reference.}
\label{fig:supp_A_more_out}\label{fig:supp_A_more_lai}
\end{figure*}

Fig.~\ref{fig:supp_A_more_out} extends Fig.~\ref*{fig:exp_real} to more scenes of RealBlur-J, GoPro and the photographs of Lai \etal{}
Rows 1, 2 and 4 to 6 are out-of-domain as in Table~\ref*{tab:main_benchmark}: each benchmark-trained regressor uses the weights of the other benchmark (its RealBlur-J weights on the photographs).
Row 3 is the exception: there UFPNet and Stripformer\,+\,ID-Blau use their GoPro weights on a GoPro test frame, which shows the comparison when the regressors are tested on the benchmark they were trained on.
Our panels are single samples with the settings of Table~\ref*{tab:main_benchmark} (Sec.~\ref{supp:I_settings}).
The zoom window is the $288{\times}288$ window with the most gradient energy in the reference (in the input when there is no reference), chosen without looking at any output.
The six scenes, and the four photographs shown in full below, were selected visually among 62 candidates, which were scenes considered earlier for the comparison figures, images with heavy blur, and the scenes of the human study; they show where the methods differ and are not a random draw (random draws are in Sec.~\ref{supp:H}).
In the two RealBlur-J rows our sample has the lowest LPIPS of the methods shown (\upd{0.201} and \upd{0.149}), and Stripformer\,+\,ID-Blau (29.34 against \upd{27.40}\,dB) and UFPNet (27.14 against \upd{25.62}\,dB) are ahead of it in PSNR.
In the GoPro row the two regressors, in-domain, are ahead of our sample on both scores: 33.31\,dB and 0.107 for UFPNet and 31.55\,dB and 0.118 for Stripformer\,+\,ID-Blau, against \upd{24.70}\,dB and \upd{0.173}.
In the second row the lit shop front is poorly observed in the input; our sample reconstructs a sharp but reference-inconsistent interior, illustrating the ambiguity discussed in Sec.~\ref{supp:failures}.

\begin{figure*}[p]
\centering
\includegraphics[width=\textwidth]{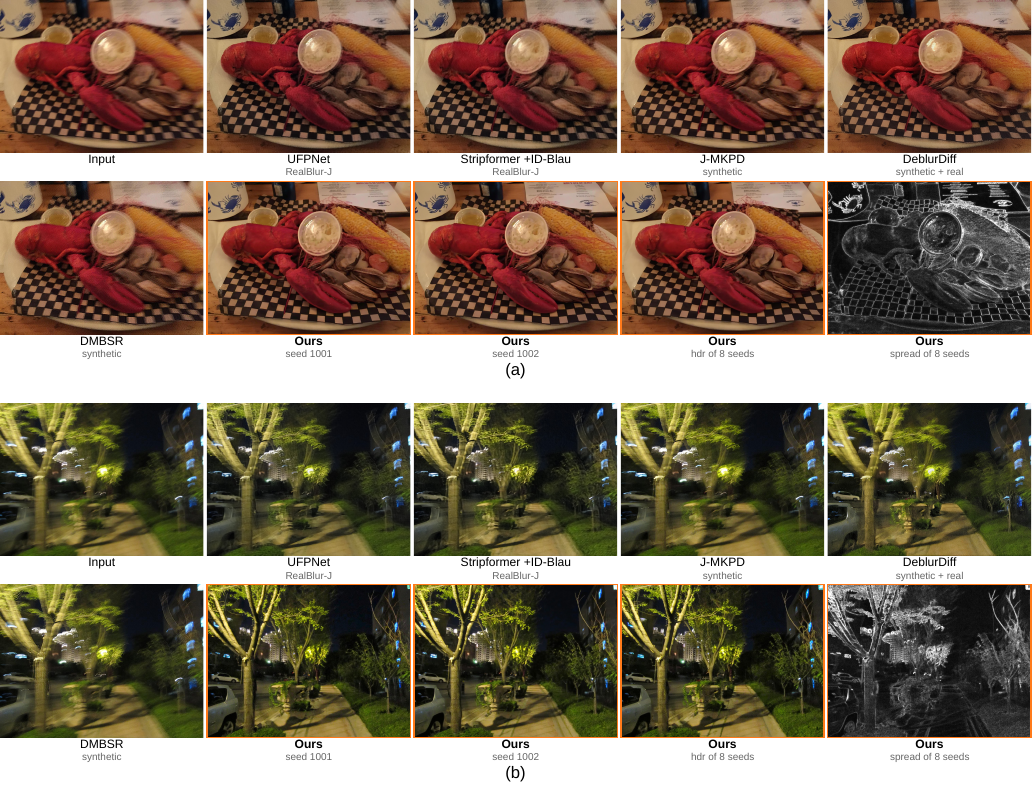}
\caption{\textbf{Two reference-free photographs in full.} For each photograph, every panel is the whole frame at native pixels: the blurry input, five compared methods, two \method{} samples, the robust (hdr) merge of eight seeds (Sec.~\ref{supp:op_defs}) and the per-pixel luma spread across those seeds. The four \method{} panels are framed; spread is black at zero and white at its 99th percentile or above.
The photographs, from Lai \etal~\cite{lai2016comparative}, have no sharp reference.}
\label{fig:supp_F_full_1}
\end{figure*}

\begin{figure*}[p]
\centering
\includegraphics[width=\textwidth]{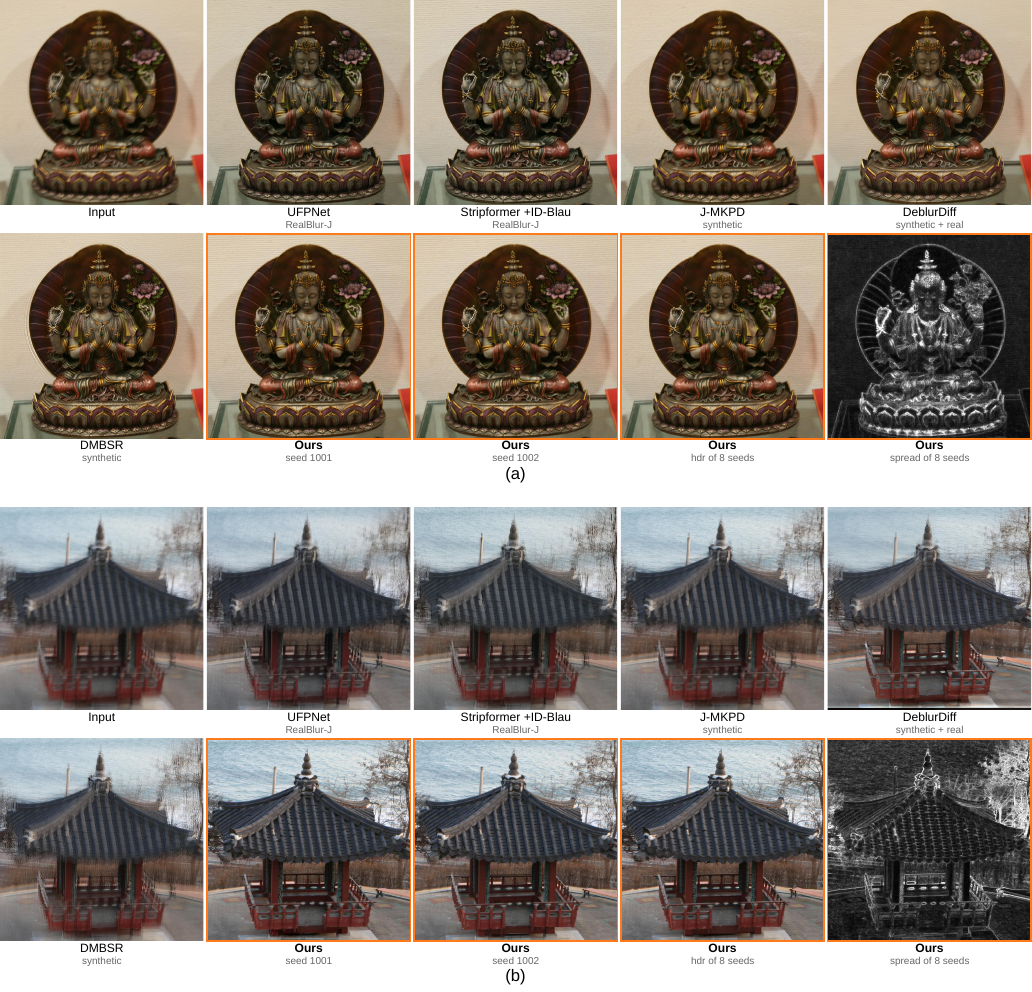}
\caption{\textbf{Two more reference-free photographs in full.} Each row follows Fig.~\ref{fig:supp_F_full_1}: the blurry input, five compared methods, two \method{} samples, the robust (hdr) merge of eight seeds and their per-pixel luma spread. The photographs are from Lai \etal~\cite{lai2016comparative} and have no sharp reference.}
\label{fig:supp_F_full_2}
\end{figure*}

\paragraph{Four photographs in full.}\label{supp:F_big}
Figs.~\ref{fig:supp_F_full_1} and~\ref{fig:supp_F_full_2} show four further photographs of Lai \etal{}, two per page, with every panel a whole frame at its native pixels.
Visually, \method{} produces particularly natural and coherent results in the more challenging lobster, night and pavilion scenes, while its two samples agree on the overall scene structure and differ mainly in fine detail.
The statue provides a milder case in which all displayed methods produce plausible results.
The spread of our samples is concentrated around fine structure, including the food and checkerboard boundaries, leaves and branches, statue ornaments and roof tiles, rather than flat regions.
Since these photographs have no sharp reference, we treat these observations as qualitative rather than as evidence of restoration fidelity.

\FloatBarrier\section{Human Evaluation}\label{supp:human}\label{supp:S7}\label{supp:H}

This section details the preliminary human study reported in Sec.~\ref*{sec:exp_human}: its interface, scene and rival selection, form design, exclusion criteria, consent procedure, and complete results.
The study asks which result appears to be the most realistic sharp version of the observed blurry photograph; participants never see a sharp reference, and none exists for the photographs of Lai et al.

\subsection{Study Protocol and Interface}\label{supp:human_protocol}

\begin{figure*}[!htp]
\centering
\begin{tabular}{@{}c@{\hspace{0.03\textwidth}}c@{}}
\includegraphics[width=0.47\textwidth,trim=0 29.78 300.99 0,clip]{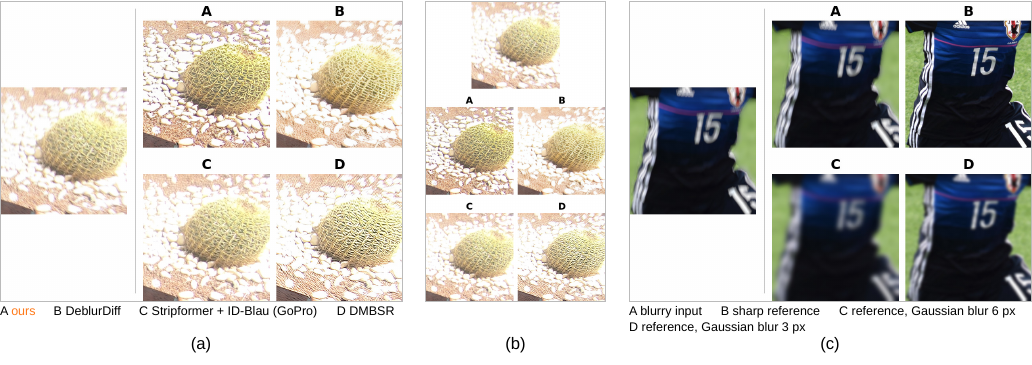} &
\includegraphics[width=0.47\textwidth,trim=301.23 29.78 0 0,clip]{supp_figures/SH_F1_screen.pdf} \\[2pt]
{\small (a)} & {\small (b)}
\end{tabular}
\caption{\textbf{The study interface.} (a)~One screen, the first of version~A (a REDS frame): the blurry input on the left and four restorations, here ours (A), DeblurDiff (B), Stripformer with ID-Blau and GoPro weights (C) and DMBSR (D); participants saw only the letters, and the order changes from screen to screen. (b)~A catch screen, on a simulated scene outside the study: the sharp reference (B) among the blurry input (A) and two Gaussian-blurred copies of the reference (C and D, standard deviation 6 and 3 pixels); a participant who missed either catch screen was excluded.}
\label{fig:supp_H_screen}
\end{figure*}

Each trial presents a blurry crop of 320 to 512 pixels and four restorations labeled A to D: \method{} and three of six rivals (Fig.~\ref{fig:supp_H_screen}a).
Participants select the most realistic sharp version of the blurry photograph, with instructions to avoid strange patterns and artifacts; no sharp reference is shown.
Method positions vary across trials, and participants can zoom the images, which are stored at native resolution.

The task evaluates which output looks most like a realistic sharp version of the observed input, complementing reference-based fidelity evaluation on paired benchmarks.
To keep the images large enough to judge and the survey length manageable, two counterbalanced form versions show \method{} with complementary sets of three rivals; together, they cover all six competitors (Sec.~\ref{supp:human_exclusion}).
This input-plus-alternatives design follows prior restoration user studies~\cite{wu2024osediff,wu2024seesr,jiang2024autodir,yang2024pasd}.

\subsection{Scenes and How They Were Chosen}\label{supp:human_scenes}\label{supp:H_scenes}

\begin{figure*}[tp]
\centering
\includegraphics[width=\textwidth]{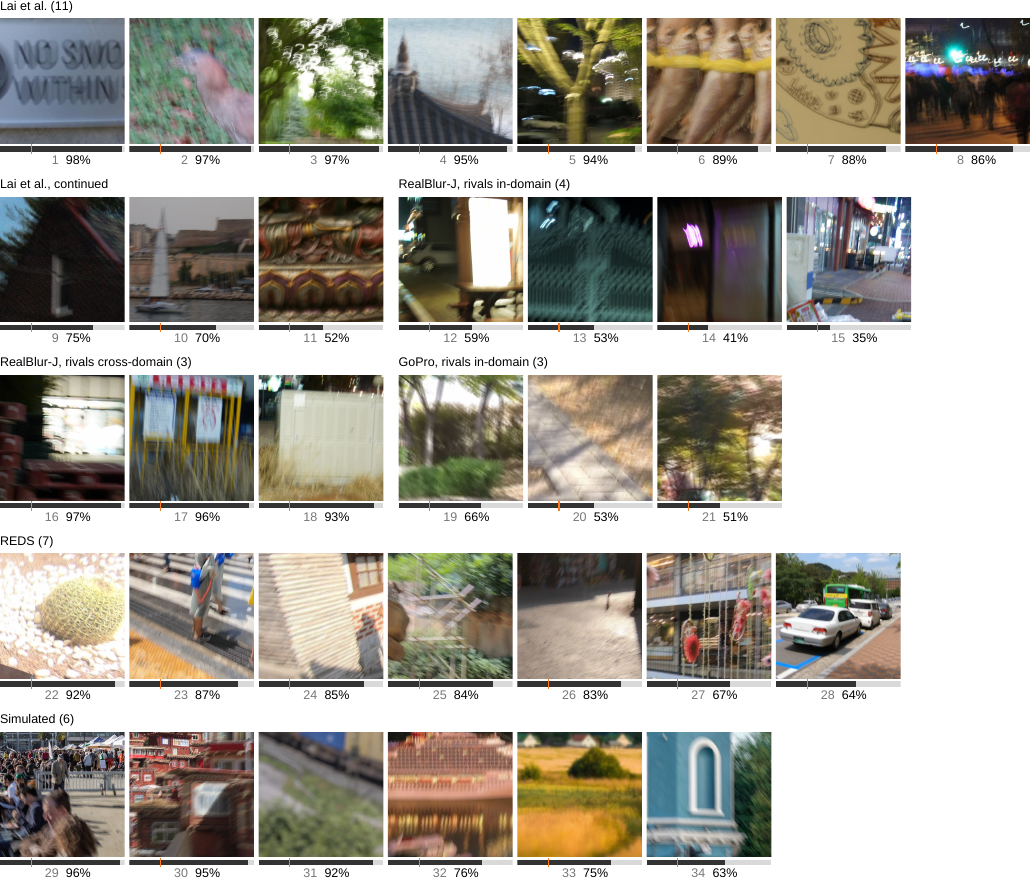}
\caption{\textbf{All 34 scenes of the study.} Each tile is the blurry crop shown to participants; below it are the scene number and the share of participants who selected \method{}, with the orange tick marking chance (25\%). Scenes are grouped by source and, for RealBlur-J, by the rivals' training regime, and sorted within each group by \method{}'s selection rate. The photographs of Lai \etal{} have no sharp reference; the simulated scenes are held-out photographs degraded by our simulator. Table~\ref{tab:supp_H_sources} gives the rival checkpoints used for each group.}
\label{fig:supp_H_scenes}
\end{figure*}

\begin{table}[t]
\centering
\footnotesize
\setlength{\tabcolsep}{3.5pt}
\caption{\textbf{Scene sources and rival checkpoints.} Columns give the number of scenes and the six rivals used for each source. A bullet marks the single released checkpoint of DeblurDiff or DMBSR; for benchmark-trained methods, entries name the checkpoint's training benchmark. The final row states whether those checkpoints are in-domain or cross-domain for the evaluated scenes; Sec.~\ref{supp:human_rivals} defines these terms.}
\label{tab:supp_H_sources}
\vspace{3pt}
\begin{tabular}{@{}lcccccc@{}}
\toprule
Source & Lai et al. & REDS & Simulated & \multicolumn{2}{c}{RealBlur-J} & GoPro \\
\cmidrule(lr){5-6}
Scenes & 11 & 7 & 6 & 4 & 3 & 3 \\
\midrule
\multicolumn{7}{@{}l}{\textit{Rivals shown, and the benchmark their weights were trained on}} \\
DeblurDiff, DMBSR & $\bullet$ & $\bullet$ & $\bullet$ & $\bullet$ & -- & -- \\
Stripformer and FFTformer with ID-Blau, EVSSM, HI-Diff & RealBlur-J & GoPro & RealBlur-J & RealBlur-J & GoPro & GoPro \\
UFPNet, Concertormer & -- & -- & -- & -- & GoPro & GoPro \\
\midrule
Benchmark-trained rivals are & \multicolumn{3}{c}{trained on none of these sources} & in-domain & cross-domain & in-domain \\
\bottomrule
\end{tabular}
\end{table}

The 34 scenes comprise 11 reference-free photographs from Lai et al.~\cite{lai2016comparative}, seven REDS frames~\cite{nah2019reds} unseen during training by all compared methods, six held-out sharp photographs degraded by our simulator, seven RealBlur-J test scenes~\cite{rim2020realblur}, and three GoPro test scenes~\cite{nah2017gopro}.
The simulated inputs are rendered at $768{\times}768$ without sensor noise, and every method operates blind.
Including RealBlur-J and GoPro lets the study also cover benchmark-trained rivals in their own domain, where they are expected to be strongest.

\paragraph{Choosing scenes and windows.}
Scenes and their initial crops were drawn randomly within each source.
For the paired benchmark scenes, an automatic proposal stage restricted the candidate pool to clearly blurred and adequately aligned input--reference pairs.
Using only the blurry input, we then replaced six draws dominated by flat or detailless content and shifted crops that landed on uninformative regions.
No restoration output was inspected during these decisions.
\FloatBarrier

\subsection{Rivals and Their Weights}\label{supp:human_rivals}

The study uses two six-rival pools (Table~\ref{tab:supp_H_sources}).
On the Lai, REDS, simulated and four RealBlur-J scenes, the pool combines the target-independent DeblurDiff~\cite{kong2025deblurdiff} and DMBSR~\cite{laroche2023dmbsr} with four benchmark-trained methods: Stripformer~\cite{tsai2022stripformer} and FFTformer~\cite{kong2023fftformer} trained with ID-Blau~\cite{wu2024idblau}, EVSSM~\cite{kong2025evssm} and HI-Diff~\cite{chen2023hidiff}.
On the GoPro scenes and the remaining three RealBlur-J scenes, the pool comprises these four benchmark-trained methods together with UFPNet~\cite{fang2023ufpnet} and Concertormer~\cite{kuo2025concertormer}, all using their released GoPro checkpoints.
Across the two pools, the study represents all eight competitors named in Sec.~\ref*{sec:exp_human}.

\paragraph{In-domain and cross-domain.}
A benchmark-trained rival is in-domain when its checkpoint was trained on the benchmark supplying the scene, and cross-domain when it was trained on the other benchmark.
DeblurDiff and DMBSR have a single checkpoint trained on neither benchmark and therefore belong to neither category.
For Lai, REDS and the simulated scenes, which belong to neither benchmark, we report the checkpoint source without assigning either label.
In-domain evaluation gives the benchmark-trained rivals access to their intended training domain, whereas \method{} remains unchanged and was trained only with simulated degradations.
GoPro checkpoints are used on REDS and on the GoPro/cross-domain RealBlur-J subset; RealBlur-J checkpoints are used on Lai, the simulated scenes and the in-domain RealBlur-J subset.
RealBlur-J therefore contains both in-domain and cross-domain comparisons.
For its cross-domain subset, we evaluate GoPro checkpoints on RealBlur-J.
The reverse RealBlur-J-to-GoPro direction is not uniformly target-unseen because the released RealBlur-J checkpoints of Concertormer and the ID-Blau variants already used GoPro-derived training data (Table~\ref*{tab:main_benchmark}, dagger footnote).
\method{} runs blind using the estimated field, one sample per scene, and the inference settings of Sec.~\ref*{sec:exp_setup}.
Competing methods use their released checkpoints at native resolution (Sec.~\ref{supp:I}).

\subsection{Forms, Exclusion Criteria and Participants}\label{supp:human_exclusion}

\paragraph{Forms.}
Each form version contains the same 34 study scenes and two catch trials.
For every scene, \method{} is shown with three of six rivals; the other version shows the complementary three.
The ten rival triples form a balanced design in which every rival appears in five triples and every pair in two.
\method{} occupies each of the four positions eight or nine times per version and moves to the diagonally opposite position for the same scene in the other version.
Each version uses one fixed shuffled screen order.
The entry page balances assignment between versions~A and~B and provides computer and phone layouts.

\paragraph{Exclusion and outcome.}
The exclusion criteria and primary outcome were specified before data collection.
Participants are excluded if they miss either catch trial, report having taken the survey before, or submit an incomplete form.
The primary outcome is the share of study trials in which \method{} is selected; chance is 25\%.
Confidence intervals are obtained by resampling participants rather than individual answers, accounting for the 34 repeated judgments from each participant.

\paragraph{Participants.}
Participants were recruited through university and broader community networks, and recipients could forward the invitation; photography or image-processing expertise was not recorded.
Of 165 responses, 13 were excluded: 11 participants missed a catch trial and two reported having taken the survey before.
The analysis therefore includes 152 participants and 5,168 study-trial answers; 74 participants received version~A and 78 received version~B.

\subsection{Consent and Review Status}\label{supp:human_consent}
This is a preliminary study. Participation was voluntary, and no direct identifiers were collected. The first page of every form stated that no name or e-mail address would be requested or recorded, that participation could be stopped at any time, and that the responses would be used only for scientific research. Participants read the information, provided informed consent, and then began the survey.
The forms named neither the authors nor the methods compared.
A full-scale human study is planned with approval of an institutional review board.

\subsection{Detailed Results}\label{supp:human_results}\label{supp:H_results}

\begin{table}[t]
\centering
\footnotesize
\setlength{\tabcolsep}{5pt}
\caption{\textbf{Results per group of scenes}, grouped as in Fig.~\ref*{fig:exp_human} by how the benchmark-trained rivals' training relates to the scenes (Sec.~\ref{supp:human_rivals}). Ours, Strongest rival: the share of the answers that chose it as the most realistic sharp version, over the screens that showed it (chance 25\%), with a 95\% participant-cluster bootstrap interval; ours is on every screen, answered by all 152 participants, and each rival on the screens of one form version. Strongest rival: the most chosen rival of the group, picked after counting. Rival weights: the benchmark the weights of the benchmark-trained rivals were trained on. On the Lai, REDS, simulated and four RealBlur-J scenes, these are four of the six rivals; the other two, DeblurDiff and DMBSR, are trained on synthetic blur and, for DeblurDiff, real pairs of other datasets (Table~\ref*{tab:main_benchmark}), so they are neither in-domain nor cross-domain. The intervals cover participants, not scenes. Last block: all scenes, then all scenes but one source.}
\label{tab:supp_H_subsets}
\vspace{3pt}
\begin{tabular}{@{}lccclc@{}}
\toprule
Group & Scenes & Rival weights & Ours (\%) & \multicolumn{2}{c}{Strongest rival (\%)} \\
\midrule
\multicolumn{6}{@{}l}{\textit{Outside the two benchmarks}} \\
Lai et al., real, no reference & 11 & RealBlur-J & \upd{85.6} \upd{[83.6, 87.6]} & DeblurDiff & \upd{10.6} \upd{[8.7, 12.5]} \\
REDS & 7 & GoPro & \upd{80.4} \upd{[77.0, 83.6]} & DMBSR & \upd{9.9} \upd{[7.3, 12.7]} \\
Simulated (our simulator) & 6 & RealBlur-J & \upd{82.9} \upd{[80.2, 85.4]} & DMBSR & \upd{7.2} \upd{[4.8, 9.9]} \\
\midrule
\multicolumn{6}{@{}l}{\textit{Benchmark-trained rivals on the other benchmark (cross-domain)}} \\
RealBlur-J & 3 & GoPro & \upd{95.4} \upd{[93.2, 97.4]} & UFPNet & \upd{3.0} \upd{[1.2, 5.4]} \\
\midrule
\multicolumn{6}{@{}l}{\textit{Benchmark-trained rivals on their own benchmark (in-domain)}} \\
GoPro & 3 & GoPro & \upd{56.8} \upd{[52.0, 61.6]} & FFTformer + ID-Blau & \upd{18.6} \upd{[13.8, 23.7]} \\
RealBlur-J & 4 & RealBlur-J & \upd{47.0} \upd{[43.1, 51.0]} & DMBSR & \upd{25.6} \upd{[20.8, 30.6]} \\
\midrule
\multicolumn{6}{@{}l}{\textit{All scenes, and with one source left out}} \\
All scenes & 34 & & \upd{77.8} \upd{[75.9, 79.7]} & & \\
Without Lai et al. & 23 & & \upd{74.1} \upd{[72.0, 76.3]} & & \\
Without REDS & 27 & & \upd{77.2} \upd{[75.5, 78.9]} & & \\
Without simulated & 28 & & \upd{76.8} \upd{[74.9, 78.6]} & & \\
Without RealBlur-J & 27 & & \upd{80.5} \upd{[78.5, 82.4]} & & \\
Without GoPro & 31 & & \upd{79.9} \upd{[78.0, 81.7]} & & \\
\bottomrule
\end{tabular}
\end{table}

\begin{table}[t]
\centering
\footnotesize
\setlength{\tabcolsep}{4pt}
\caption{\textbf{Results per rival.} Answers: the answers on screens that showed this rival; each rival is shown once on every scene of its group, in one of the two form versions, so about half of the participants saw it on each scene. Ours chosen, Rival chosen: the share of those answers that chose ours and that chose this rival; the rest went to the two other methods on the screen. Ours vs.\ rival: from the same four-way choices, among the answers that chose either ours or this rival, the share that chose ours, with its 95\% interval; 50\% would be a tie. On the GoPro scenes and the three RealBlur-J scenes with GoPro weights, UFPNet and Concertormer take the place of DeblurDiff and DMBSR (Table~\ref{tab:supp_H_sources}). The weights in the block headings are those of the benchmark-trained rivals; DeblurDiff and DMBSR have a single set.}
\label{tab:supp_H_rivals}
\vspace{3pt}
\begin{tabular}{@{}lcccc@{}}
\toprule
Rival & Answers & Ours chosen (\%) & Rival chosen (\%) & Ours vs.\ rival (\%) \\
\midrule
\multicolumn{5}{@{}l}{\textit{Lai, REDS, simulated and four RealBlur-J scenes; RealBlur-J weights, GoPro weights on REDS}} \\
DeblurDiff            & 2,124 & \upd{78.2} & 9.5  & \upd{89.2} \upd{[87.6, 90.6]} \\
DMBSR                 & 2,124 & \upd{78.8} & 10.2 & \upd{88.5} \upd{[86.8, 90.2]} \\
EVSSM                 & 2,128 & \upd{77.1} & 6.4  & \upd{92.3} \upd{[91.0, 93.6]} \\
FFTformer + ID-Blau   & 2,132 & \upd{80.1} & 4.4  & \upd{94.8} \upd{[93.6, 96.0]} \\
HI-Diff               & 2,128 & \upd{77.6} & 5.3  & \upd{93.7} \upd{[92.4, 94.8]} \\
Stripformer + ID-Blau & 2,132 & \upd{77.5} & 7.8  & \upd{90.9} \upd{[89.2, 92.5]} \\
\midrule
\multicolumn{5}{@{}l}{\textit{Three RealBlur-J and three GoPro scenes; all rivals with GoPro weights}} \\
Concertormer          & 456 & \upd{77.9} & 6.8  & \upd{92.0} \upd{[89.2, 94.5]} \\
EVSSM                 & 456 & \upd{76.3} & 7.2  & \upd{91.3} \upd{[88.3, 94.1]} \\
FFTformer + ID-Blau   & 456 & \upd{74.1} & 10.5 & \upd{87.6} \upd{[84.1, 90.8]} \\
HI-Diff               & 456 & \upd{73.9} & 8.6  & \upd{89.6} \upd{[86.8, 92.3]} \\
Stripformer + ID-Blau & 456 & \upd{78.3} & 7.0  & \upd{91.8} \upd{[88.9, 94.4]} \\
UFPNet                & 456 & \upd{76.1} & 7.7  & \upd{90.8} \upd{[87.8, 93.6]} \\
\bottomrule
\end{tabular}
\end{table}

\begin{table}[t]
\centering
\footnotesize
\setlength{\tabcolsep}{5pt}
\caption{\textbf{The same rival on its own benchmark and on the other.} Ours vs.\ rival as in Table~\ref{tab:supp_H_rivals} (among the answers that chose either, the share that chose ours, with its 95\% interval; 50\% would be a tie), for the six benchmark-trained rivals on the RealBlur-J and GoPro screens only. In-domain: with the weights of the benchmark on screen, on the four RealBlur-J scenes with RealBlur-J weights and the three GoPro scenes (GoPro weights); UFPNet and Concertormer are not shown on the four RealBlur-J scenes, so their in-domain screens are the GoPro scenes. Cross-domain: with the other benchmark's weights, on the three RealBlur-J scenes with GoPro weights.}
\label{tab:supp_H_inout}
\vspace{3pt}
\begin{tabular}{@{}lcc@{}}
\toprule
& \multicolumn{2}{c}{Ours vs.\ rival (\%)} \\
\cmidrule(l){2-3}
Rival & In-domain & Cross-domain \\
\midrule
EVSSM                 & \upd{73.4} \upd{[68.9, 78.0]} & \upd{99.5} \upd{[98.6, 100]} \\
FFTformer + ID-Blau   & \upd{79.4} \upd{[74.8, 83.9]} & \upd{97.3} \upd{[95.0, 99.1]} \\
HI-Diff               & \upd{75.7} \upd{[71.3, 80.1]} & \upd{99.1} \upd{[97.7, 100]} \\
Stripformer + ID-Blau & \upd{77.3} \upd{[72.8, 81.4]} & \upd{99.1} \upd{[97.6, 100]} \\
UFPNet                & \upd{82.1} \upd{[75.6, 87.8]} & \upd{96.9} \upd{[94.4, 99.1]} \\
Concertormer          & \upd{82.9} \upd{[77.5, 88.3]} & \upd{98.6} \upd{[96.9, 100]} \\
\bottomrule
\end{tabular}
\end{table}

\paragraph{By source and by rival.}
Over all 34 scenes, ours is chosen on \upd{77.8}\% of the answers (chance 25\%).
On the three sources outside the two benchmarks, Lai et al., REDS and the simulated scenes, ours is chosen on \upd{80.4--85.6}\% of the answers and the strongest rival on at most \upd{10.6}\% of the answers on the screens that showed it (Table~\ref{tab:supp_H_subsets}).
Where the benchmark-trained rivals are in-domain, ours is chosen on \upd{56.8}\% of the answers on the three GoPro scenes and \upd{47.0}\% on the four RealBlur-J scenes, about twice chance, against \upd{18.6}\% and \upd{25.6}\% for the strongest rival.
On these RealBlur-J scenes the strongest rival is DMBSR, trained on synthetic blur, followed by the in-domain EVSSM (\upd{20.7}\%).
Among the answers that chose either ours or a given benchmark-trained rival, ours has \upd{73--83}\% in-domain (Table~\ref{tab:supp_H_inout}).
Against cross-domain rivals, this share rises to \upd{97--99.5}\%, and ours is chosen on \upd{95.4}\% of the answers.
Over all of its screens, no rival is chosen on more than \upd{10.5}\% of the answers, and among the answers that chose either ours or a given rival, ours has \upd{87.6--94.8}\% (Table~\ref{tab:supp_H_rivals}); the most chosen are FFTformer with ID-Blau where it has GoPro weights (\upd{10.5}\%), DMBSR (\upd{10.2}\%) and DeblurDiff (\upd{9.5}\%).

\paragraph{Per scene and per participant.}
Within a form version, all participants saw the same four options, so the fair per-scene comparison is per version: ours was chosen most often in \upd{65} of the 68 scene--version pairs.
The three exceptions are in version~B: two of the four RealBlur-J scenes on which the benchmark-trained rivals are in-domain, where DMBSR and EVSSM were chosen more often, and one photograph of Lai et al., where ours tied with DeblurDiff.
The lowest shares of ours are \upd{35}\%, \upd{41}\% and \upd{51}\% (Fig.~\ref{fig:supp_H_scenes}), on these two RealBlur-J scenes and one GoPro scene, shown with every option in Fig.~\ref{fig:supp_G_lose}.
The result is not carried by a few people: each of the 152 participants chose ours more often than chance, and \upd{149} chose it on more than half of their 34 screens.
The median participant chose ours on \upd{79.4}\% of the screens, half of them between \upd{70.6}\% and \upd{85.3}\%, and the lowest on \upd{32.4}\%.
Pooling the two form versions does not favour ours: it is chosen on \upd{77.1}\% of the answers in version~A and \upd{78.6}\% in version~B, and on \upd{77.2}\% with the phone layout and \upd{83.5}\% with the computer one, a small group of 15 people.

\paragraph{What the numbers cover.}\label{supp:H_scope}
The intervals cover participants for these 34 scenes, not other scenes.
The groups are small, three to eleven scenes, and single scenes range from \upd{35}\% to \upd{98}\% (Fig.~\ref{fig:supp_H_scenes}), so the per-group numbers are descriptive.
Leaving out one source at a time, ours is chosen on \upd{74.1--80.5}\% of the answers, lowest without the photographs of Lai et al. and highest without RealBlur-J (Table~\ref{tab:supp_H_subsets}, last block).

\begin{figure*}[p]  %
\centering
\includegraphics[width=0.99\textwidth]{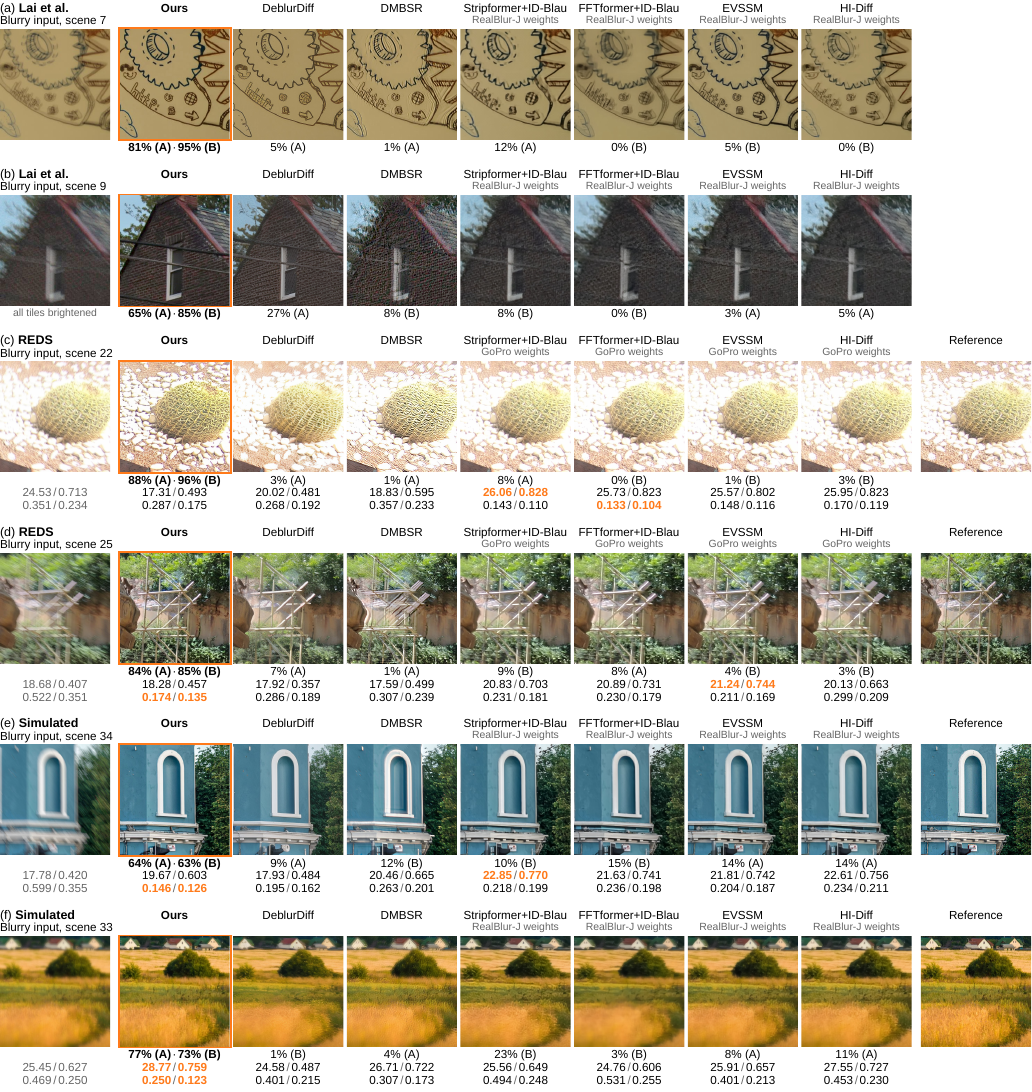}
\caption{\textbf{Ours and all six compared methods on two scenes each of Lai \etal{}, REDS and the simulated set.} Rows: (a, b) photographs of Lai \etal{}; (c, d) REDS frames; (e, f) simulated scenes; for each dataset, the first two scenes of form version~A, numbered as in Fig.~\ref{fig:supp_H_scenes}. Left to right: blurry input, ours (orange frame), the six rivals and, where the scene has one, the sharp reference; the weights of each rival are named above its tile. Every tile is the $320{\times}320$-pixel window participants judged, at native pixels. Under each tile: the share of the answers that chose it in the form version that showed it (A or B; ours was in both), in bold for the most chosen option of the version; then PSNR (dB) / SSIM and LPIPS / DISTS of the window against the reference window, orange for the best value in the row among ours and the six rivals, grey and not ranked for the input. Participants saw neither the reference nor these numbers; the photographs of Lai \etal{} have no reference, so their rows have no metrics. Row (b) is brightened for display, every tile by the same curve, $255\,(x/255)^{1/1.8}$; Fig.~\ref{fig:supp_H_scenes} shows its input as participants saw it.}
\label{fig:supp_H_allrivals_cur}
\end{figure*}

\begin{figure*}[tp]
\centering
\includegraphics[width=0.922\textwidth]{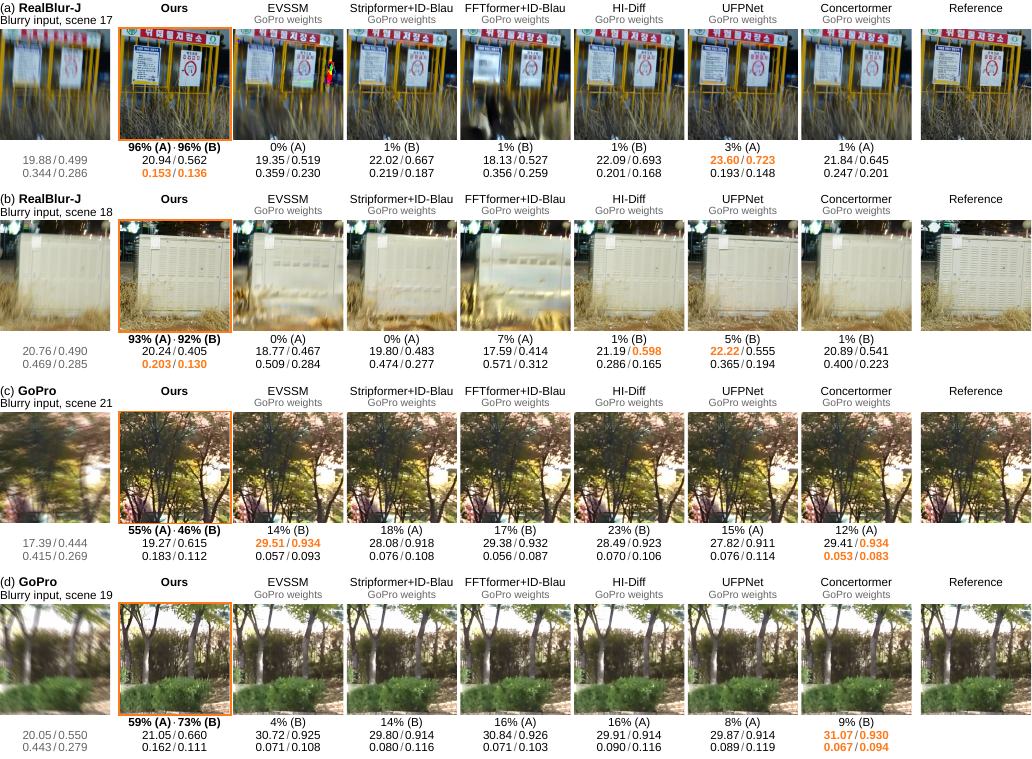}
\caption{\textbf{Ours and all six compared methods on two RealBlur-J and two GoPro scenes.} Rows: (a, b) RealBlur-J, both with cross-domain rivals; (c, d) GoPro; chosen, numbered and laid out as in Fig.~\ref{fig:supp_H_allrivals_cur}, with the sharp reference (for RealBlur-J, warped onto the blurry input so that the two line up). All six rivals use their GoPro weights: on the GoPro scenes they are in-domain, on the RealBlur-J scenes cross-domain. Numbers under each tile as in Fig.~\ref{fig:supp_H_allrivals_cur}.}
\label{fig:supp_H_allrivals_rand}
\end{figure*}

\paragraph{Examples.}
Figures~\ref{fig:supp_H_allrivals_cur} and~\ref{fig:supp_H_allrivals_rand} show ten scenes, two per dataset, with ours and all six rivals side by side.\label{supp:human_trials}
Where the benchmark-trained rivals run cross-domain, their failures are plain to see: on the two RealBlur-J scenes they leave smeared structure and, for EVSSM, a colored blotch (Fig.~\ref{fig:supp_H_allrivals_rand}a,\,b), and ours was chosen on \upd{96}\% and \upd{93}\% of the answers.
In-domain the contest is closer: on the two GoPro scenes the rivals come close to the reference in all four metrics (Fig.~\ref{fig:supp_H_allrivals_rand}c,\,d), and ours was still chosen most often in both form versions, in \upd{51}\% and \upd{66}\% of the answers.
Preference and reference metrics can disagree: on the REDS frame of Fig.~\ref{fig:supp_H_allrivals_cur}c the benchmark-trained rivals reach a PSNR above 25.5\,dB against the reference, yet \upd{92}\% of the answers chose ours.

\FloatBarrier\section{Field Dependence and Controlled Restoration}\label{supp:field_control}\label{supp:S8}\label{supp:D}\label{supp:C}

This section tests whether \method{} uses the supplied kernel field and whether changing that field changes the requested restoration while the observation and network are held fixed.
We first compare null, estimated, and exact fields, and then evaluate controlled field errors, selective blur removal, removal strength, and local keep edits.
Fig.~\ref{fig:supp_C_fields} complements these reference-based controls with qualitative field substitutions on real photographs without sharp references.

\subsection{Settings}\label{supp:control_settings}\label{supp:D_settings}

Unless stated otherwise, all experiments use the checkpoint and inference configuration reported in Sec.~\ref{supp:settings}.
Within each controlled comparison, the observation, checkpoint, sampling seeds, and inference settings are fixed; only the supplied kernel field changes.

In the edit tests, the field is constructed from known simulator kernels and then modified; the estimator is used only for the estimated-field condition of the keep experiment.
Inputs are held-out validation photographs degraded with the training simulator, with Gaussian noise and without camera processing.
The corresponding target retains the blur that the supplied field does not ask the model to remove and is rendered without noise.

The wrong-field control uses six held-out photographs: five with observable directional structure and a nearly textureless surface included as a negative control; Fig.~\ref{fig:supp_D_wrong_curve} summarizes the five structured images.
The removal-dial test uses 36 photographs spanning six content strata and three blur-severity bands, and the selective-removal test uses 18 of these photographs.
The local-keep test uses a separate set of 24 scenes.

\subsection{Null, Estimated, and Exact Fields}\label{supp:null_est_exact}\label{supp:D_needed}

To isolate the contribution of the field, we restore each input with the same model and sampling seed under three field conditions: the learned null code, which provides no blur information; the field predicted by our estimator; and, for simulated scenes, the exact field used to generate the observation.
We evaluate 55 held-out simulated scenes---48 with a uniform field and seven with per-object fields---spanning three blur severities, together with the full RealBlur-J test set of 980 images.
Each simulated scene uses a newly sampled blur; exact fields are available only for these scenes.

As shown in Table~\ref*{tab:exp_hint}, the estimated field improves all four metrics over the null code on both datasets.
On simulated scenes, the exact field further improves every metric and yields lower LPIPS than the estimated field on \upd{40} of 55 scenes, showing both that the restorer uses the supplied degradation information and that field estimation leaves measurable headroom.
On the simulated set, the exact field reduces LPIPS from 0.409 for the blurry input to \upd{0.190}, while its average PSNR remains slightly below the input (\upd{24.98} vs.\ 25.12\,dB).
Under heavy blur, where there is more distortion to recover, it also raises PSNR from 21.77 to \upd{23.31}\,dB.
On RealBlur-J, the estimated field raises PSNR from 27.68 to \upd{29.12}\,dB.

\paragraph{Three fields on photographs without a reference.}\label{supp:C_fields}

\begin{figure*}[!ht]
\centering
\includegraphics[width=0.935\textwidth]{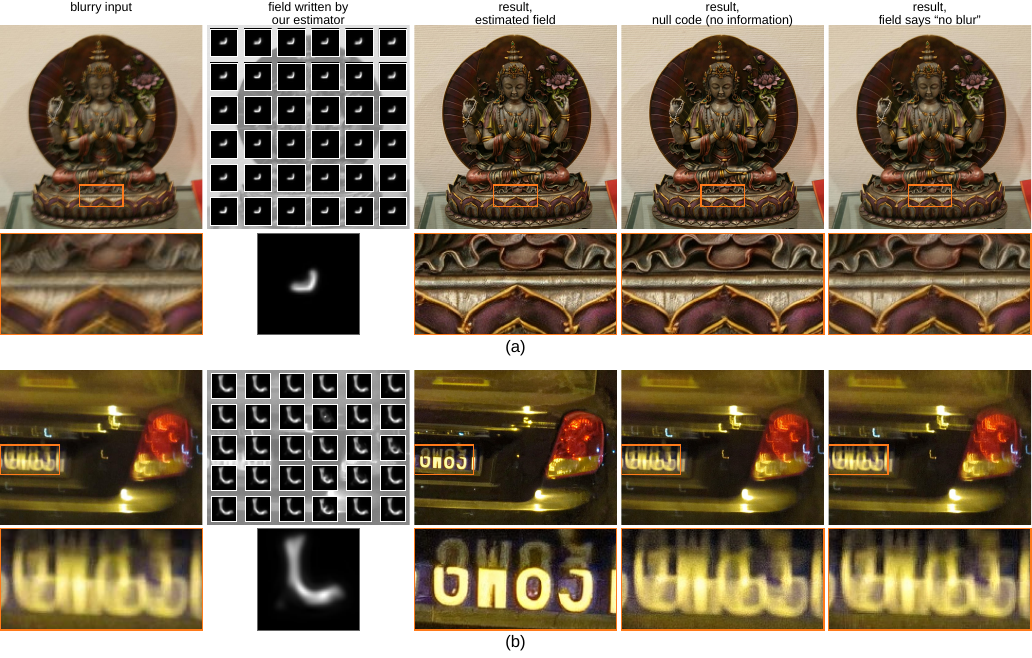}  %
\caption{\textbf{Qualitative field substitution on real photographs without sharp references} (photographs of Lai \etal~\cite{lai2016comparative}).
Columns show the blurry input, the estimated field visualized through decoded local kernels, and restorations obtained with the estimated, null, and impulse fields.
Below each example, the marked crop is enlarged and the field column shows the central decoded kernel.
The observation, network, sampling seed, and inference settings are fixed; only the supplied field changes.
(a)~The estimated blur is short, and all three field conditions produce similar restorations.
(b)~The longer, hook-shaped estimated kernels follow the light trails in the input. With this field, the plate characters are less doubled than under the null and impulse fields, although residual displacement remains; the enlarged crop shows this difference.
No sharp references are available, so the comparison is qualitative.}
\label{fig:supp_C_fields}
\end{figure*}

Fig.~\ref{fig:supp_C_fields} complements the reference-based measurements with a deliberate field substitution on real blur.
This diagnostic is separate from the benchmark evaluation, which uses estimated fields.
In (a), the estimated field contains short kernels with an RMS radius of approximately \upd{4}\,px, and the three restorations differ little.
In (b), its \upd{8}--\upd{11}\,px hook-shaped kernels follow the light trails in the input.
The estimated-field result makes the plate characters less doubled, although a shifted residual remains, while the null and impulse fields leave them smeared.
This behavior is consistent with the controlled field-error experiment in Sec.~\ref{supp:D_wrong}.

\FloatBarrier

\subsection{Controlled Field Errors}\label{supp:wrong_field}\label{supp:D_wrong}

\begin{figure*}[!t]
\centering
\includegraphics[width=\textwidth]{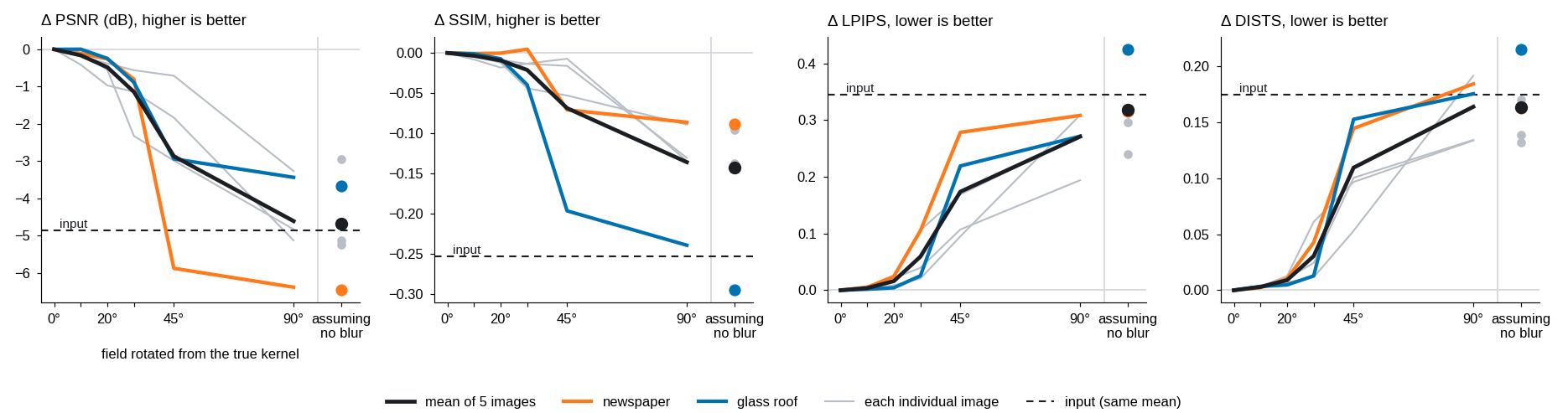}
\caption{\textbf{Sensitivity to field rotation.} Change in PSNR, SSIM, LPIPS and DISTS relative to the restoration obtained with the exact field, as the supplied motion kernel is rotated from 0$^\circ$ to 90$^\circ$.
The points to the right show the impulse field, which specifies no blur to remove.
Values are averaged over three seeds.
Black: mean over the five images with observable directional structure; orange and blue: the newspaper and glass-roof examples in Fig.~\ref{fig:supp_D_wrong}; light grey: individual images; dashed: the blurry-input mean over the same five images.}
\label{fig:supp_D_wrong_curve}
\end{figure*}

\begin{figure*}[!t]
\centering
\includegraphics[width=\textwidth]{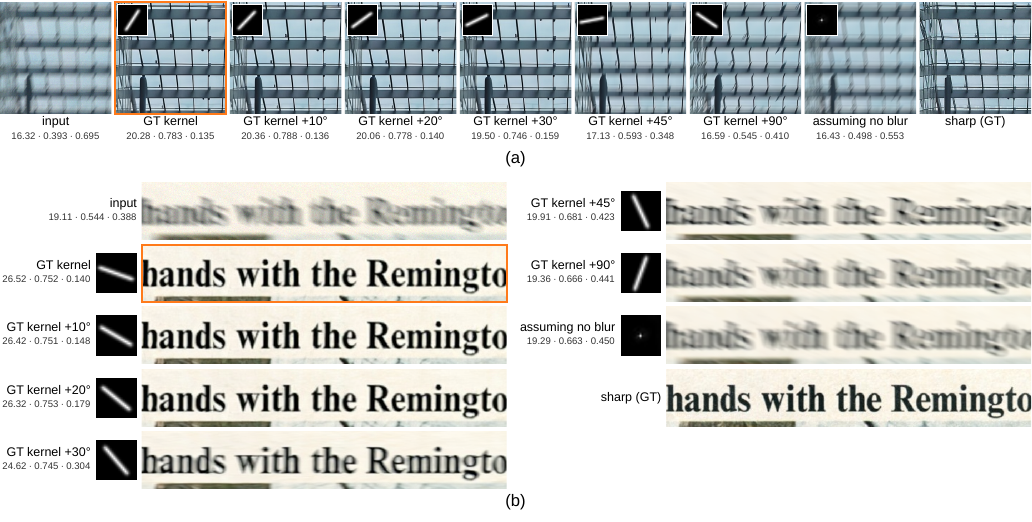}
\caption{\textbf{Visual effect of a rotated field.} The same blurred input is restored with the exact motion kernel, rotated versions of that kernel, and the impulse field; the observation, network, and sampling seed remain fixed.
Insets show the supplied kernel.
Metrics below each result are PSNR, SSIM and LPIPS against the sharp reference over the full image.
The glass roof has the largest input LPIPS in the six-image control; the newspaper is shown because rotations of 45$^\circ$ and 90$^\circ$ produce a higher LPIPS than the blurry input.}
\label{fig:supp_D_wrong}
\end{figure*}

\paragraph{Protocol.}
The control uses six held-out photographs: five with observable directional structure and a nearly textureless surface included to test whether an incorrect field introduces structure where little image evidence exists.
All six inputs are blurred with a straight motion kernel of moderate severity and restored with fields containing the exact kernel, rotations of that kernel from 10$^\circ$ to 90$^\circ$, or the impulse kernel, which specifies no blur to remove.
Metrics are averaged over three sampling seeds.
The textureless surface changes negligibly across fields, so Fig.~\ref{fig:supp_D_wrong_curve} summarizes the other five images.

Small orientation errors have limited effect: rotations of 10$^\circ$ or 20$^\circ$ change LPIPS by at most \upd{0.024} across the six-image control.
The cost grows sharply for larger errors: at 45$^\circ$ and 90$^\circ$, mean LPIPS rises from \upd{0.144} with the exact field to \upd{0.288} and \upd{0.369}, compared with 0.438 for the blurry input.
The trend is not uniform across content.
On the newspaper, fields rotated by 45$^\circ$ or 90$^\circ$ are worse than the blurry input in LPIPS (\upd{0.412} and \upd{0.442} vs.\ 0.389).
Supplying the impulse field leaves the five structured images close to their blurry inputs, with PSNR differing by at most \upd{0.3}\,dB.
Fig.~\ref{fig:supp_D_wrong_curve} plots the sweep for every image as the change of each metric from the exact field: the cost is small up to 20$^\circ$, grows fastest between 20$^\circ$ and 45$^\circ$, and at 90$^\circ$ approaches the input on average.

Fig.~\ref{fig:supp_D_wrong} makes the transition between small and large field errors visible.
Up to 20$^\circ$, the roof structure and newspaper text remain close to the exact-field results.
At 45$^\circ$ and beyond, incompatible edge directions appear on the roof and the line of text remains ghosted.
Text makes these errors particularly easy to see because incorrect character structure is immediately visible.

This experiment measures sensitivity to an incorrect field.
We next ask a stronger question: when the observation contains two known blur components, can the field select which component the model removes?

\subsection{Selective Removal}\label{supp:selective}\label{supp:D_two}
\FloatBarrier

\begin{center}
\begin{minipage}{\textwidth}
\centering
\includegraphics[width=\linewidth]{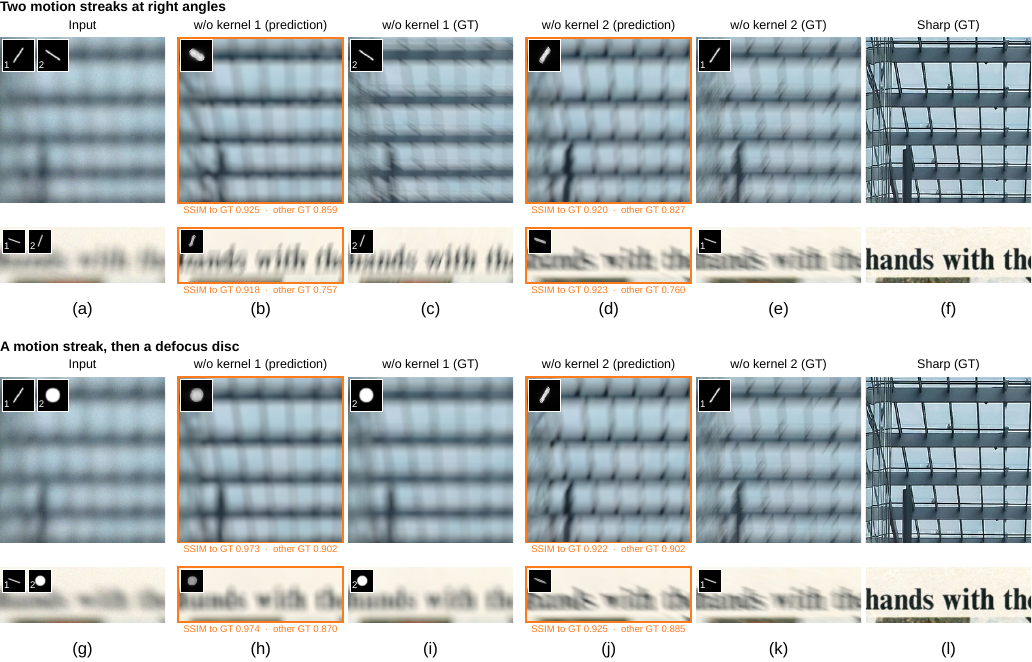}
\captionsetup{hypcap=false}
\captionof{figure}{\textbf{Selective removal of one of two blur components.}
Each input is formed by applying two matched-strength kernels in sequence: two orthogonal motion kernels (a--f), or a motion kernel and a defocus disc (g--l).
``Without kernel $N$'' supplies kernel $N$ as the component to remove; the corresponding target retains the other component and is therefore blurred by design.
Each prediction is shown beside its target.
Insets show the known kernels of the input and target, and the residual kernel re-estimated from the prediction.
Values below each prediction are its SSIM to the requested and alternative targets; orange indicates that the requested target is closer.
The observation, network, and sampling seed are fixed.}
\label{fig:supp_D_two}
\end{minipage}
\end{center}

\paragraph{Protocol.}
This test asks whether the field selects which blur component is removed.
A sharp image is blurred sequentially by two matched-strength kernels: either two orthogonal motion kernels, or a motion kernel and a defocus disc.
Supplying the first kernel asks the model to remove it and retain the second; supplying the second reverses the request.
Matching the kernels' RMS radii prevents their strength from identifying which component should be removed.

Figure~\ref{fig:supp_D_two} illustrates the same selective behavior quantified in Sec.~\ref*{sec:exp_control} of the main paper: changing only the supplied field moves the output toward the target that retains the other blur component.
Because the observation and all inference settings are unchanged, the difference is attributable to the requested field.

\subsection{Removal Strength}\label{supp:dial}\label{supp:D_dial}

\paragraph{Protocol.}
We test removal strength on 36 held-out images.
Each input is blurred by composing two collinear motion kernels of length $L/2$.
We then supply a collinear kernel of length $\alpha L$, for $\alpha \in \{0, \frac14, \frac12, \frac34, 1\}$; $\alpha{=}0$ is the impulse kernel and $\alpha{=}1$ is the full blur kernel.

For visualization, we construct a target that retains the complementary blur.
Under this rendering construction, the target is exact at $\alpha{=}\frac12$ and $\alpha{=}1$ and approximate at the other settings.
We measure each image's SSIM to the sharp reference across $\alpha$.
We call a response monotone if no step decreases by more than 0.02, and consider its range measurable when the SSIM span is at least 0.05; this threshold was fixed before evaluation.

\begin{center}
\begin{minipage}{\textwidth}
\centering
\includegraphics[width=\linewidth]{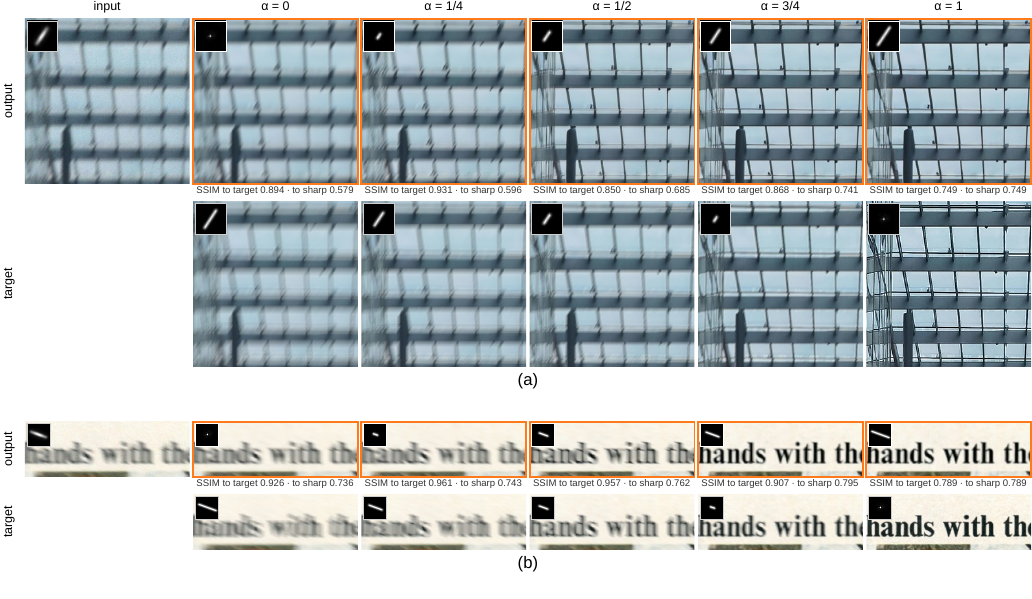}
\captionsetup{hypcap=false}
\captionof{figure}{\textbf{Removal strength controlled by the supplied field.}
Each input is blurred by a straight motion kernel of length $L$.
The supplied field contains a collinear kernel whose length varies from $\alpha{=}0$, the impulse kernel, to $\alpha{=}1$, the full blur kernel.
The upper row shows the restoration and the lower row the constructed partial-removal target; insets show the supplied and retained kernels.
Values report SSIM to the constructed target and to the sharp reference.
(a)~Glass roof; (b)~newspaper.
The observation, network, and sampling seed are fixed; only $\alpha$ changes.}
\label{fig:supp_D_dial}
\end{minipage}
\end{center}

Mean SSIM to the sharp reference increases at every step, from \upd{0.714} at $\alpha{=}0$ to \upd{0.798} at $\alpha{=}1$, with a mean per-image span of \upd{0.092}.
The response is monotone for \upd{32} of 36 images and reaches a span of at least 0.05 for \upd{27}.
The exceptions are concentrated in natural textures, mildly blurred scenes, and nearly textureless surfaces, where the directional change is weak.
Figure~\ref{fig:supp_D_dial} shows representative examples.

\subsection{Local Keep Edits}\label{supp:keep_edits}\label{supp:D_keep}

\begin{center}
\begin{minipage}{\textwidth}
\centering
\includegraphics[width=\linewidth]{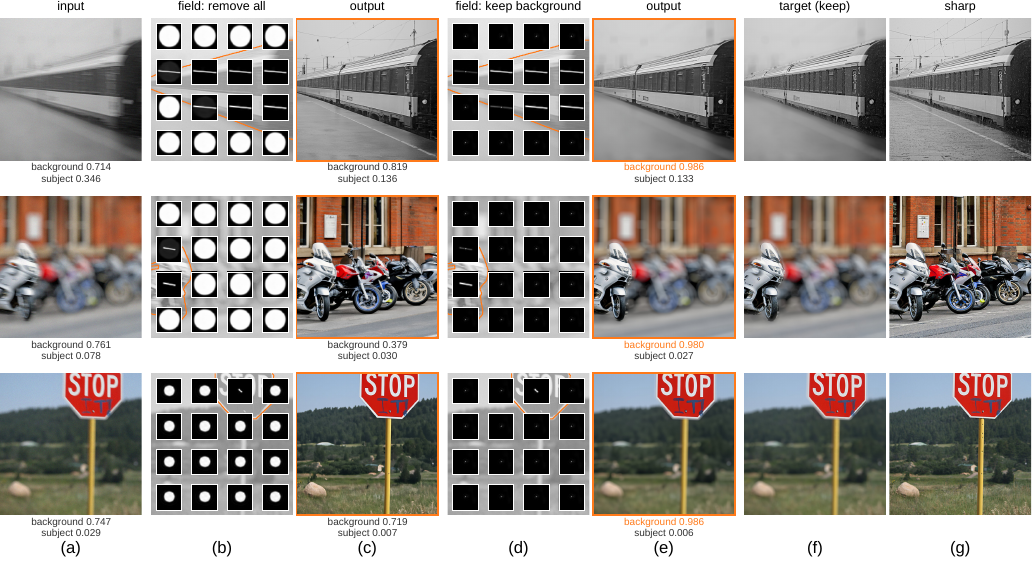}
\captionsetup{hypcap=false}
\captionof{figure}{\textbf{Local keep edit.}
Each row contains a foreground subject with motion blur and a background with defocus blur.
(a)~Input.
(b)~Exact regional field and (c)~its output, which asks the model to remove both blurs.
(d)~The same field with the background replaced by the impulse code and (e)~its output.
(f)~Keep target: the subject is sharp, the background blur is preserved, and the input noise is removed.
(g)~Sharp reference.
Insets visualize the local kernels, and the orange contour marks the foreground mask.
Values report background SSIM and subject LPIPS against the keep target.
}
\label{fig:supp_D_keep}
\end{minipage}
\end{center}

\paragraph{Protocol.}
We evaluate local keep on 24 held-out COCO~\cite{lin2014coco} validation images that were not used for training.
The largest segmented instance forms the foreground and covers 6--50\% of the image.
We apply straight motion blur at three strengths to the foreground (RMS radii 1.8, 5.2, and 9.7 pixels) and defocus blur at two strengths to the background (radii 8 and 16 pixels).

Each input is restored under three field conditions: exact regional kernels, which request removal in both regions; the estimator-predicted field; and a keep edit, obtained by replacing only the background field with the impulse code.
The keep target has a sharp foreground and preserves the background blur while removing the input noise.
We measure background SSIM and foreground LPIPS against this target; for foreground LPIPS, pixels outside the subject are replaced by the target before evaluation.

\begin{center}
\begin{minipage}{0.72\textwidth}
\centering
\footnotesize
\setlength{\tabcolsep}{3pt}
\captionsetup{hypcap=false}
\captionof{table}{\textbf{Local keep control.}
Results on 24 simulated scenes, averaged over three seeds.
Background SSIM is measured against the target that preserves the background blur; a high value is desired only when the field requests keep.
Subject LPIPS measures foreground restoration against the same target.
``Exact/remove'' supplies the exact regional kernels, ``estimated'' uses the predicted field, and ``impulse/keep'' replaces the background field with the impulse code.
The noisy input scores below 1 because the target is noise-free.}
\label{tab:supp_D_keep}
\begin{tabular}{@{}llcc@{}}
\toprule
 & Field on the & Background & Subject \\
 & background & SSIM & LPIPS$\downarrow$ \\
\midrule
Input & none & 0.752 & 0.136 \\ %
\midrule
\method{} & exact/remove & \upd{0.666} & \upd{0.063} \\ %
\method{} & estimated & \upd{0.673} & \upd{0.064} \\ %
\method{} & impulse/keep & \upd{0.977} & \upd{0.055} \\ %
\bottomrule
\end{tabular}
\end{minipage}
\end{center}

Replacing only the background field with the impulse code raises background SSIM to the keep target from \upd{0.666} to \upd{0.977}, improving all \upd{24} scenes.
Foreground restoration is preserved: subject LPIPS is \upd{0.055} with the keep edit and \upd{0.063} when both regions are restored, with keep lower on \upd{21} of 24 scenes.
The estimator-predicted field also requests removal of the background defocus and therefore remains close to the exact/remove condition (\upd{0.673} background SSIM; Table~\ref{tab:supp_D_keep}).
These results show that a local field edit can preserve blur in one region while restoring another.
We restrict this local-edit claim to the controlled synthetic setting, where the regional fields and target are known.

\FloatBarrier\section{Limitations and Computational Cost}\label{supp:limitations}\label{supp:S9}\label{supp:G}

We report the computational cost of \method{} and examine three limitations: content invention when the observation lacks recoverable evidence, errors in the estimated field, and cases in which competing methods are more effective.
These analyses expand the limitations summarized in the main paper.

\subsection{Model Size, Network Passes, and Runtime}\label{supp:cost}\label{supp:G_size}

\method{} keeps FLUX.1-dev~\cite{bfl2024flux} frozen and trains \upd{491M} parameters, \upd{4.1\%} of its transformer.
On one H100 GPU, its default 28-step inference takes approximately \upd{33}\,s per RealBlur-J image when the three guidance branches are evaluated in parallel.

\subsection{Failure Cases}\label{supp:failures}\label{supp:G_invent}

\begin{figure*}[!htb]
\centering
\includegraphics[width=0.96\textwidth]{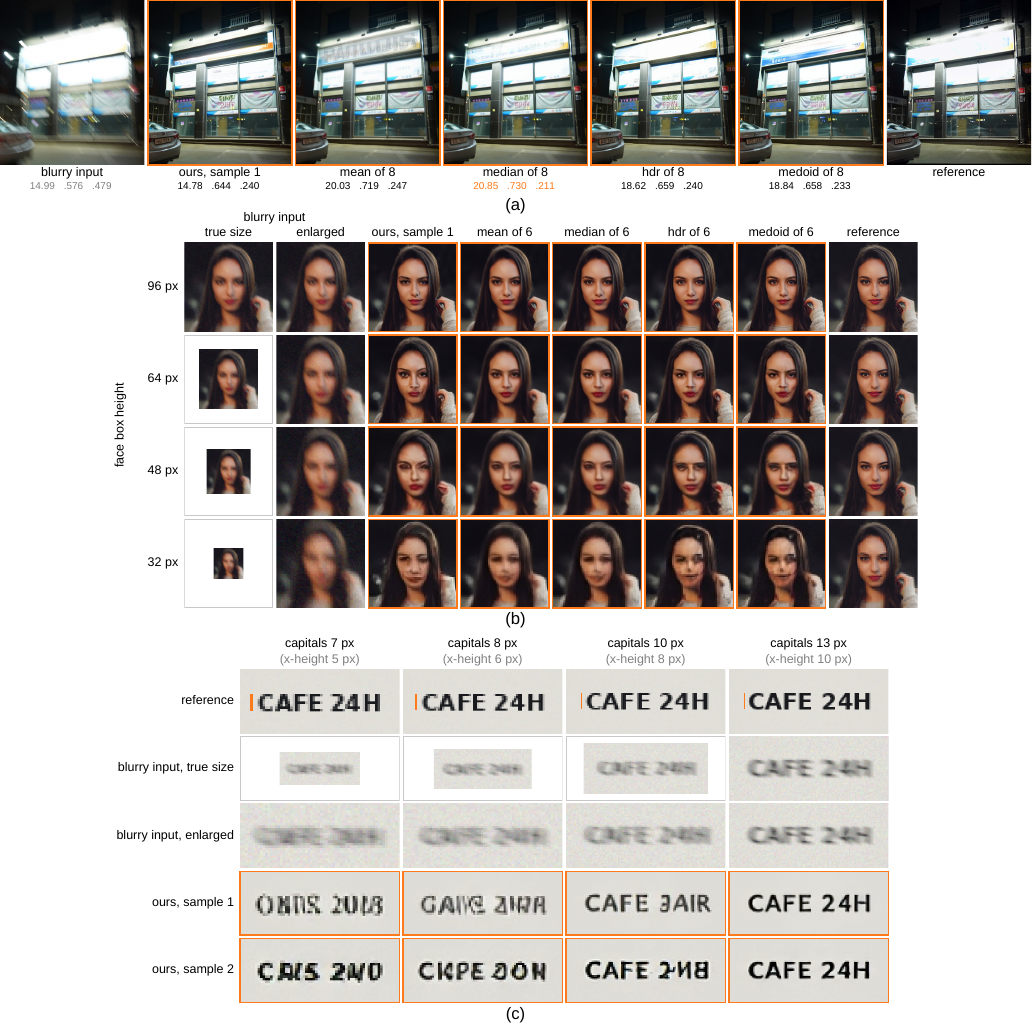}
\caption{\textbf{Failure modes when the observation lacks sufficient evidence.}
(a)~An extreme RealBlur-J saturation case: the blurry input, one \method{} sample, the mean, median, HDR merge, and medoid of eight samples, and the aligned reference.
Whole-frame PSNR, SSIM, and LPIPS are shown below each result.
The clipped sign receives different content across samples, and no aggregation recovers the reference text.
(b)~Face-size ladder under a 2.0-pixel RMS blur.
Rows give face-box height; columns show the input at its true and enlarged sizes, one \method{} sample, four multi-sample operating points, and the reference.
(c)~Text-size ladder under the same blur.
Headers give capital height and, in parentheses, x-height; rows show the reference, the input at its true and enlarged sizes, and two \method{} samples.
Orange frames mark \method{} results.
Panels (b,c) show native pixels without smoothing; their multi-sample outputs are displayed qualitatively and are not scored.}
\label{fig:exp_limits}
\end{figure*}

When the observation lacks recoverable evidence, the generative prior can produce plausible but incorrect detail.
Figure~\ref{fig:exp_limits} illustrates three such cases: saturated content, small faces, and small text.
We consider estimated-field errors separately at the end of this subsection.

\paragraph{Samples disagree where the input is clipped.}
Figure~\ref{fig:exp_limits}a deliberately shows the most extreme sample-disagreement case among the 980 RealBlur-J test images; its spread is approximately \upd{8.5} times the dataset median.
The sign is clipped in the observation, so its text is no longer recoverable.
Different samples produce different plausible signs, and neither averaging nor sample selection recovers the reference content.
Figure~\ref{fig:supp_seed_spread} shows all eight samples of another example.

\paragraph{Small faces and small text.}
To measure the resolution limit, we construct two size ladders from four portraits and four rendered signs.
Each item is resized, blurred with a 2.0-pixel RMS kernel, and restored with the estimated field using six samples.
Face size is the face-box height, and text size is the x-height.
We score face identity with ArcFace~\cite{deng2019arcface} and text correctness with a Gemma-based OCR model~\cite{gemmateam2026gemma4}, both against the sharp source.
The reported threshold is the size at which the score falls to half of its large-size value, with 95\% bootstrap intervals.
For faces, \method{} reaches this threshold at \upd{54.4} pixels [\upd{48.4}, \upd{59.3}], compared with 48.2 pixels [31.3, 65.4] for the blurry input.
Below this scale, the restoration may appear sharp while no longer preserving identity.
For text, the thresholds are \upd{5.95} pixels [\upd{5.65}, \upd{6.58}] for \method{} and 5.33 pixels [5.14, 5.49] for the input; at x-heights of 6--8 pixels, outputs can be legible while containing incorrect letters.
Among the smallest faces shown, the median and medoid appear visually more stable than the single sample and mean; these multi-sample outputs are qualitative and were not scored.
Under stronger 3.5-pixel RMS blur, \method{} improves the text threshold to \upd{7.80} pixels [\upd{7.32}, \upd{8.22}], compared with 8.79 pixels for the input.
Autoencoder-only controls remain above threshold at the smallest tested sizes, indicating that the principal limitation arises during restoration rather than from the frozen image autoencoder.

\paragraph{Estimated-field errors.}
Following a supplied field is the intended behavior of the controllable restorer, not itself a failure mode.
The limitation arises in blind use when the estimator supplies an inaccurate field.
The controlled stress test in Sec.~\ref{supp:wrong_field} shows that small field errors have limited effect, whereas deliberate rotations of 45$^\circ$ and 90$^\circ$ raise mean LPIPS from \upd{0.144} with the exact field to \upd{0.288} and \upd{0.369}.
Large errors can redirect image structure toward the supplied field, as illustrated by the glass-roof example in Fig.~\ref{fig:supp_D_wrong}.
These deliberately corrupted fields are stress tests rather than estimator outputs; Sec.~\ref{supp:est_acc} reports estimator accuracy.

\FloatBarrier
\subsection{Cases Where KFiD Is Less Competitive}\label{supp:lose}\label{supp:G_lose}

\begin{figure*}[!htb]
\centering
\includegraphics[width=\textwidth]{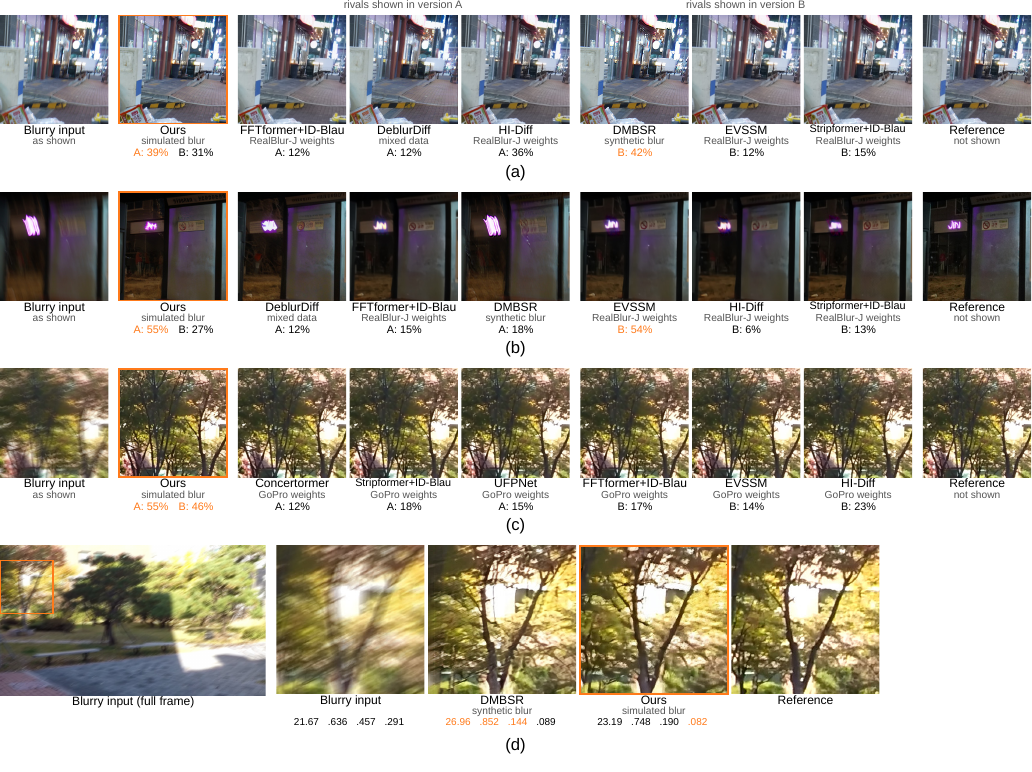}
\caption{\textbf{Cases where \method{} is less competitive.}
(a--c)~The three human-study scenes with the lowest combined \method{} preference: RealBlur-J scene108\_blur\_12 (\upd{35\%}), scene173\_blur\_21 (\upd{41\%}), and GoPro frame GOPR0868\_11\_00\_000052 (\upd{51\%}).
The figure places form versions A and B side by side; each participant saw only one version, containing the blurry input and four restorations, and did not see the reference.
Percentages in the panel labels are the preference shares within each form; the percentages above combine both forms.
Orange marks the most selected restoration within each form.
(d)~The GoPro frame with the largest LPIPS gap between \method{}'s single sample and the best eligible cross-benchmark comparison method.
The crop is selected where \method{} differs most from the reference, while the reported PSNR, SSIM, LPIPS, and DISTS values are computed over the full frame.
Orange marks the best value for each metric.}
\label{fig:supp_G_lose}
\end{figure*}

Figure~\ref{fig:supp_G_lose}a--c shows the two form versions side by side for the three human-study scenes on which \method{} received its lowest combined preference.
Each participant saw only one version, containing \method{} and three rivals; the reference is included in the figure for analysis but was not shown in the study.
On each RealBlur-J scene, a benchmark-trained rival was preferred in one form version while \method{} was preferred in the other.
On the GoPro scene, \method{} was the most selected result in both versions.

Across the eligible cross-benchmark comparison set, the largest per-image LPIPS gap to \method{}'s single sample is \upd{0.050} on RealBlur-J and \upd{0.046} on GoPro.
Figure~\ref{fig:supp_G_lose}d shows the GoPro case: DMBSR is better in PSNR, SSIM, and LPIPS, whereas \method{} retains the lower DISTS.
\method{} renders the foliage darker and with stronger local contrast than the reference.
This example makes explicit that its perceptual advantage is not uniform across every image or metric.

\FloatBarrier